%% file: main.tex
\pdfoutput=1

\newif\ifanonymous\anonymousfalse   %
\newif\ifrelease\releasetrue       %
\newif\ifshortbuild\shortbuildfalse

\PassOptionsToPackage{capitalize}{cleveref}   %
\documentclass[twocolumn]{sharpa}

\newcommand{\cframeearly}{}   %
\input{preamble}

\hypersetup{
  pdftitle={\papertitle},
  pdfauthor={Jingliang Li, Daoyuan Zhu, Jindou Jia, Jiahua Dong, Tuo An, Yuxuan Hu, Yuman Gao, Jianfei Yang},
  pdfkeywords={dexterous manipulation, coding agents, teleoperation data, tactile sensing}
}

\title{\papertitlecolonbreak}

\newcommand{\authorlink}[2]{\href{#1}{\textcolor{black}{#2}}}
\newcommand{\authorsep}{{\sffamily, }}
\renewcommand{\authorlist}{%
  \authorformat[1,2,*]{\authorlink{https://jingliangli.com/}{Jingliang~Li}}\authorsep
  \authorformat[1,2,*]{Daoyuan~Zhu}\authorsep
  \authorformat[2,*]{\authorlink{https://jiajindou.com/}{Jindou~Jia}}\\[2pt]
  \authorformat[2]{\authorlink{https://scholar.google.com/citations?user=xrXqa8AAAAAJ}{Jiahua~Dong}}\authorsep
  \authorformat[2]{\authorlink{https://morpheus-an.github.io/}{Tuo~An}}\authorsep
  \authorformat[2]{Yuxuan~Hu}\authorsep
  \authorformat[1,\dagger]{\authorlink{https://si-lhouette.github.io/}{Yuman~Gao}}\authorsep
  \authorformat[2,\dagger]{\authorlink{https://marsyang.site/}{Jianfei~Yang}}}
\affiliation[1]{\affilone}
\affiliation[2]{\affiltwo}
\contribution[*]{Equal contribution}
\contribution[\dagger]{Corresponding authors}
\metadata[Project page]{\url{https://jingliangli.com/DaP/}}
\renewcommand{\titlelogowidth}{2.8cm}\renewcommand{\titlelogoraise}{-16.7pt}   %
\newcommand{\lablogoheight}{6mm}\newcommand{\lablogoraise}{-14.124pt}
\AtBeginDocument{\fancyhead[R]{\headerlogo{\raisebox{\lablogoraise}{\includegraphics[height=\lablogoheight]{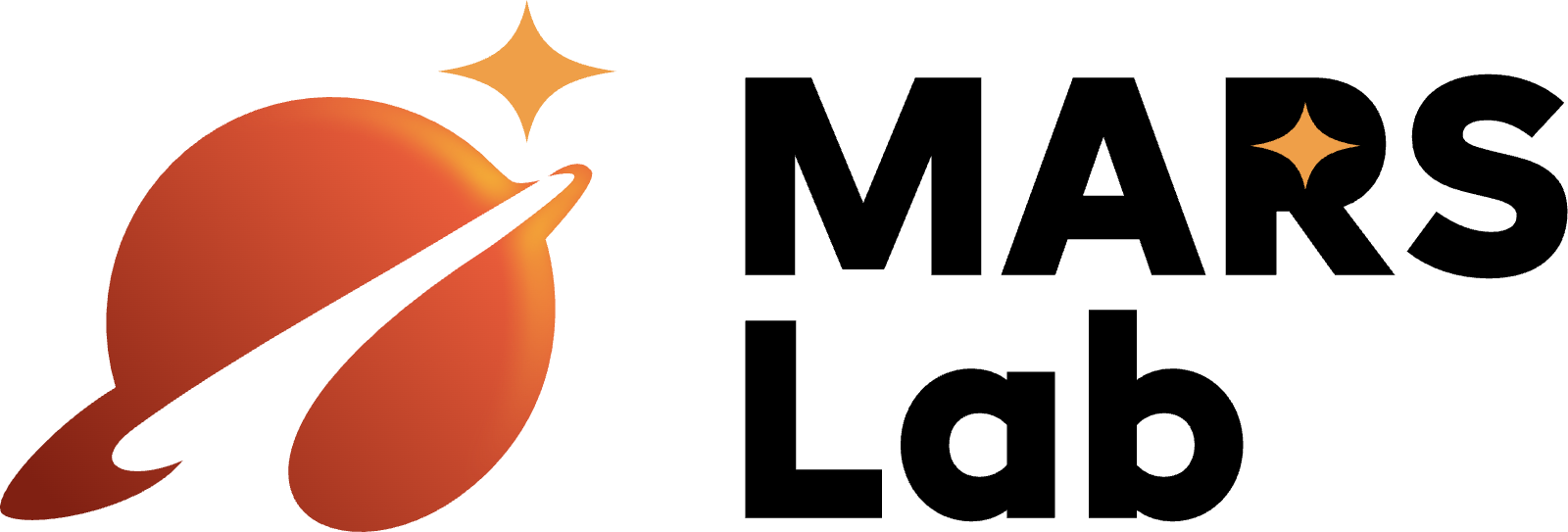}}}}}

\renewcommand{\teaserwidth}{\textwidth}   %
\renewcommand{\maketitle}{\twocolumn[\vskip 2mm\mymaketitle\vskip 9pt]\suppressfloats[t]\begin{figure*}[t]\input{figures/fig1_teaser}\end{figure*}}

\abstract{\input{sec/abstract}}

\makeatletter
\microtypesetup{expansion=true}
\AtBeginDocument{\setlength{\parskip}{6pt plus 1.5pt minus 0.5pt}}
\titlespacing*{\section}{0pt}{3.5ex plus 2.5ex minus 1ex}{2.3ex plus 1ex minus 1ex}
\titlespacing*{\subsection}{0pt}{3.25ex plus 2ex minus 1ex}{1.5ex plus .6ex minus .4ex}
\AtBeginDocument{\setlength{\abovedisplayskip}{10pt plus 4pt minus 4pt}\setlength{\belowdisplayskip}{10pt plus 4pt minus 4pt}}
\AtEndEnvironment{figure*}{\ifnum\value{figure}=4 \par\vspace{1.5pt}\fi}
\newcount\dap@bibn \newcount\dap@cnt \newcount\dap@sum \newcount\dap@tot \newcount\dap@best \newcount\dap@diff
\def\dap@breakbefore{0}
\newcommand{\dapbibpage}[2]{\expandafter\gdef\csname dap@bp@#1\endcsname{#2}}    %
\newcommand{\dapbiblines}[2]{\expandafter\gdef\csname dap@bl@#1\endcsname{#2}}   %
\newcommand{\dapbibtotal}[1]{\gdef\dap@bibtotal{#1}}
\newcommand{\dap@unit}[1]{\numexpr10*\csname dap@bl@#1\endcsname+4\relax}        %
\newcommand{\dap@plan}{%
  \ifcsname dap@bibtotal\endcsname\ifcsname dap@bp@\dap@bibtotal\endcsname\ifcsname dap@bl@\dap@bibtotal\endcsname
    \edef\dap@last{\csname dap@bp@\dap@bibtotal\endcsname}%
    \dap@cnt=\dap@bibtotal\relax \dap@tot=\z@
    \loop\ifnum\dap@cnt>\z@   %
      \ifnum\csname dap@bp@\the\dap@cnt\endcsname=\dap@last\relax \advance\dap@tot\dap@unit{\the\dap@cnt}\advance\dap@cnt\m@ne
      \else \edef\dap@first{\the\numexpr\dap@cnt+1\relax}\dap@cnt=\z@ \fi
    \repeat
    \ifcsname dap@first\endcsname   %
      \dap@cnt=\dap@first\relax \dap@sum=\z@ \dap@best=\maxdimen
      \loop\ifnum\dap@cnt<\dap@bibtotal\relax
        \advance\dap@sum\dap@unit{\the\dap@cnt}%
        \dap@diff=\numexpr2*\dap@sum-\dap@tot\relax \ifnum\dap@diff<\z@ \dap@diff=-\dap@diff \fi
        \advance\dap@cnt\@ne
        \ifnum\dap@diff>\dap@best\else \dap@best=\dap@diff \xdef\dap@breakbefore{\the\dap@cnt}\fi
      \repeat
    \fi
  \fi\fi\fi}
\newcommand{\dap@enditem}{\ifvmode\else\par\fi
  \edef\dap@lines{\the\prevgraf}%
  \ifnum\dap@bibn>\z@ \immediate\write\@auxout{\string\dapbiblines{\the\dap@bibn}{\dap@lines}}\fi}
\AtBeginEnvironment{thebibliography}{\interlinepenalty=10000 \dap@plan
  \let\dap@bibitem\bibitem
  \renewcommand{\bibitem}[2][]{\dap@enditem \global\advance\dap@bibn\@ne
    \ifnum\dap@bibn=\dap@breakbefore\relax \if@firstcolumn \newpage \fi\fi
    \dap@bibitem[#1]{#2}\leavevmode\protected@write\@auxout{}{\string\dapbibpage{\the\dap@bibn}{\thepage}}\ignorespaces}}
\AtEndEnvironment{thebibliography}{\dap@enditem \immediate\write\@auxout{\string\dapbibtotal{\the\dap@bibn}}}
\newcommand{\dap@same}[3]{\edef\dap@new{#3}\expandafter\ifx\csname dap@#1@#2\endcsname\dap@new\else\@tempswatrue\fi}
\AtEndDocument{\renewcommand{\dapbibpage}[2]{\dap@same{bp}{#1}{#2}}\renewcommand{\dapbiblines}[2]{\dap@same{bl}{#1}{#2}}}
\makeatother

\begin{document}

\maketitle

\input{sec/1_intro}
\input{sec/3_method}
\input{sec/4_experiments}
\input{sec/6_conclusion}
\ifdefined\bodyend\bodyend\fi   %
\par\ifdim\dimexpr\pagegoal-\pagetotal\relax<8\baselineskip \newpage \fi
\bibliographystyle{assets/plainnat}
\bibliography{refs}

\input{sec/A_appendix}

\end{document}

%% file: preamble.tex
\ifshortbuild\usepackage[T1,OT1]{fontenc}\fi   %
\usepackage{graphicx}
\usepackage{xcolor}
\usepackage{amsmath,amssymb}
\usepackage{booktabs}
\usepackage{array}
\usepackage{multirow}
\usepackage{xspace}
\usepackage{pifont}   %
\ifdefined\captionof\else\usepackage{capt-of}\fi   %
\usepackage{tikz}   %
\usetikzlibrary{positioning,arrows.meta,calc,fit,backgrounds,shapes.geometric,shapes.misc,shapes.symbols}
\usepackage{pgfplots}   %
\pgfplotsset{compat=1.18}
\usepackage{refcount}   %

\ifdefined\ifanonymous\else\expandafter\newif\csname ifanonymous\endcsname\anonymoustrue\fi
\ifdefined\ifrelease\else\expandafter\newif\csname ifrelease\endcsname\releasefalse\fi
\ifdefined\ifshortbuild\else\expandafter\newif\csname ifshortbuild\endcsname\shortbuildfalse\fi
\newcommand{\citepextra}[1]{\ifshortbuild\else~\citep{#1}\fi}%
\newcommand{\citepwith}[2]{\ifshortbuild\citep{#1}\else\citep{#1,#2}\fi}%
\newcommand{\textextra}[1]{\ifshortbuild\else#1\fi}
\makeatletter
\newcommand{\bybuild}{\ifshortbuild\expandafter\@firstoftwo\else\expandafter\@secondoftwo\fi}
\makeatother

\newcommand{\papertitle}{Dataset as Policy: Generalizing Dexterity through Agentic Composition}
\newcommand{\papertitlecolonbreak}{Dataset as Policy:\\ Generalizing Dexterity through Agentic Composition}

\newcommand{\affilone}{Sharpa Robotics}
\newcommand{\affiltwo}{Nanyang Technological University}

\newcommand{\method}{\mbox{DaP}\xspace}   %
\newcommand{\cprim}{contact snippet\xspace}
\newcommand{\cprims}{contact snippets\xspace}

\newcommand{\pgraph}{snippet graph\xspace}

\newcommand{\nhours}{300}         %
\newcommand{\ntasks}{59}          %
\newcommand{\ndemos}{28{,}993}    %
\newcommand{\ngrasp}{56{,}904}    %
\newcommand{\nrelease}{55{,}423}  %
\newcommand{\nmanip}{99{,}320}    %

\crefname{section}{Sec.}{Secs.}
\Crefname{section}{Section}{Sections}
\crefname{figure}{Fig.}{Figs.}
\Crefname{figure}{Figure}{Figures}
\crefname{table}{Table}{Tables}
\crefname{equation}{Eq.}{Eqs.}

\providecommand{\teaserwidth}{\textwidth}   %

\definecolor{ink}{HTML}{24323E}       %
\definecolor{csub}{HTML}{53636E}      %
\definecolor{cmute}{HTML}{70889C}     %
\definecolor{cline}{HTML}{B7C9D4}     %
\definecolor{cflow}{HTML}{416B88}     %
\definecolor{cdemo}{HTML}{258589}     %
\definecolor{cagent}{HTML}{6E6E6E}    %
\definecolor{clineN}{HTML}{D6D6D3}    %
\definecolor{tdemo}{HTML}{E8F3F2}     %
\definecolor{tdemoD}{HTML}{D4E8E3}    %
\definecolor{texec}{HTML}{EAF1F6}     %
\definecolor{tbase}{HTML}{EDF2F5}     %
\definecolor{tagent}{HTML}{F7F7F5}    %
\definecolor{tpanel}{HTML}{F4F4F2}    %
\colorlet{cdemoD}{cdemo!78!ink}       %
\colorlet{ours}{cdemo}                %
\colorlet{ourslight}{tdemo}
\colorlet{oursmid}{cmute}\colorlet{rose}{cmute}\colorlet{dgray}{csub}\colorlet{mgray}{cmute}\colorlet{lgray}{tbase}\colorlet{lline}{cline}
\newcommand{\figcode}{\fontencoding{T1}\fontfamily{zi4}\selectfont}   %

\newcommand{\fs}[1]{\fontsize{#1}{\fpeval{1.2*(#1)}}\selectfont}
\tikzset{
  adcard/.style={rounded corners=3pt, fill=tbase, draw=cline, line width=0.45pt},   %
  adpanel/.style={rounded corners=3pt, fill=tpanel},   %
  adours/.style={rounded corners=3pt, fill=ourslight, draw=ours, line width=0.6pt},
  adwhite/.style={rounded corners=2pt, fill=white, draw=cline, line width=0.4pt},
  adtitle/.style={anchor=north west, inner sep=0pt, font=\sffamily\bfseries\fs{7.5}, text=ink},
  adsub/.style={anchor=north west, inner sep=0pt, font=\sffamily\fs{6}, text=csub},
  adlabel/.style={inner sep=0pt, font=\sffamily\fs{6}, text=ink, align=center},
  adsmall/.style={inner sep=0pt, font=\sffamily\fs{5.5}, text=csub, align=center},
  adtag/.style={anchor=north west, fill=ink, fill opacity=0.8, text opacity=1, text=white, font=\sffamily\bfseries\fs{5.5},
                rounded corners=1.2pt, inner xsep=2.2pt, inner ysep=1.6pt},
  adarr/.style={-{Stealth[length=3.2pt,width=2.8pt]}, draw=cflow, line width=0.6pt},
  adoarr/.style={-{Stealth[length=3.4pt,width=3pt]}, draw=ours, line width=0.7pt},
  adbracket/.style={draw=cmute, line width=0.4pt},
  adbracketlabel/.style={fill=tbase, inner xsep=3pt, inner ysep=0.5pt, font=\sffamily\itshape\fs{6}, text=csub},
  adcodeline/.style={anchor=base west, inner sep=0pt, font=\figcode\fs{6}, text=ink},
  adlineno/.style={anchor=base east, inner sep=0pt, font=\figcode\fs{5}, text=cmute},
}

\DeclareMathSizes{5.2}{5.2}{5}{5}
\ifshortbuild\DeclareMathSizes{5.5}{5.5}{5}{5}\else\DeclareMathSizes{5.5}{5}{5}{5}\fi
\DeclareMathSizes{6.1}{6.1}{5}{5}
\DeclareMathSizes{6.3}{6.3}{5}{5}

\ifshortbuild\else
\fi

%% file: figures/fig1_teaser.tex
\begin{center}
\colorlet{cdemoM}{cdemo!45!white}   %
\definecolor{fnA}{HTML}{F5F7F9}\definecolor{fnB}{HTML}{ECEFF2}   %
\definecolor{fmA}{HTML}{F1F8F7}\definecolor{fmB}{HTML}{DDEDEA}   %
\definecolor{fband}{HTML}{DFE5EA}                                %
\def\heroimage{figures/fig1/robot_table_cutout.png}   %
\def\herox{8.224}\def\heroy{5.10}\def\heroh{3.70}      %
\def\ryT{8.30}\def\ryHa{7.72}\def\ryA{6.2333}\def\ryB{4.8667}\def\ryLa{4.60}
\def\ryHb{3.80}\def\ryC{2.3133}\def\ryD{0.9467}\def\ryLb{0.64}
\resizebox{\teaserwidth}{!}{%
\begin{tikzpicture}[font=\sffamily\fs{6.5}, text=ink, line width=0.5pt,
    every node/.style={inner sep=0pt, outer sep=0pt},
    ttl/.style={anchor=base west, font=\sffamily\bfseries\fs{9.5}, text=ink},
    ghd/.style={anchor=base west, font=\sffamily\bfseries\fs{7.2}, text=cflow},
    verb/.style={anchor=base west, font=\sffamily\itshape\fs{6.2}},
    phead/.style={anchor=base, font=\sffamily\bfseries\fs{8.3}},
    mtitle/.style={anchor=base, font=\sffamily\bfseries\fs{6.6}},
    outc/.style={anchor=base, font=\sffamily\bfseries\fs{6.5}},
    lab/.style={anchor=base, font=\sffamily\fs{6.5}, text=csub},
    rlab/.style={anchor=base, font=\sffamily\fs{5.7}, text=csub},
    code/.style={anchor=base west, font=\figcode\fs{5.9}, text=ink},
    leg/.style={anchor=base west, font=\sffamily\fs{5.7}, text=csub},
    tagp/.style={anchor=north west, fill=ink, fill opacity=0.8, text opacity=1, text=white,
                 inner xsep=2.4pt, inner ysep=1.6pt, font=\sffamily\bfseries\fs{5.6}, text height=4.2pt, text depth=1.1pt},
    tarr/.style={-{Stealth[length=3.6pt,width=3.2pt]}, draw=cdemo, line width=0.75pt},
    carr/.style={-{Stealth[length=3.6pt,width=3.2pt]}, draw=cagent, line width=0.75pt}]
  \useasboundingbox (0,0) rectangle (18.13,8.90);

  \def\softshadow#1#2#3#4#5{%
    \foreach \e in {0.008,0.016,...,0.064}
      \fill[ink, opacity=0.013, rounded corners=#5] ({#1-\e},{#2-1.9*\e}) rectangle ({#3+\e},{#4+0.1*\e});}
  \def\photofill#1#2#3#4#5{%
    \begin{scope}
      \clip[rounded corners=1.6pt] (#1,#2) rectangle ++(#3,#4);
      \pgfmathsetmacro{\pside}{max(#3,#4)}
      \node[anchor=center] at ({#1+0.5*#3},{#2+0.5*#4}) {\includegraphics[width=\pside cm,height=\pside cm]{#5}};
    \end{scope}}
  \def\rphoto#1#2#3#4{\node[anchor=south west] at (#1,#2) {\includegraphics[width=#3cm,height=#3cm]{figures/fig3/#4.jpg}};}
  \def\tnet#1#2#3#4{%
    \begin{scope}[shift={(#1,#2)}, scale=#3]
      \foreach \la/\na/\lb/\nb in {0/3/1/4, 1/4/2/4, 2/4/3/3}
        \foreach \i in {1,...,\na} \foreach \j in {1,...,\nb}
          \draw[#4!30, line width=0.3pt] ({0.3*\la-0.45},{0.17*(\i-0.5*(\na+1))}) -- ({0.3*\lb-0.45},{0.17*(\j-0.5*(\nb+1))});
      \foreach \la/\na in {0/3,1/4,2/4,3/3} {
        \pgfmathtruncatemacro{\shade}{36+21*\la}
        \foreach \i in {1,...,\na}
          \filldraw[fill=#4!\shade, draw=white, line width=0.4pt] ({0.3*\la-0.45},{0.17*(\i-0.5*(\na+1))}) circle (0.07);
      }
    \end{scope}}
  \def\sparkle#1#2#3#4{%
    \fill[#4, shift={(#1,#2)}, scale=#3] (0,0.12) .. controls (0.015,0.02) .. (0.12,0) .. controls (0.015,-0.02) .. (0,-0.12)
      .. controls (-0.015,-0.02) .. (-0.12,0) .. controls (0.015,0.02) .. cycle;}
  \def\democard#1#2#3#4#5#6{%
    \begin{scope}[shift={(#1,#2)}, rotate=#3]
      \pgfmathsetmacro{\hw}{0.5*#4}\pgfmathsetmacro{\hh}{0.5*#5}
      \foreach \e in {0.008,0.016,...,0.056}
        \fill[ink, opacity=0.022, rounded corners=1.8pt] ({-\hw-0.045-\e},{-\hh-0.045-1.9*\e}) rectangle ({\hw+0.045+\e},{\hh+0.045+0.1*\e});
      \fill[white, rounded corners=1.6pt] (-\hw-0.045,-\hh-0.045) rectangle (\hw+0.045,\hh+0.045);
      \begin{scope}
        \clip[rounded corners=1pt] (-\hw,-\hh) rectangle (\hw,\hh);
        \node[transform shape] at (0,0) {\includegraphics[width=#4cm,height=#5cm]{#6}};
      \end{scope}
    \end{scope}}
  \def\flowmark#1#2#3{%
    \foreach \e in {0.008,0.016,...,0.048} \fill[ink, opacity=0.02] (#1,{#2-0.8*\e}) circle ({0.19+\e});
    \filldraw[fill=white, draw=#3!45, line width=0.4pt] (#1,#2) circle (0.19);
    \draw[-{Stealth[length=3.9pt,width=3.7pt]}, draw=#3, line width=0.95pt, line cap=round] ({#1-0.108},#2) -- ({#1+0.132},#2);}
  \def\stat#1#2#3{%
    \node[anchor=base, font=\sffamily\bfseries\fs{9}, text=cdemoD] at (#1,5.905) {#2};
    \node[anchor=base, font=\sffamily\fs{5.4}, text=csub] at (#1,5.685) {#3};}
  \def\ribbondown#1#2#3{%
    \shade[top color=tdemo, bottom color=cdemo, middle color=cdemo!55!tdemo]
      ({#1-0.07},#2) -- ({#1+0.07},#2) -- ({#1+0.07},{#3+0.20}) -- ({#1+0.165},{#3+0.20}) -- (#1,#3) -- ({#1-0.165},{#3+0.20}) -- ({#1-0.07},{#3+0.20}) -- cycle;}
  \def\ribbonup#1#2#3{%
    \shade[top color=cdemo, bottom color=tdemo, middle color=cdemo!55!tdemo]
      ({#1-0.07},#2) -- ({#1+0.07},#2) -- ({#1+0.07},{#3-0.20}) -- ({#1+0.165},{#3-0.20}) -- (#1,#3) -- ({#1-0.165},{#3-0.20}) -- ({#1-0.07},{#3-0.20}) -- cycle;}
  \def\plaincard#1#2#3#4{%
    \fill[white, rounded corners=1.6pt] ({#1-0.04},{#2-0.04}) rectangle ({#1+#3+0.04},{#2+#3+0.04});
    \draw[cline, line width=0.3pt, rounded corners=1.6pt] ({#1-0.04},{#2-0.04}) rectangle ({#1+#3+0.04},{#2+#3+0.04});
    \begin{scope}
      \clip[rounded corners=1pt] (#1,#2) rectangle ++(#3,#3);
      \node[anchor=south west] at (#1,#2) {\includegraphics[width=#3cm,height=#3cm]{#4}};
    \end{scope}}
  \def\stagetag#1#2#3#4#5{\node[tagp, fill=#5, fill opacity=0.92] at (#1,#2) {{\fontseries{m}\selectfont #3}\hspace{2.2pt}#4};}
  \def\seammark#1#2{%
    \foreach \e in {0.008,0.016,...,0.04} \fill[ink, opacity=0.035] (#1,{#2-0.8*\e}) circle ({0.145+\e});
    \fill[white] (#1,#2) circle (0.145);
    \draw[-{Stealth[length=3.3pt,width=3.3pt]}, draw=cdemo, line width=0.9pt, line cap=round] ({#1-0.088},#2) -- ({#1+0.108},#2);}

  \fill[tdemo, rounded corners=3pt] (0.015,0.015) rectangle (4.365,8.885);
  \begin{scope}
    \clip[rounded corners=3pt] (0.015,0.015) rectangle (4.365,8.885);
    \node[anchor=north west] at (0.015,8.885) {\includegraphics[width=4.35cm]{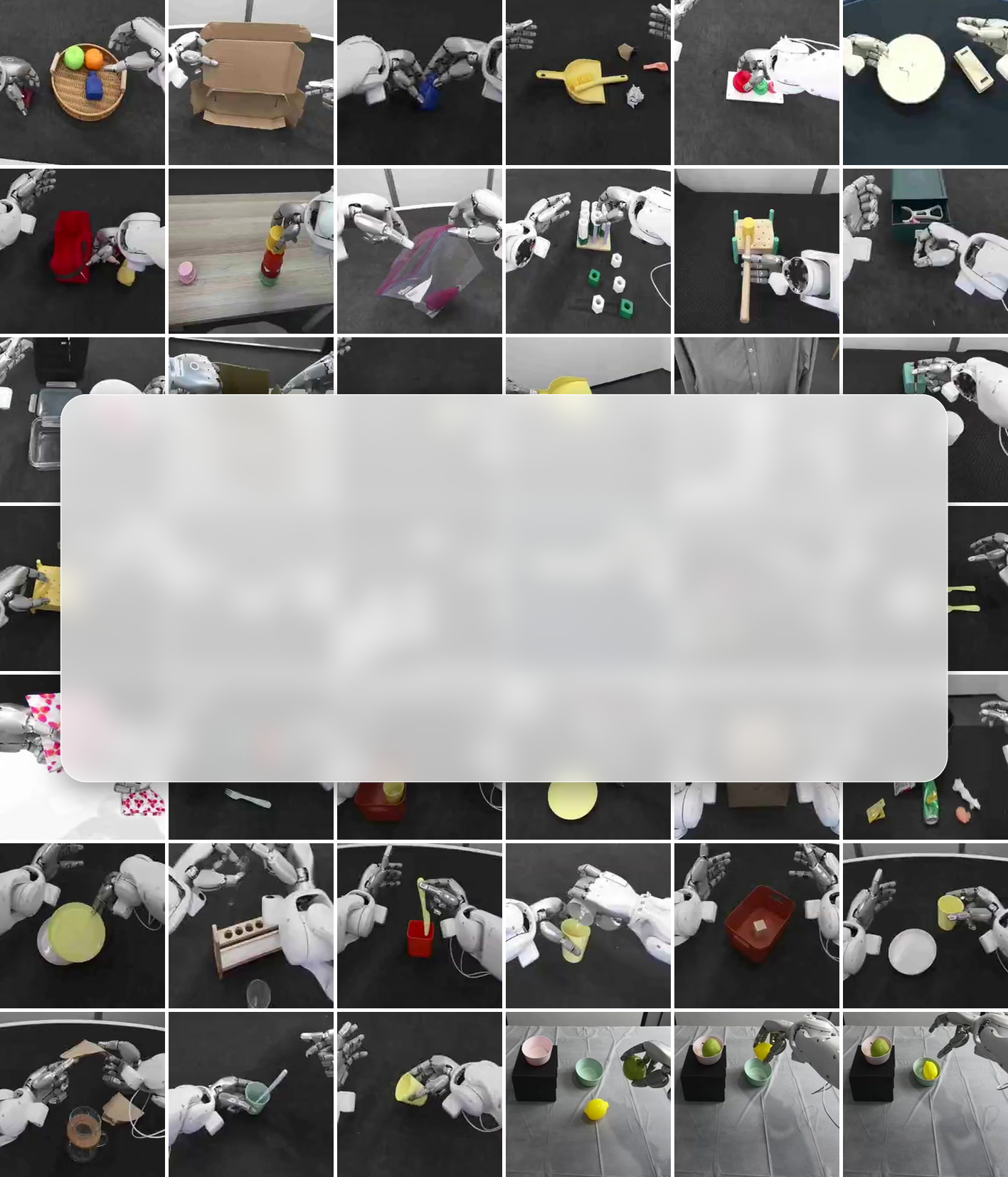}};
  \end{scope}
  \node[anchor=base, font=\sffamily\bfseries\fs{13.5}] at (2.19,6.64) {\textcolor{ink}{Sharpa}\textcolor{cdemoD}{Dex}\hspace{0.10cm}{\mdseries\fs{8.4}\textcolor{ink!72!csub}{v1.0}}};
  \node[anchor=base, font=\sffamily\fs{7.1}, text=ink!72!csub] at (2.19,6.315) {real-robot teleoperation dataset};
  \stat{0.93}{\nhours}{hours}
  \stat{2.19}{\ndemos}{demonstrations}
  \stat{3.45}{\ntasks}{tasks}
  \draw[cdemo, line width=0.9pt, rounded corners=0.8pt] (2.2057,3.8154) rectangle (4.357,4.5116);
  \node[tagp, fill=cdemo, fill opacity=0.94] at (2.1977,4.5196) {\method};
  \ribbondown{0.42}{3.775}{2.665}
  \node[anchor=base west, text=cdemoD] at (0.68,3.44) {{\sffamily\bfseries\fs{8.6}211,647}\hspace{2.6pt}{\sffamily\bfseries\fs{6.5}contact snippets}};
  \ribbonup{3.98}{2.655}{3.795}
  \node[anchor=base east, font=\sffamily\bfseries\fs{6.5}, text=cdemoD] at (3.74,3.06) {new demonstrations};
  \node[anchor=base east, font=\sffamily\fs{5.8}, text=csub] at (3.74,2.835) {without teleoperation};
  \softshadow{0.165}{0.15}{4.215}{2.62}{3pt}
  \fill[white, rounded corners=3pt] (0.165,0.15) rectangle (4.215,2.62);
  \node[anchor=base west, font=\sffamily\bfseries\fs{8.3}, text=ink] at (0.32,2.285) {Data engine};
  \node[anchor=south west] at (0.32,0.71) {\includegraphics[width=1.80cm]{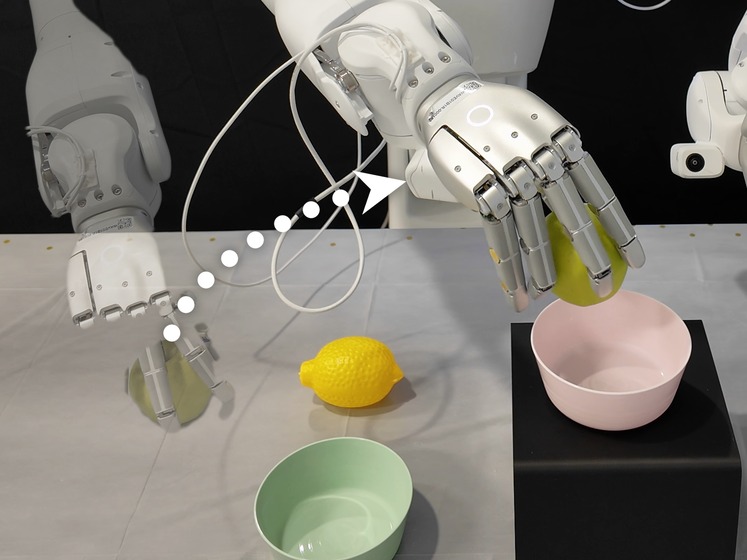}};   %
  \node[tagp] at (0.32,2.06) {New task};
  \draw[cdemo, line width=0.75pt] (2.20,1.385) -- (2.32,1.385);
  \draw[tarr] (2.55,1.385) -- (2.685,1.385);
  \fill[cdemo] (2.435,1.385) circle (0.105);
  \draw[white, line width=0.8pt, line cap=round, line join=round] (2.385,1.385) -- (2.42,1.345) -- (2.49,1.43);
  \plaincard{2.87}{0.83}{1.25}{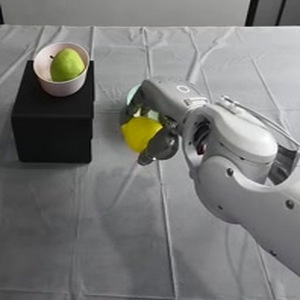}
  \plaincard{2.81}{0.77}{1.25}{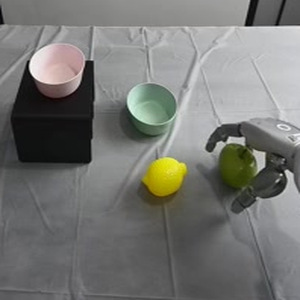}
  \foreach \e in {0.008,0.016,...,0.048}
    \fill[ink, opacity=0.02, rounded corners=1.8pt] ({2.71-\e},{0.67-1.9*\e}) rectangle ({4.04+\e},{2.00+0.1*\e});
  \plaincard{2.75}{0.71}{1.25}{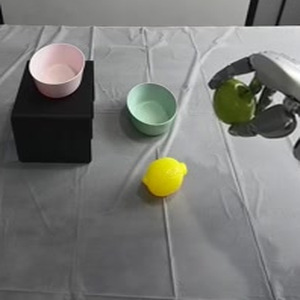}
  \node[rlab] at (2.19,0.41) {Verified runs become demonstrations};

  \node[anchor=south west] at (\herox,\heroy) {\includegraphics[height=\heroh cm]{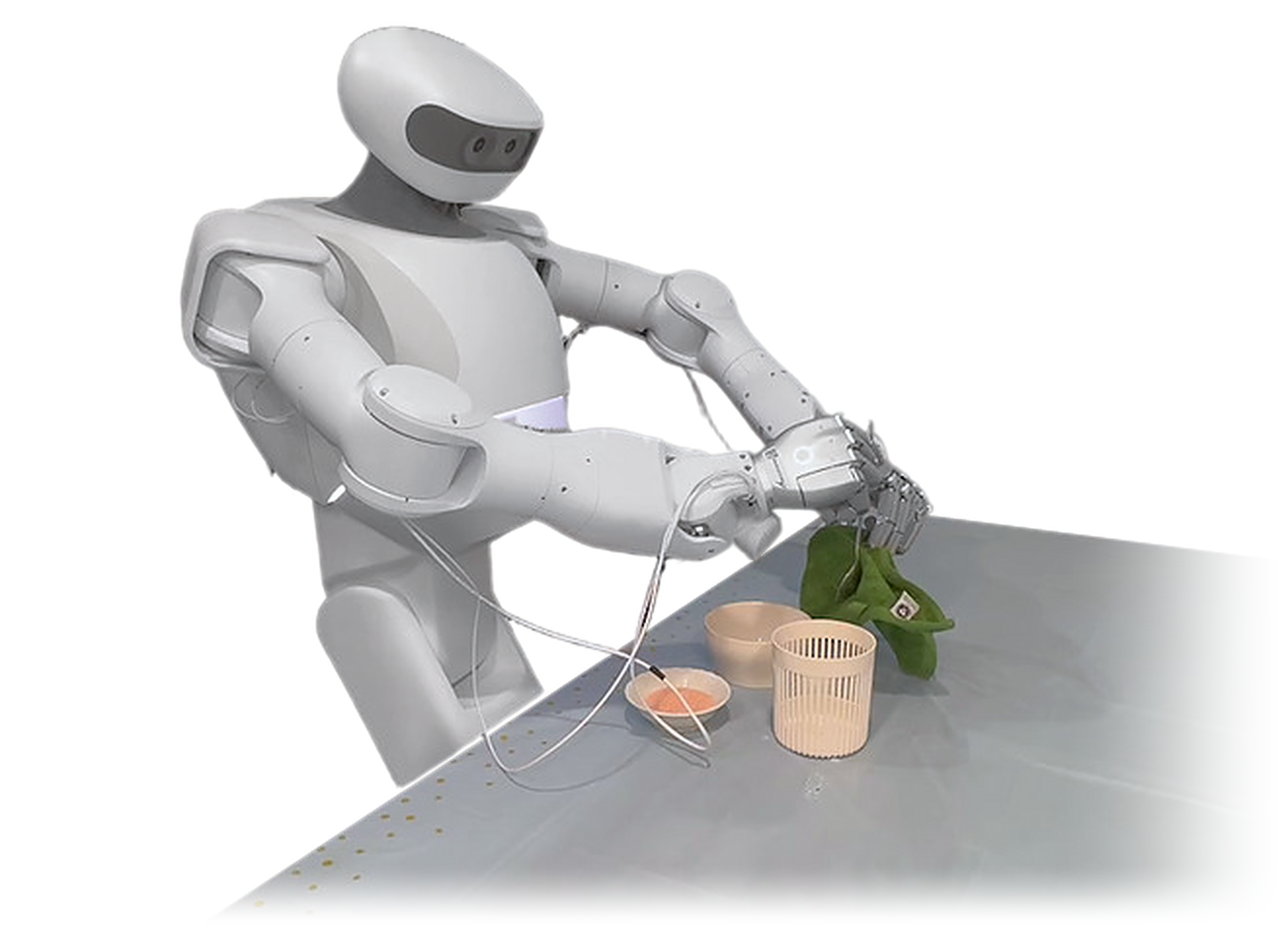}};
  \node[anchor=base west, font=\sffamily\bfseries\fs{20.5}, text=ink] at (4.745,7.60)
    {\textcolor{cdemo}{D}ataset \textcolor{cdemo}{a}s};
  \node[anchor=base west, font=\sffamily\bfseries\fs{20.5}, text=ink] at (4.745,6.84) {\textcolor{cdemo}{P}\kern-0.02em olicy};
  \fill[cdemo] (4.775,6.53) rectangle ++(0.62,0.045);
  \node[anchor=base west, font=\sffamily\fs{9.2}, text=csub] at (4.775,6.11) {Generalizing Dexterity};
  \node[anchor=base west, font=\sffamily\fs{9.2}, text=csub] at (4.775,5.72) {through {\bfseries\color{cdemo}Agentic Composition}};

  \node[ttl] at (4.765,4.72) {Three paradigms};
  \foreach \xa/\xb in {4.765/7.565, 7.665/10.465} {
    \shade[rounded corners=3pt, top color=fnA, bottom color=fnB] (\xa,0.015) rectangle (\xb,4.50);
    \begin{scope}
      \clip[rounded corners=3pt] (\xa,0.015) rectangle (\xb,4.50);
      \fill[fband] (\xa,0.015) rectangle (\xb,0.605);
    \end{scope}
  }
  \shade[rounded corners=3pt, top color=fmA, bottom color=fmB] (10.565,0.015) rectangle (13.365,4.50);
  \begin{scope}
    \clip[rounded corners=3pt] (10.565,0.015) rectangle (13.365,4.50);
    \fill[cdemo] (10.565,0.015) rectangle (13.365,0.605);
  \end{scope}
  \draw[rounded corners=3pt, draw=cdemo, line width=0.7pt] (10.565,0.015) rectangle (13.365,4.50);
  \node[phead, text=ink] at (6.165,4.185) {Imitation learning};
  \node[phead, text=ink] at (9.065,4.185) {Code as policy};
  \node[phead, text=cdemoD] at (11.965,4.185) {\method\ (ours)};

  \begin{scope}[shift={(4.740,0.03)}]
    \democard{0.925}{3.52}{11}{1.1}{0.6875}{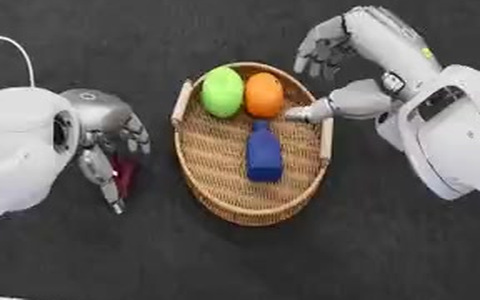}
    \democard{1.925}{3.52}{-11}{1.1}{0.6875}{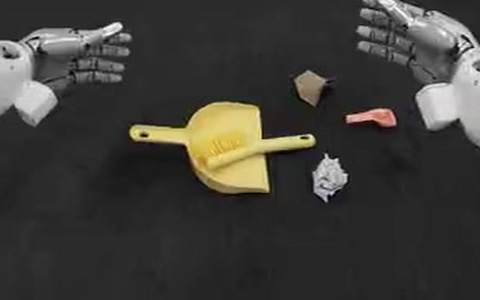}
    \democard{1.425}{3.61}{0}{1.1}{0.6875}{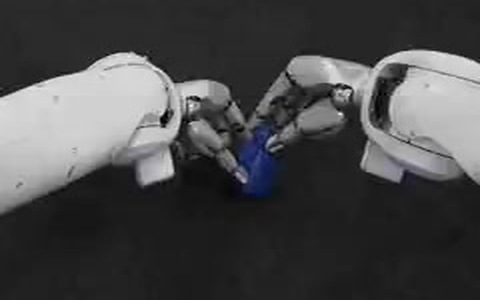}
    \node[lab] at (1.425,2.8) {demonstrations per task};
    \draw[tarr] (1.425,2.69) -- (1.425,2.46);
    \softshadow{0.175}{1.4}{2.675}{2.42}{3pt}
    \fill[white, rounded corners=3pt] (0.175,1.4) rectangle (2.675,2.42);
    \node[mtitle, text=ink] at (1.425,2.17) {Trained policy};
    \tnet{1.425}{1.74}{0.85}{cdemo}
    \draw[tarr] (1.425,1.37) -- (1.425,1.21);
    \begin{scope}[shift={(1.355,0.925)}]
      \fill[cdemo!32] (-0.21,0.17) -- (-0.21,-0.17) arc[start angle=180, end angle=360, x radius=0.21, y radius=0.06] -- (0.21,0.17) -- cycle;
      \fill[cdemo!70] (0,0.17) ellipse[x radius=0.21, y radius=0.06];
      \foreach \y in {0.055,-0.06} \draw[fnB, line width=0.65pt] (-0.21,\y) arc[start angle=180, end angle=360, x radius=0.21, y radius=0.06];
      \filldraw[fill=white, draw=cdemo, line width=0.7pt] (0.25,-0.12) circle (0.135);
      \draw[-{Stealth[length=2pt,width=2.2pt]}, cdemo, line width=0.65pt] (0.325,-0.12) arc[start angle=0, end angle=285, radius=0.075];
    \end{scope}
  \end{scope}
  \node[outc, text=csub] at (6.165,0.375) {task-specific data};
  \node[outc, text=csub] at (6.165,0.14) {and retraining};

  \begin{scope}[shift={(4.790,0.03)}]
    \begin{scope}[yshift=0.03cm]
    \softshadow{3.425}{3.05}{5.125}{3.93}{2.5pt}
    \fill[white, rounded corners=2.5pt] (3.425,3.05) rectangle (5.125,3.93);
    \begin{scope}
      \clip[rounded corners=2.5pt] (3.425,3.05) rectangle (5.125,3.93);
      \fill[cagent!13] (3.425,3.77) rectangle (5.125,3.93);
    \end{scope}
    \foreach \i in {0,1,2} \fill[cagent!55] (3.53+0.075*\i,3.85) circle (0.026);
    \fill[cagent!26, rounded corners=2pt] (4.2,3.51) rectangle (5.03,3.69);
    \draw[white, line width=0.95pt, line cap=round] (4.29,3.6) -- (4.88,3.6);
    \fill[cagent, rounded corners=1pt] (3.484,3.184) rectangle ++(0.172,0.172);   %
    \sparkle{3.57}{3.27}{0.56}{white}
    \draw[fill=white, draw=cagent!45, line width=0.45pt, rounded corners=2pt] (3.71,3.13) rectangle (4.93,3.43);
    \draw[cagent!45, line width=0.85pt, line cap=round] (3.79,3.335) -- (4.4,3.335);
    \draw[cagent!45, line width=0.85pt, line cap=round] (3.79,3.225) -- (4.7,3.225);
    \end{scope}
    \node[lab] at (4.275,2.8) {language model};
    \draw[carr] (4.275,2.69) -- (4.275,2.46);
    \softshadow{3.025}{1.4}{5.525}{2.42}{3pt}
    \fill[white, rounded corners=3pt] (3.025,1.4) rectangle (5.525,2.42);
    \node[mtitle, text=ink] at (4.275,2.17) {Gripper-level code};
    \node[code] at (3.52,1.86) {move\_to(cap)};
    \node[code] at (3.52,1.6) {close\_gripper()};
    \node[code, anchor=base east, text=cmute, font=\figcode\fs{5.2}] at (3.40,1.86) {1};
    \node[code, anchor=base east, text=cmute, font=\figcode\fs{5.2}] at (3.40,1.6) {2};
    \draw[carr] (4.275,1.37) -- (4.275,1.21);
    \begin{scope}[shift={(4.275,0.045)}]
      \foreach \tA in {-0.4,0,0.4} {
        \draw[cagent!55, line width=0.45pt] (0,1.12) -- (\tA,0.97);
        \foreach \tB in {-0.15,0,0.15} {
          \draw[cagent!55, line width=0.4pt] (\tA,0.97) -- ({\tA+\tB},0.8);
          \foreach \tC in {-0.045,0,0.045}
            \draw[cagent!42, line width=0.35pt] ({\tA+\tB},0.8) -- ({\tA+\tB+\tC},0.7);
          \fill[cagent!70] ({\tA+\tB},0.8) circle (0.026);
        }
        \fill[cagent!85] (\tA,0.97) circle (0.032);
      }
      \fill[cagent] (0,1.12) circle (0.04);
    \end{scope}
  \end{scope}
  \node[outc, text=csub] at (9.065,0.375) {dexterous search};
  \node[outc, text=csub] at (9.065,0.14) {space too large};

  \begin{scope}[shift={(4.840,0.03)}]
    \begin{scope}[yshift=0.03cm]
    \fill[ink!88!white, rounded corners=1.6pt] (5.856,3.02) rectangle (8.394,3.72);
    \foreach \i in {0,...,15} {
      \fill[white!92!ink, rounded corners=0.3pt] (5.9+0.155*\i,3.645) rectangle ++(0.07,0.04);
      \fill[white!92!ink, rounded corners=0.3pt] (5.9+0.155*\i,3.055) rectangle ++(0.07,0.04);
    }
    \photofill{5.916}{3.14}{0.567}{0.46}{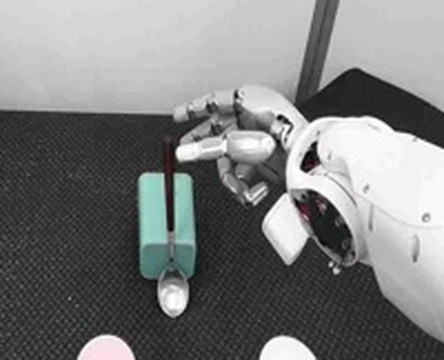}
    \photofill{7.767}{3.14}{0.567}{0.46}{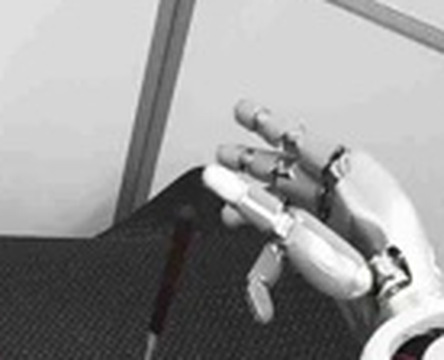}
    \foreach \x in {6.508,7.742} \draw[cdemo, line width=0.65pt, dash pattern=on 1.3pt off 1pt] (\x,3.02) -- (\x,3.76);
    \begin{scope}[shift={(7.125,3.62)}, rotate=-5]
      \foreach \e in {0.008,0.016,...,0.056}
        \fill[ink, opacity=0.03, rounded corners=1.8pt] ({-0.642-\e},{-0.29-2.2*\e}) rectangle ({0.642+\e},{0.29+0.1*\e});
      \fill[ink!88!white, rounded corners=1.6pt] (-0.642,-0.29) rectangle (0.642,0.29);
      \begin{scope}
        \clip[rounded corners=1pt] (-0.592,-0.23) rectangle (-0.025,0.23);
        \node[transform shape] at (-0.3085,0) {\includegraphics[width=0.567cm,height=0.46cm]{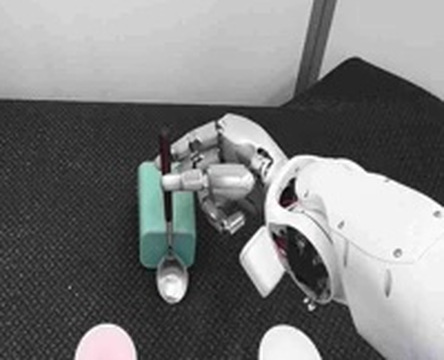}};
      \end{scope}
      \begin{scope}
        \clip[rounded corners=1pt] (0.025,-0.23) rectangle (0.592,0.23);
        \node[transform shape] at (0.3085,0) {\includegraphics[width=0.567cm,height=0.46cm]{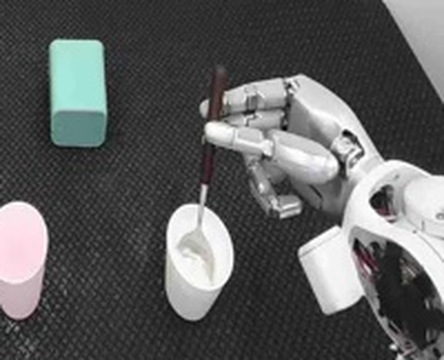}};
      \end{scope}
      \draw[cdemo, line width=1pt, rounded corners=1.6pt] (-0.642,-0.29) rectangle (0.642,0.29);
    \end{scope}
    \end{scope}
    \node[lab, font=\sffamily\bfseries\fs{6.6}, text=cdemoD] at (7.125,2.8) {contact snippets};
    \draw[tarr] (7.125,2.69) -- (7.125,2.46);
    \softshadow{5.875}{1.4}{8.375}{2.42}{3pt}
    \fill[white, rounded corners=3pt] (5.875,1.4) rectangle (8.375,2.42);
    \node[mtitle, text=ink] at (7.125,2.17) {Coding agent};
    \begin{scope}[shift={(6.39,1.73)}]
      \coordinate (s1) at (-0.33,0.16); \coordinate (s2) at (-0.06,0.25); \coordinate (s3) at (0.24,0.15);
      \coordinate (s4) at (-0.3,-0.14); \coordinate (s5) at (0.0,-0.04); \coordinate (s6) at (0.31,-0.16);
      \coordinate (s7) at (0.03,-0.27);
      \draw[cline, line width=0.45pt] (s1) -- (s2) (s2) -- (s3) (s1) -- (s4) (s2) -- (s5) (s4) -- (s7) (s7) -- (s6) (s3) -- (s6) (s1) -- (s5);
      \draw[cdemo, line width=1.1pt, line cap=round, line join=round] (s4) -- (s5) -- (s3);
      \draw[cdemo, line width=1.1pt, line cap=round] (s5) -- (s6);
      \foreach \n in {s1,s2,s7} \filldraw[fill=white, draw=cdemoM, line width=0.55pt] (\n) circle (0.06);
      \foreach \n in {s4,s5,s3,s6} \filldraw[fill=cdemo, draw=white, line width=0.45pt] (\n) circle (0.072);
    \end{scope}
    \node[code] at (6.90,1.86) {\textcolor{cdemoD}{\bfseries grasp}(bottle)};
    \node[code] at (6.90,1.6) {\textcolor{cdemoD}{\bfseries unscrew}(cap)};
    \draw[tarr] (7.125,1.37) -- (7.125,1.23);
    \foreach \k/\f in {0/A_b1_off, 1/A_pp_1, 2/B_s2} {
      \pgfmathsetmacro{\xs}{6.405+0.5*\k}
      \photofill{\xs}{0.715}{0.44}{0.44}{figures/fig3/\f.jpg}
    }
    \draw[cdemo, line width=0.7pt, rounded corners=2.2pt] (6.365,0.68) rectangle (7.885,1.19);
  \end{scope}
  \node[outc, text=white] at (11.965,0.375) {generalizes};
  \node[outc, text=white] at (11.965,0.14) {without training};

  \shade[rounded corners=3pt, top color=fnA, bottom color=fnB] (13.765,0.015) rectangle (18.115,8.885);
  \node[ttl] at (13.915,\ryT) {On a real robot};
  \node[ghd] at (13.915,\ryHa) {New long-horizon task};
  \rphoto{13.915}{\ryA}{1.3167}{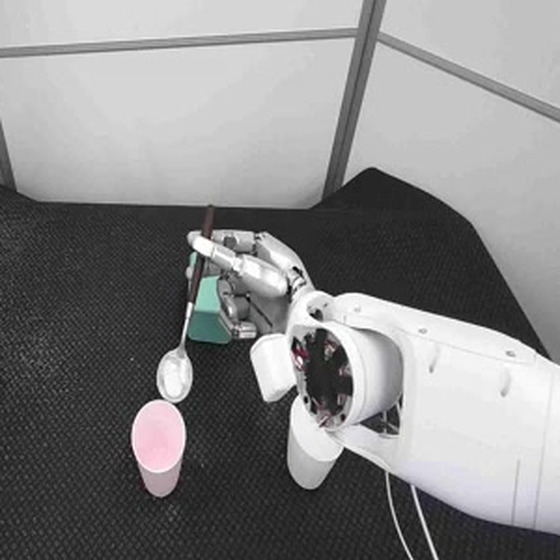}  \node[tagp, fill=cdemo, fill opacity=0.94] at (13.915,\ryA+1.3167) {Dataset};
  \rphoto{15.2817}{\ryA}{1.3167}{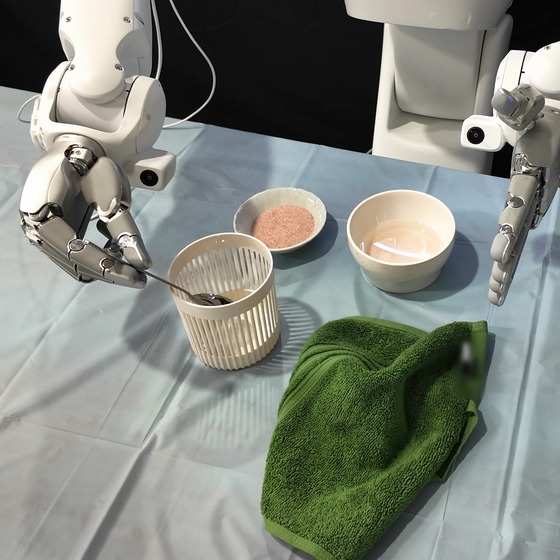}       \stagetag{15.2817}{\ryA+1.3167}{1}{Grasp}{cdemo}
  \rphoto{16.6483}{\ryA}{1.3167}{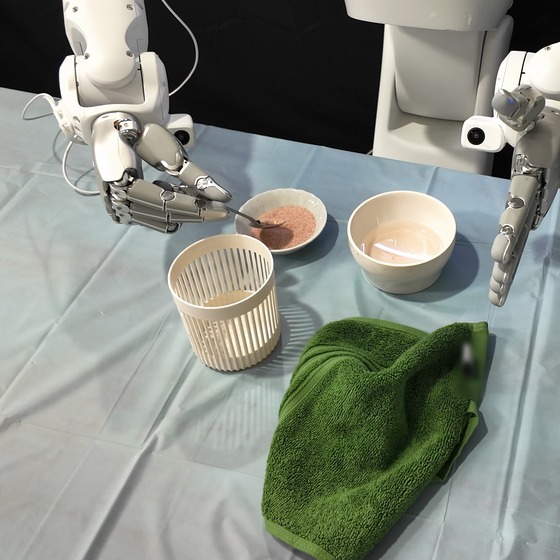}       \stagetag{16.6483}{\ryA+1.3167}{2}{Scoop}{cdemo}
  \rphoto{13.915}{\ryB}{1.3167}{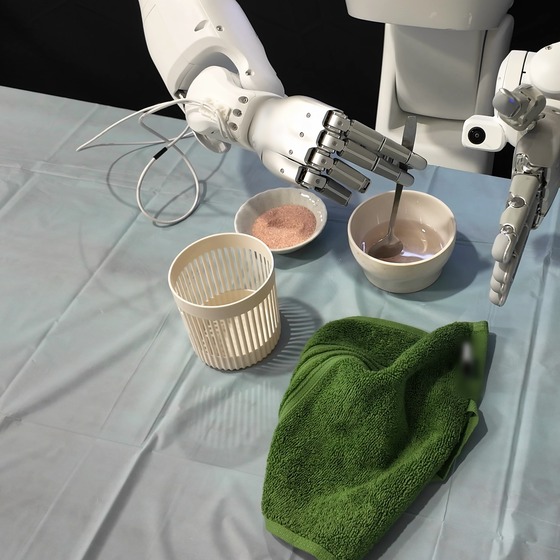}        \stagetag{13.915}{\ryB+1.3167}{4}{Stir}{cagent}
  \rphoto{15.2817}{\ryB}{1.3167}{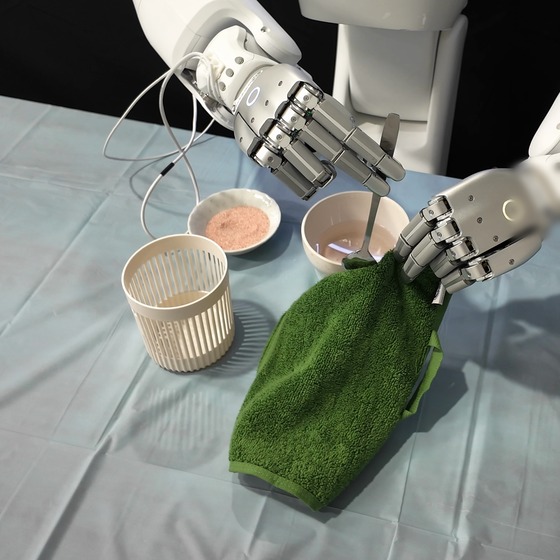}       \stagetag{15.2817}{\ryB+1.3167}{6}{Wipe}{cdemo}
  \rphoto{16.6483}{\ryB}{1.3167}{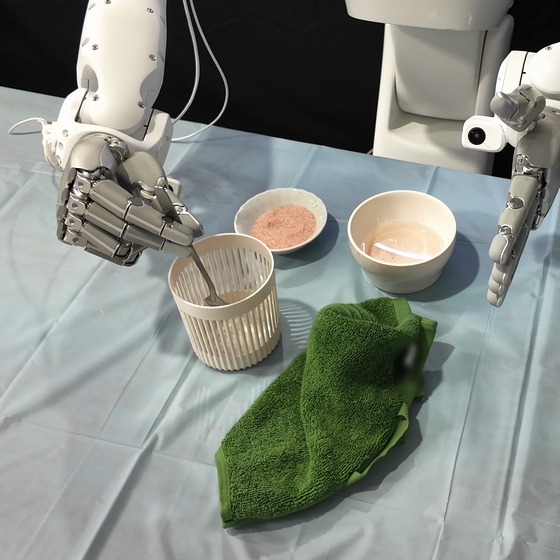}       \stagetag{16.6483}{\ryB+1.3167}{8}{Return}{cagent}
  \seammark{15.2567}{\ryA+0.6583}
  \node[rlab, anchor=base west] at (13.915,\ryLa) {Eight-stage task};
  \node[leg, anchor=base east] (lc) at (17.965,\ryLa) {code};
  \fill[cagent] ([xshift=-4.6pt,yshift=0.2pt]lc.base west) rectangle ++(0.105,0.105);
  \node[leg, anchor=base east] (ls) at ([xshift=-8.5pt]lc.base west) {snippet};
  \fill[cdemo] ([xshift=-4.6pt,yshift=0.2pt]ls.base west) rectangle ++(0.105,0.105);
  \node[ghd] at (13.915,\ryHb) {Unseen objects and scenes};
  \rphoto{13.915}{\ryC}{1.3167}{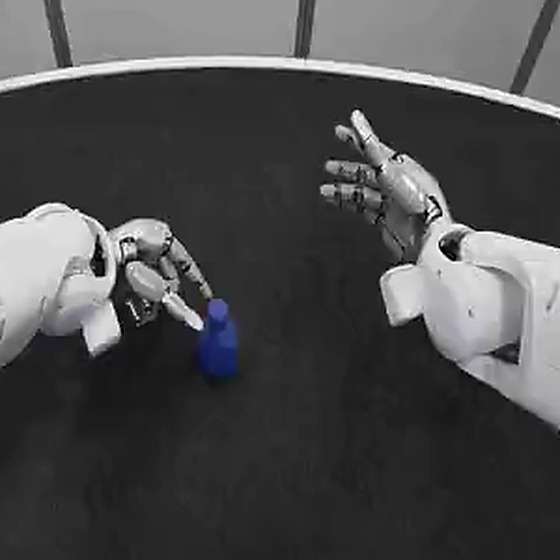}   \node[tagp, fill=cdemo, fill opacity=0.94] at (13.915,\ryC+1.3167) {Dataset};
  \rphoto{15.2817}{\ryC}{1.3167}{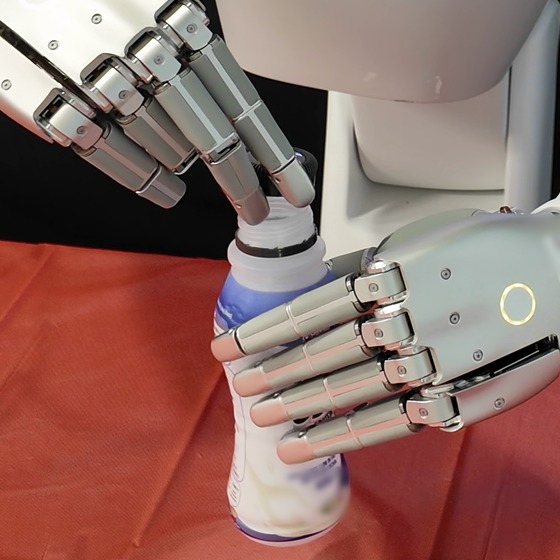}   \node[tagp] at (15.2817,\ryC+1.3167) {Bottle 1};
  \rphoto{13.915}{\ryD}{1.3167}{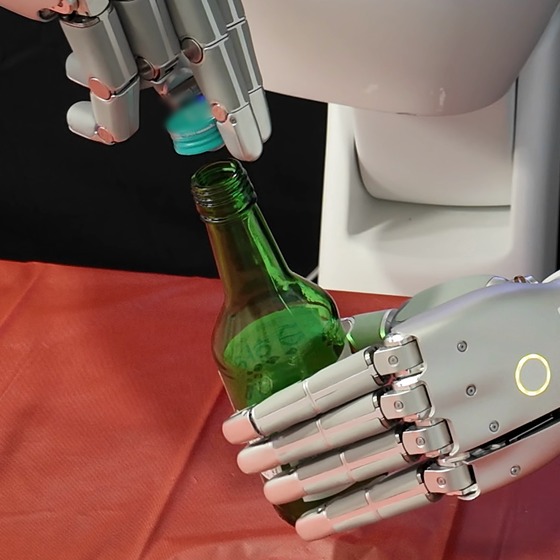}    \node[tagp] at (13.915,\ryD+1.3167) {Bottle 2};
  \rphoto{15.2817}{\ryD}{1.3167}{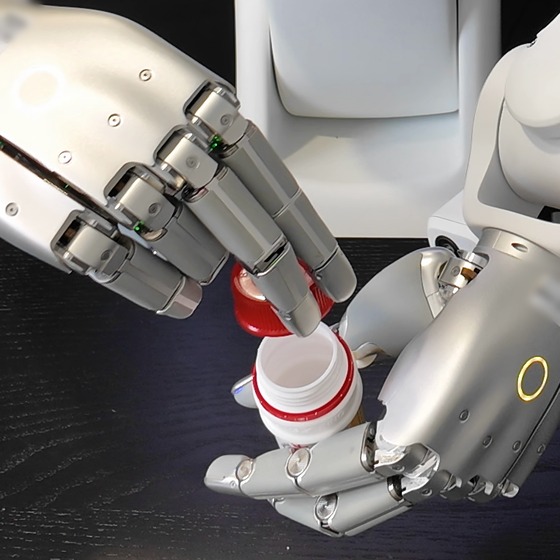}   \node[tagp] at (15.2817,\ryD+1.3167) {Bottle 3};
  \seammark{15.2567}{\ryC+0.6583}
  \rphoto{16.6483}{\ryC}{1.3167}{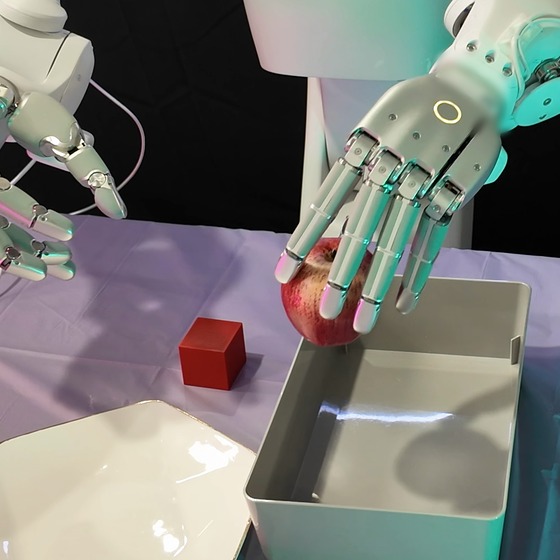}     \node[tagp] at (16.6483,\ryC+1.3167) {Pick apple};
  \rphoto{16.6483}{\ryD}{1.3167}{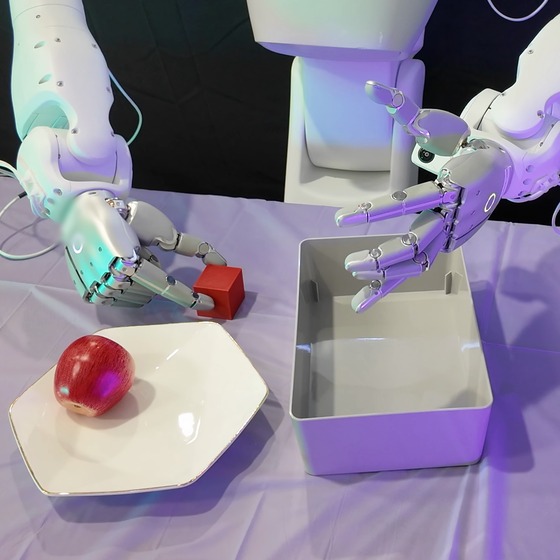}     \node[tagp] at (16.6483,\ryD+1.3167) {Pick block};
  \draw[cline, line width=0.4pt] (13.915,\ryD-0.075) -- (16.5983,\ryD-0.075);
  \draw[cline, line width=0.4pt] (16.6483,\ryD-0.075) -- (17.965,\ryD-0.075);
  \node[rlab] at (15.2567,\ryLb) {Cap unscrewing};
  \node[rlab] at (17.3067,\ryLb) {Flashing light};

  \flowmark{4.565}{7.20}{cdemo}
  \flowmark{13.565}{7.20}{cflow}
\end{tikzpicture}}
\captionof{figure}{\textbf{Dataset as Policy (\method).} We segment a public teleoperation dataset into \cprims, which a coding agent composes into programs for new tasks without policy training. \emph{Left:} the dataset, which supplies the snippets. \emph{Center:} \method versus imitation learning and code as policy. \emph{Right:} real-robot runs on a new eight-stage task, on three unseen bottles, and under flashing light. Finally, verified runs of \method teach a VLA model a new task.}
\label{fig:teaser}
\end{center}

%% file: sec/abstract.tex
Imitation learning has brought fine manipulation to multi-fingered robot hands, but every new object, scene, or task still calls for new teleoperated demonstrations and further training.
Coding agents built on large language models follow new instructions without robot data, yet they struggle to produce the contact-rich finger motion that dexterous manipulation requires.
We present \textbf{D}ataset \textbf{a}s \textbf{P}olicy (\textbf{\method}), in which a coding agent adapts and composes contact motions from human demonstrations into programs for new tasks.
We segment a public $\nhours$-hour teleoperation dataset of two $22$-DoF tactile hands at changes in hand--object contact into \cprims, short segments in which a hand grasps, manipulates, or releases an object.
Snippets with compatible hand states are linked into a graph, so that motions from different demonstrations can be composed.
Given a new instruction, the agent plans a path on this graph, fits each snippet to the object with stereo vision and fingertip touch, and writes the motions that no snippet covers.
On a real robot, \method unscrews the caps of three unseen bottles, picks and places under flashing colored light, and completes an eight-stage task absent from the dataset, without policy training or new demonstrations.
Over these tasks, it succeeds in $80\%$ of trials, against $18\%$ for a coding agent without \cprims and $0\%$ for a VLA model fine-tuned on the same dataset.
\method also turns verified runs into demonstrations that teach a VLA model a new task, which the model then performs faster than \method.

%% file: sec/1_intro.tex
\section{Introduction}
\label{sec:intro}

Dexterous robotic hands have acquired fine manipulation skills, such as screwing in a light bulb or opening a lock, through imitation learning from teleoperated demonstrations~\citep{TRex}.
These skills, however, are confined to the demonstrated conditions, and how to extend them to unseen scenes, unseen objects, and new tasks without new demonstrations remains an open problem.

Imitation learning, as typified by vision-language-action (VLA) models~\citep{pi0,pi05,GR00T,TRex}, trains a policy end to end\citepextra{MARSPolicy,TOPS}, from images and language instructions to robot actions.
Such a policy reproduces the dexterous finger motions of its demonstrations~\citep{jia2026ode}, but it encodes them jointly with the scenes, objects, and task sequences seen in training\citepextra{FeedbackWM}.
On LIBERO-PRO, some evaluated VLA models drop from over $90\%$ success on the original LIBERO suites to $0\%$ under object-position perturbations~\citep{LIBEROPRO}.
Extending such policies to new tasks can require additional demonstrations and fine-tuning.

\textbf{C}ode \textbf{a}s \textbf{p}olicy (\textbf{CaP}) generalizes more broadly, since a coding agent draws on the reasoning of a large vision-language model to write and revise robot programs~\citep{CaP,CaPX,ASPIRE,MAESTRO,AGP,EmbodiedSWE}.
The agent, however, has to explore the motion from scratch.
For a dexterous hand, the space to explore comprises $22$ degrees of freedom (DoF) and exponentially many finger--object contact configurations~\citep{ContactModes}, while precise contact admits only a narrow set of successful motions.
Even with the few DoF of a gripper, the top-ranked model on a benchmark~\citep{RoboDojo} passes only $4\%$ of its precision trials~\citep{AstraEval}, so exploring dexterous manipulation from scratch remains difficult.

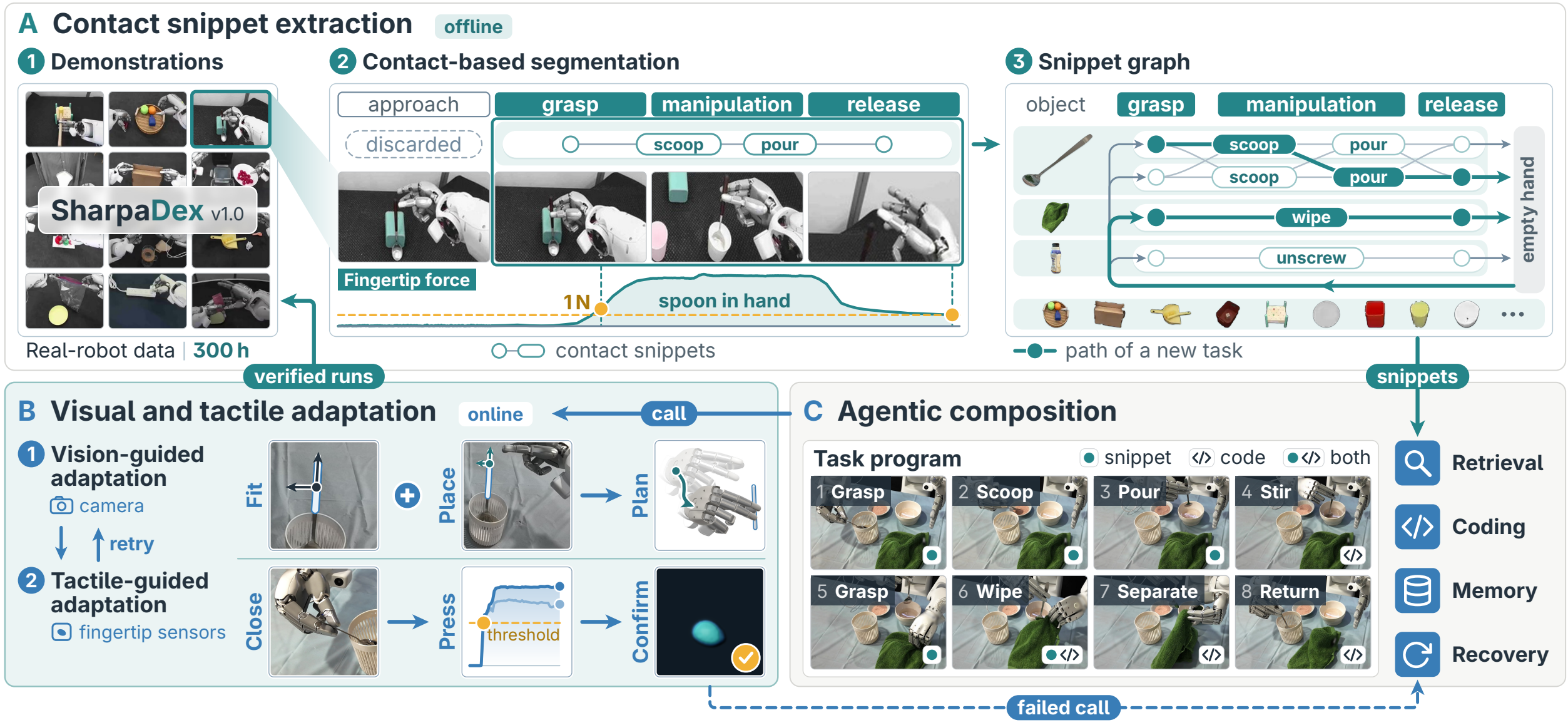
\begin{figure*}[t]
  \centering
  \input{figures/fig2_method}
  \caption{\textbf{Overview of \method.} \textbf{(A)}~Demonstrations are segmented at each hand's contact events (one shown, time rescaled per phase). The resulting snippets become nodes of a \pgraph, linked when their hand states are compatible. \textbf{(B)}~Vision-guided adaptation relocates a snippet's contact onto the perceived object by fitting its shape, placing the contact frame at the agent-chosen placement, and planning the wrist trajectory. Tactile-guided adaptation then scales each finger's demonstrated closing until the fingertips make the demonstrated contact, which is confirmed by the tactile image (data from real-robot runs). A failed contact is retried at a new placement, and if it fails again the call returns to the agent. \textbf{(C)}~The coding agent plans a graph path per hand and writes the task program, which retrieves snippets, codes the motions no snippet covers, recovers from failures, and records what worked for each object.}
  \label{fig:method}
\end{figure*}

To guide a coding agent toward the narrow set of successful motions, prior motion knowledge is valuable~\citep{Encore}.
We therefore propose \textbf{D}ataset \textbf{a}s \textbf{P}olicy (\textbf{\method}), in which a teleoperation dataset supplies the contact motion and the agent adapts and composes this motion into task programs.
To generalize the Sharpa hand across tasks, we use its public dataset, SharpaDex~v1.0~\citep{SharpaDex}, whose $\nhours$ hours of real-world demonstrations are recorded with the same hand.
First, we segment each demonstration into short sub-trajectories of the hands, delimited by contact changes, in which the hands interact with an object.
The coding agent can reuse such sub-trajectories like code snippets in a program, so we call them \emph{\cprims}.
Second, \method adapts each \cprim to the object at hand.
Visual perception estimates the pose and size of the object and aligns the snippet with it before contact, and tactile feedback then verifies the contact and triggers a corrected attempt if the motion fails.
Finally, the coding agent composes the adapted snippets into a task program.
It chains snippets from different demonstrations whenever the hand motion at the end of one is compatible with that at the start of the next, plans the arm motion between them, and revises the program after a failure.

We hypothesize that \method (\textbf{H1}) transfers the contact motions of a dataset zero-shot to unseen scenes and unseen objects, (\textbf{H2}) composes these motions into complex long-horizon tasks absent from the dataset, (\textbf{H3}) succeeds more often than a VLA model under varying environmental conditions and completes tasks more reliably than CaP, which lacks prior motion knowledge and struggles to explore a redundant action space, and (\textbf{H4}) serves as a data engine that replaces costly dexterous teleoperation and collects data from which VLA models learn new tasks and, without the pauses of the agent, perform them faster.
As preliminary evidence, \method, without policy training, unscrews the caps of three unseen bottles, picks and places under unseen lighting, and completes an eight-stage long-horizon task composed from two source tasks, with a success rate of $80\%$, whereas a coding agent without \cprims reaches $18\%$ and a VLA model fine-tuned on the same dataset completes none.
Moreover, $50$ executions that \method collects by itself teach the VLA model a new task, on which the model succeeds in $9$ of $10$ trials and \bybuild{completes it}{which it completes} faster than \method.

%% file: figures/fig2_method.tex
\input{figures/fig2_data}
\input{figures/fig2_press}
\colorlet{cdemoM}{cdemo!45!white}   %
\definecolor{fblue}{HTML}{397DB7}   %
\definecolor{fyel}{HTML}{F2B134}    %
\definecolor{fyelD}{HTML}{A9780A}   %
\definecolor{pexec}{HTML}{EBF4F4}\definecolor{pexecL}{HTML}{93C2C1}
\resizebox{\textwidth}{!}{%
\begin{tikzpicture}[x=1cm, y=-1cm, line cap=round, line join=round,
    every node/.style={inner sep=0pt, outer sep=0pt, text=ink, font=\sffamily\fs{6}},
    arr/.style={-{Stealth[length=3.6pt, width=3.0pt, inset=0.9pt]}},
    big/.style={-{Stealth[length=5.4pt, width=4.8pt, inset=1.3pt]}, line width=1.3pt},
    hb/.style 2 args={inner ysep=0pt, text height={#1*0.5cm+0.33*#2pt}, text depth={#1*0.5cm-0.33*#2pt}},
    ptitle/.style={anchor=base west, font=\sffamily\bfseries\fs{9.5}},
    mode/.style={anchor=base west, font=\sffamily\bfseries\fs{6.3}, inner xsep=3pt, inner ysep=1.7pt, rounded corners=2pt},
    stitle/.style={anchor=base west, font=\sffamily\bfseries\fs{7.6}},
    body/.style={anchor=base west, font=\sffamily\fs{6}, text=csub},
    card/.style={rounded corners=2.2pt, fill=white, draw=cline, line width=0.3pt},
    tag/.style={anchor=north west, hb={0.25}{6}, inner xsep=1.9pt, rounded corners=1.1pt, fill=ink, fill opacity=0.78,
                text opacity=1, text=white, font=\sffamily\bfseries\fs{6}},
    num/.style={circle, minimum size=0.31cm, font=\sffamily\bfseries\fs{6.6}, text=white},
    fpill/.style={anchor=center, rounded corners=4pt, hb={0.29}{6.6}, inner xsep=3.6pt, text=white, font=\sffamily\bfseries\fs{6.6}},
    hl/.style={fill=fyel!45, rounded corners=1.5pt, inner xsep=2.4pt, inner ysep=1.4pt},
    ilab/.style={anchor=base west, font=\sffamily\bfseries\fs{7.2}},
    isub/.style={anchor=base west, font=\sffamily\fs{5.6}, text=csub}]
  \useasboundingbox (0,0) rectangle (18.13,8.32);

  \def\PAxo{0.05}\def\PAxi{18.08}\def\PAyo{0.03}\def\PAyi{4.27}   %
  \def\PRyo{4.41}\def\PRyi{7.92}                                 %
  \def\PBxo{0.05}\def\PBxi{8.98}\def\PCxo{9.12}\def\PCxi{18.08}
  \def\TY{0.38}                                                  %
  \def\CT{0.96}\def\CB{3.88}\def\CAP{4.12}\def\HY{0.70}           %
  \def\Cao{0.20}\def\Cai{3.20}  \def\Cbo{3.80}\def\Cbi{11.18}      %
  \def\Cdo{11.61}\def\Cdi{17.93}                                 %
  \def\RTY{4.855}                                                %
  \def\Bxo{0.20}\def\Bxi{8.83}                                   %
  \def\TYa{5.08}\def\TYb{6.54}\def\TS{1.27}                      %
  \def\Kxo{9.27}\def\Kxi{15.92}                                   %
  \def\Kyo{\TYa}\pgfmathsetmacro\Kyi{\TYb+\TS}                    %
  \def\IX{16.37}\def\ILX{16.77}                                 %
  \pgfmathsetmacro\IYa{\Kyo+0.26}\pgfmathsetmacro\IYd{\Kyi-0.26}  %
  \pgfmathsetmacro\IYb{\IYa+(\IYd-\IYa)/3}\pgfmathsetmacro\IYc{\IYa+2*(\IYd-\IYa)/3}   %
  \pgfmathsetmacro\FY{(\PAyi+\PRyo)/2}                             %
  \def\LANE{8.165}                                               %
  \def\AXo{3.90}\def\AXi{11.08}                                  %
  \def\GLt{1.40}\def\GYa{1.66}\def\GTh{0.155}                   %
  \def\PHt{1.98}\def\PHb{3.02}                                   %
  \def\FB{3.76}\def\FS{0.60}                                    %

  \newsavebox{\figphbox}%
  \def\photo#1#2#3#4#5{\photofoc{#1}{#2}{#3}{#4}{#5}{0.5}{0.5}}
  \def\photofoc#1#2#3#4#5#6#7{%
    \sbox\figphbox{\includegraphics{#5}}%
    \pgfmathsetmacro\phk{max(#3/\wd\figphbox, #4/\ht\figphbox)*28.45274}%
    \pgfmathsetmacro\phw{\phk*\wd\figphbox/28.45274}\pgfmathsetmacro\phh{\phk*\ht\figphbox/28.45274}%
    \begin{scope}
      \clip[rounded corners=1.3pt] ({#1},{#2}) rectangle ++(#3,#4);
      \node[anchor=north west] at ({#1-(\phw-#3)*#6},{#2-(\phh-#4)*#7}) {\includegraphics[width=\phw cm,height=\phh cm]{#5}};
    \end{scope}
    \draw[rounded corners=1.3pt, line width=0.25pt, ink!30] ({#1},{#2}) rectangle ++(#3,#4);}
  \def\cframe#1#2#3#4#5{\cframefoc{#1}{#2}{#3}{#4}{#5}{0.5}{0.5}}
  \def\cframefoc#1#2#3#4#5#6#7{%
    \pgfmathsetmacro\cfk{max(#3/176,#4/110)}%
    \pgfmathsetmacro\cfla{3.7*#5}\pgfmathsetmacro\cfwa{3.6*#5}\pgfmathsetmacro\cflb{2.6*#5}\pgfmathsetmacro\cfwb{2.2*#5}%
    \begin{scope}[shift={({#1+(#3-176*\cfk)*#6},{#2+(#4-110*\cfk)*#7})}, x=\cfk cm, y=-\cfk cm]
      \foreach \tx/\ty in {49.6/84.4, 72.9/74.1, 49.6/49.4}
        \draw[white, line width=1.7*#5pt, -{Stealth[length=\cfla pt, width=\cfwa pt]}] (60.8,62.2) -- (\tx,\ty);
      \foreach \tx/\ty in {49.6/84.4, 72.9/74.1, 49.6/49.4}
        \draw[cdemoD, line width=0.75*#5pt, -{Stealth[length=\cflb pt, width=\cfwb pt]}] (60.8,62.2) -- (\tx,\ty);
      \node[circle, fill=white, draw=cdemoD, line width=0.6*#5pt, minimum size=0.11*#5cm] at (60.8,62.2) {};
    \end{scope}}
  \def\tick#1#2{\node[circle, fill=fyel, draw=white, line width=0.6pt, minimum size=0.32cm] at (#1,#2) {};
    \draw[white, line width=1.0pt] (#1-0.065,#2+0.002) -- (#1-0.018,#2+0.05) -- (#1+0.07,#2-0.055);}
  \def\mchip#1#2#3{\path[fill=white, draw=ink!22, line width=0.2pt, rounded corners=1.6pt] (#1-#3,#2-0.105) rectangle (#1+#3,#2+0.105);}
  \def\mdisc#1#2{\fill[cdemo] (#1,#2) circle (0.06);}
  \def\mcode#1#2{\draw[ink, line width=0.62pt, line cap=round, line join=round]
      (#1-0.048,#2-0.052) -- (#1-0.098,#2) -- (#1-0.048,#2+0.052) (#1+0.048,#2-0.052) -- (#1+0.098,#2) -- (#1+0.048,#2+0.052)
      (#1+0.022,#2-0.066) -- (#1-0.022,#2+0.066);}
  \def\mhwg{0.105}\def\mhwc{0.145}\def\mhwb{0.235}
  \def\markg#1#2{\mchip{#1}{#2}{\mhwg}\mdisc{#1}{#2}}
  \def\markc#1#2{\mchip{#1}{#2}{\mhwc}\mcode{#1}{#2}}
  \def\markb#1#2{\mchip{#1}{#2}{\mhwb}\mdisc{#1-0.125}{#2}\mcode{#1+0.085}{#2}}
  \newcount\figstepno\figstepno=0
  \def\step#1#2#3{\global\advance\figstepno by 1
    \node[num, fill=cdemo] at (#2+0.155,\HY) {\the\figstepno}; \node[stitle] at (#2+0.38,\HY+0.095) {#3};}

  \path[fill=white, draw=clineN, line width=0.4pt, rounded corners=3.2pt] (\PAxo,\PAyo) rectangle (\PAxi,\PAyi);
  \path[fill=pexec, draw=pexecL, line width=0.5pt, rounded corners=3.2pt] (\PBxo,\PRyo) rectangle (\PBxi,\PRyi);
  \path[fill=tagent, draw=clineN, line width=0.4pt, rounded corners=3.2pt] (\PCxo,\PRyo) rectangle (\PCxi,\PRyi);

  \node[ptitle] (ta) at (\PAxo+0.15,\TY) {\textcolor{cdemo}{A}\enspace Contact snippet extraction};
  \node[mode, fill=cdemo!14, text=cdemoD] at ([xshift=0.25cm]ta.base east) {offline};

  \step{1}{\Cao}{Demonstrations}
  \path[card] (\Cao,\CT) rectangle (\Cai,\CB);
  \def\DW{0.90}\def\DH{0.639}\def\DG{0.06}
  \pgfmathsetmacro\DXo{\Cao+0.09+2*(\DW+\DG)}\pgfmathsetmacro\DYo{\CT+0.092}
  \foreach \i/\r/\c in {15/0/0, 16/0/1, 14/0/2, 17/1/0, 18/1/1, 19/1/2, 20/2/0, 21/2/1, 22/2/2, 23/3/0, 24/3/1, 25/3/2}
    {\photo{\Cao+0.09+\c*(\DW+\DG)}{\DYo+\r*(\DH+\DG)}{\DW}{\DH}{figures/fig2/demo_\i.jpg}}
  \node[anchor=base west, font=\sffamily\fs{7}] at (\Cao+0.09,\CAP)
    {Real-robot data\hspace{0.09cm}{\color{cline}\rule[-0.035cm]{0.5pt}{0.215cm}}\hspace{0.09cm}{\bfseries\color{cdemoD}\nhours\,h}};
  \pgfmathsetmacro\FBxo{\Cao+0.09+0.15}\pgfmathsetmacro\FBxi{\Cao+0.09+3*\DW+2*\DG-0.15}\def\FBo{2.15}\def\FBi{2.69}
  \foreach \e in {0.008,0.016,...,0.048}
    \fill[ink, opacity=0.028, rounded corners=2.8pt] (\FBxo-\e,{\FBo-0.1*\e}) rectangle (\FBxi+\e,{\FBi+1.9*\e});
  \begin{scope}
    \clip[rounded corners=2.6pt] (\FBxo,\FBo) rectangle (\FBxi,\FBi);
    \node[anchor=north west] at (\FBxo,\FBo) {\includegraphics[width=2.52cm, height=0.54cm]{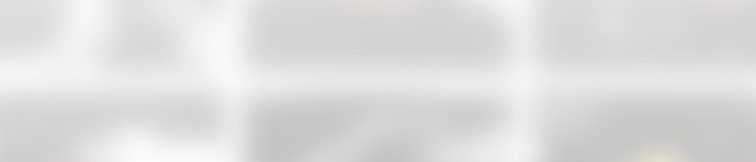}};
  \end{scope}
  \draw[white, line width=0.45pt, rounded corners=2.6pt] (\FBxo,\FBo) rectangle (\FBxi,\FBi);
  \node[anchor=base, font=\sffamily\bfseries\fs{9.8}] at ({(\FBxo+\FBxi)/2},\FBo+0.392)
    {\textcolor{ink}{Sharpa}\textcolor{cdemoD}{Dex}\hspace{0.075cm}{\mdseries\fs{6.2}\textcolor{ink!72!csub}{v1.0}}};

  \tikzset{glink/.style={draw=cmute!55, line width=0.5pt},
    gloop/.style={draw=cmute, line width=0.6pt, rounded corners=3.4pt},
    gpath/.style={draw=cdemo, line width=1.25pt, rounded corners=3.4pt},
    gtip/.style={-{Stealth[length=3.2pt, width=2.9pt, inset=0.8pt]}},
    gtipP/.style={-{Stealth[length=4.6pt, width=4.2pt, inset=1.1pt]}},
    gdot/.style={circle, draw=cdemoM, fill=white, line width=0.5pt, minimum size=0.18cm},
    gdotP/.style={circle, draw=white, fill=cdemo, line width=0.5pt, minimum size=0.22cm},
    gchip/.style={rounded rectangle, hb={0.24}{5.7}, inner xsep=2.2pt, draw=cdemoM, fill=white, line width=0.5pt,
                  font=\sffamily\bfseries\fs{5.7}, text=cdemoD},
    gchipP/.style={gchip, draw=white, fill=cdemo, text=white}}

  \step{2}{\Cbo}{Contact-based segmentation}
  \path[card] (\Cbo,\CT) rectangle (\Cbi,\CB);
  \shade[left color=cdemo!32!white, right color=cdemo!4!white]
    (\DXo+\DW,\DYo) -- (\AXo,\PHt) -- (\AXo,\PHb) -- (\DXo+\DW,\DYo+\DH) -- cycle;
  \draw[rounded corners=1.3pt, cdemo, line width=1.1pt] (\DXo,\DYo) rectangle ++(\DW,\DH);
  \pgfmathsetmacro\CW{(\AXi-\AXo-3*0.06)/4}\def\CG{0.06}\pgfmathsetmacro\PHh{\PHb-\PHt}
  \pgfmathsetmacro\FXs{(\AXi-\AXo)/4}   %
  \pgfmathsetmacro\KXo{\AXo+\CW+\CG}    %
  \foreach \i/\f in {0/seg_approach, 1/seg_grasp, 2/seg_use, 3/seg_place}
    {\photofoc{\AXo+\i*(\CW+\CG)}{\PHt}{\CW}{\PHh}{figures/fig2/\f.jpg}{0.5}{0.60}}
  \draw[rounded corners=1.4pt, cmute, line width=0.45pt] (\AXo,1.06) rectangle ++(\CW,0.28);
  \node[anchor=base, font=\sffamily\fs{7}, text=csub] at (\AXo+0.5*\CW,1.28) {approach};
  \foreach \i/\n in {1/grasp, 2/manipulation, 3/release} {
    \fill[rounded corners=1.4pt, cdemo] (\AXo+\i*\CW+\i*\CG,1.06) rectangle ++(\CW,0.28);
    \node[anchor=base, font=\sffamily\bfseries\fs{7}, text=white] at (\AXo+\i*\CW+\i*\CG+0.5*\CW,1.28) {\n};
  }
  \draw[cmute!75, line width=0.45pt, dash pattern=on 1.6pt off 1.3pt, rounded corners=\GTh cm]
    (\AXo+0.09,\GYa-\GTh) rectangle (\AXo+\CW-0.09,\GYa+\GTh);
  \node[anchor=base, font=\sffamily\fs{7}, text=cmute] at (\AXo+0.5*\CW,\GYa+0.085) {discarded};
  \fill[tdemo, rounded corners=3pt] (\KXo,\GLt) rectangle (\AXi,\GYa+\GTh+0.09);
  \fill[cdemoD, opacity=0.10, rounded corners=\GTh cm] (\KXo+0.09,\GYa-\GTh+0.014) rectangle (\AXi-0.09,\GYa+\GTh+0.018);
  \fill[white, rounded corners=\GTh cm] (\KXo+0.09,\GYa-\GTh) rectangle (\AXi-0.09,\GYa+\GTh);
  \pgfmathsetmacro\SXg{\KXo+0.5*\CW}\pgfmathsetmacro\SXm{\KXo+1.5*\CW+\CG}\pgfmathsetmacro\SXr{\KXo+2.5*\CW+2*\CG}
  \draw[glink, draw=cmute!80] (\SXg,\GYa) -- (\SXr,\GYa);
  \node[gdot, draw=cdemo!80, line width=0.6pt] at (\SXg,\GYa) {}; \node[gdot, draw=cdemo!80, line width=0.6pt] at (\SXr,\GYa) {};
  \node[gchip, draw=cdemo!80, line width=0.6pt] at (\SXm-0.56,\GYa) {scoop};
  \node[gchip, draw=cdemo!80, line width=0.6pt] at (\SXm+0.61,\GYa) {pour};
  \draw[rounded corners=1.5pt, cdemo, line width=0.9pt] (\KXo-0.03,\GLt-0.035) rectangle (\AXi+0.035,\PHb+0.035);
  \begin{scope}[shift={(\AXo,\FB)}, xscale=\FXs, yscale=-\FS]
    \fill[cdemo, opacity=0.14] \PForceArea;
    \draw[cdemo, line width=0.9pt] \PForceLine;
    \draw[fyel, line width=0.7pt, dash pattern=on 2pt off 1.5pt] (0,\PThr) -- (4,\PThr);
  \end{scope}
  \pgfmathsetmacro\xon{\AXo+\FXs*\POn}\pgfmathsetmacro\xoff{\AXo+\FXs*\POff}\pgfmathsetmacro\ythr{\FB-\FS*\PThr}
  \node[anchor=base east, font=\sffamily\bfseries\fs{6.8}, text=fyelD] at (\xon-0.12,\ythr-0.07) {1\,N};
  \foreach \xx in {\xon,\xoff} \draw[cdemo, line width=0.6pt, dash pattern=on 1.6pt off 1.2pt] (\xx,\PHb+0.035) -- (\xx,\FB);
  \node[tag, fill=cdemo, fill opacity=1, rounded corners=0pt] at (\AXo,\PHb+0.08) {Fingertip force};
  \node[anchor=base, font=\sffamily\bfseries\fs{6.6}, text=cdemoD] at ({(\xon+\xoff)/2-0.6},\FB-0.215) {spoon in hand};
  \foreach \xx/\yy in {\xon/\POnY, \xoff/\POffY}
    \node[circle, draw=white, fill=fyel, line width=0.6pt, minimum size=0.17cm] at (\xx,{\FB-\FS*\yy}) {};
  \draw[cmute, line width=0.6pt] (\AXo,\FB) -- (\AXi,\FB);
  \pgfmathsetmacro\SKx{\KXo+0.02}
  \draw[glink, draw=cmute!80] (\SKx,\CAP-0.075) -- ++(0.50,0);
  \node[gdot, draw=cdemo!80, line width=0.6pt, minimum size=0.16cm] at (\SKx+0.03,\CAP-0.075) {};
  \path[draw=cdemo!80, fill=white, line width=0.6pt, rounded corners=0.07cm] (\SKx+0.25,\CAP-0.145) rectangle ++(0.30,0.14);
  \node[anchor=base west, font=\sffamily\fs{7}, text=csub] at (\SKx+0.68,\CAP) {contact snippets};
  \draw[big, cdemo] (\Cbi+0.06,\GYa) -- (\Cdo-0.06,\GYa);

  \step{3}{\Cdo}{Snippet graph}
  \path[card] (\Cdo,\CT) rectangle (\Cdi,\CB);
  \pgfmathsetmacro\GXp{\Cdo+0.58}\pgfmathsetmacro\GXl{\Cdo+1.20}                              %
  \pgfmathsetmacro\GXg{\Cdo+1.74}\pgfmathsetmacro\GXa{\Cdo+2.875}\pgfmathsetmacro\GXb{\Cdo+4.195} %
  \pgfmathsetmacro\GXm{\Cdo+3.535}\pgfmathsetmacro\GXr{\Cdo+5.27}                             %
  \pgfmathsetmacro\GLo{\Cdo+0.09}\pgfmathsetmacro\GLi{\Cdo+5.57}                              %
  \def\GXe{17.66}\pgfmathsetmacro\GEo{\GXe-0.18}\pgfmathsetmacro\GEi{\GXe+0.18}                %
  \def\GYb{2.04}\def\GYc{2.505}\def\GYd{2.975}\def\GYr{3.295}                                %
  \def\GLb{3.185}\def\GEb{3.38}                                                              %
  \def\GSo{3.445}\def\GSi{3.80}                                                              %
  \def\GLs{1.45}                                                                             %
  \node[anchor=base, font=\sffamily\fs{7}, text=csub] at (\GXp,1.28) {object};
  \foreach \xa/\xb/\n in {{\GXg-0.45}/{\GXg+0.45}/grasp, {\GXa-0.42}/{\GXb+0.42}/manipulation, {\GXr-0.50}/{\GXr+0.50}/release} {
    \fill[rounded corners=1.4pt, cdemo] (\xa,1.06) rectangle (\xb,1.34);
    \node[anchor=base, font=\sffamily\bfseries\fs{7}, text=white] at ({(\xa+\xb)/2},1.28) {\n};
  }
  \foreach \ya/\yb in {\GLs/2.245, 2.295/2.715, 2.765/\GLb} \fill[tdemo, rounded corners=3pt] (\GLo,\ya) rectangle (\GLi,\yb);
  \foreach \y in {\GYa,\GYb,\GYc,\GYd} {
    \fill[cdemoD, opacity=0.10, rounded corners=\GTh cm] (\GXg-0.27,\y-\GTh+0.014) rectangle (\GXr+0.27,\y+\GTh+0.018);
    \fill[white, rounded corners=\GTh cm] (\GXg-0.27,\y-\GTh) rectangle (\GXr+0.27,\y+\GTh);
  }
  \fill[ink!9, rounded corners=3pt] (\GEo,\GLs) rectangle (\GEi,\GEb);
  \node[rotate=90, font=\sffamily\bfseries\fs{6.3}, text=csub] at (\GXe,{(\GLs+\GEb)/2}) {empty hand};
  \foreach \n/\x/\y in {sg1/\GXg/\GYa, sa1/\GXa/\GYa, sb1/\GXb/\GYa, sr1/\GXr/\GYa,
                        sg2/\GXg/\GYb, sa2/\GXa/\GYb, sb2/\GXb/\GYb, sr2/\GXr/\GYb,
                        tg/\GXg/\GYc, tm/\GXm/\GYc, tr/\GXr/\GYc, bg/\GXg/\GYd, bm/\GXm/\GYd, br/\GXr/\GYd}
    \coordinate (\n) at (\x,\y);
  \foreach \a/\b in {sg1/sa1, sg2/sa2, sa1/sb1, sa2/sb2, sb1/sr1, sb2/sr2, tg/tm, tm/tr, bg/bm, bm/br} \draw[glink] (\a) -- (\b);
  \foreach \a/\b in {sg1/sa2, sg2/sa1, sa1/sb2, sa2/sb1, sb1/sr2, sb2/sr1} \draw[glink] (\a) to[out=0, in=180, looseness=0.85] (\b);
  \foreach \n/\y in {sr1/\GYa, br/\GYd} \draw[gloop, gtip] (\n) -- (\GEo-0.03,\y);
  \foreach \y/\d in {\GYa/0.14, \GYb/0.115, \GYd/0.115} \draw[gloop, gtip] (\GEo,\GYr) -- (\GXl,\GYr) -- (\GXl,\y) -- (\GXg-\d,\y);
  \draw[gpath, rounded corners=0pt] (sg1) -- (sa1) to[out=0, in=180, looseness=0.85] (sb2) -- (sr2);
  \draw[gpath, gtipP] (sr2) -- (\GEo-0.03,\GYb);
  \pgfmathsetmacro\GXh{(\GXa+\GXb)/2+0.10}                       %
  \draw[gpath, gtipP] (\GEo,\GYr) -- (\GXh,\GYr);
  \draw[gpath, gtipP] (\GXh+0.04,\GYr) -- (\GXl,\GYr) -- (\GXl,\GYc) -- (\GXg-0.14,\GYc);
  \draw[gpath, rounded corners=0pt] (tg) -- (tm) -- (tr);
  \draw[gpath, gtipP] (tr) -- (\GEo-0.03,\GYc);
  \foreach \n in {sg2, sr1, bg, br} \node[gdot] at (\n) {};
  \foreach \n in {sg1, sr2, tg, tr} \node[gdotP] at (\n) {};
  \foreach \n/\t in {sa2/scoop, sb1/pour, bm/unscrew} \node[gchip] at (\n) {\t};
  \foreach \n/\t in {sa1/scoop, sb2/pour, tm/wipe} \node[gchipP] at (\n) {\t};
  \node at (\GXp+0.02,{(\GLs+2.245)/2}) {\includegraphics[width=0.84cm]{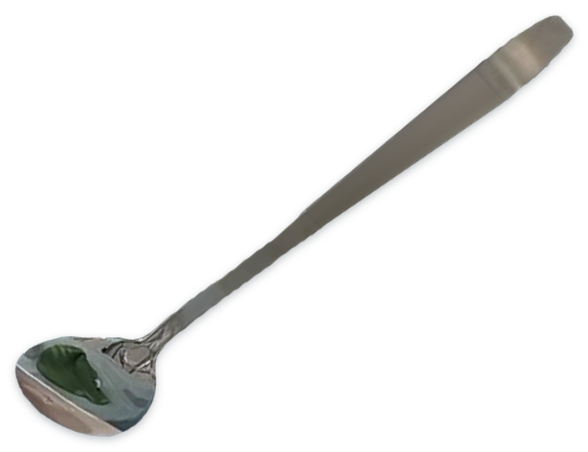}};
  \node at (\GXp,\GYc) {\includegraphics[height=0.375cm]{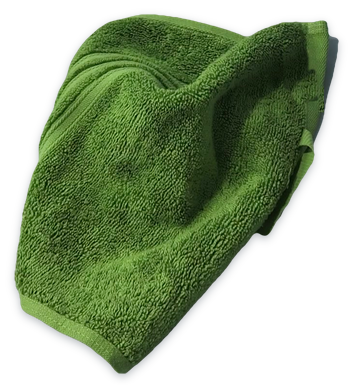}};
  \node at (\GXp,\GYd) {\includegraphics[height=0.38cm]{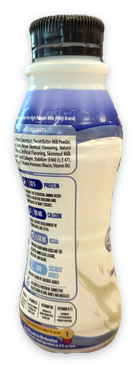}};
  \fill[tdemo, rounded corners=3pt] (\GLo,\GSo) rectangle (\GEi,\GSi);
  \foreach \n/\dx/\h in {fruit/0/0.335, box/0.624/0.335, dustpan/1.329/0.263, crate/1.989/0.335, bench/2.550/0.335, plate/3.127/0.335,
                         redcup/3.687/0.335, cup/4.205/0.335, mortar/4.750/0.335}
    \node at (\GXp+\dx,{(\GSo+\GSi)/2}) {\includegraphics[height=\h cm]{figures/fig2/obj_more_\n.png}};
  \foreach \d in {-0.10, 0, 0.10} \fill[csub] (\GEi-0.37+\d,{(\GSo+\GSi)/2}) circle (0.027);
  \pgfmathsetmacro\GKx{\GLo+0.02}
  \draw[cdemo, line width=1.25pt] (\GKx,\CAP-0.075) -- ++(0.46,0);
  \node[gdotP, minimum size=0.19cm] at (\GKx+0.23,\CAP-0.075) {};
  \node[anchor=base west, font=\sffamily\fs{7}, text=csub] at (\GKx+0.58,\CAP) {path of a new task};

  \node[ptitle] (tb) at (\Bxo,\RTY) {\textcolor{fblue}{B}\enspace Visual and tactile adaptation};
  \node[mode, fill=white, text=fblue] (tbm) at ([xshift=0.25cm]tb.base east) {online};
  \def\TL{0.30}\def\TG{0.66}
  \pgfmathsetmacro\TU{\TL+\TS+\TG}\pgfmathsetmacro\TX{\Bxi-2*\TU-\TL-\TS}
  \pgfmathsetmacro\BYm{(\TYa+\TS+\TYb)/2}
  \draw[pexecL, line width=0.45pt] (\TX-0.06,\BYm) -- (\Bxi,\BYm);
  \def\bhead#1#2#3#4#5{%
    \node[num, fill=fblue] at (\Bxo+0.155,#1+0.155) {#2};
    \node[stitle] at (\Bxo+0.38,#1+0.25) {#3};
    \node[stitle] at (\Bxo+0.38,#1+0.525) {#4};
    \node[anchor=base west, font=\sffamily\fs{6.3}, text=fblue] at (\Bxo+0.38+0.33,#1+0.83) {#5};}
  \tikzset{bsg/.style={draw=fblue, line width=0.6pt, line cap=round, line join=round}}
  \def\bcam#1#2{\draw[bsg, rounded corners=0.9pt] (#1,#2-0.075) rectangle (#1+0.25,#2+0.085);
    \draw[bsg] (#1+0.125,#2+0.005) circle (0.045); \draw[bsg] (#1+0.045,#2-0.075) -- (#1+0.065,#2-0.105) -- (#1+0.125,#2-0.105) -- (#1+0.145,#2-0.075);}
  \def\bpad#1#2{\draw[bsg, rounded corners=1.2pt] (#1+0.02,#2-0.10) rectangle (#1+0.23,#2+0.09);
    \fill[fblue, rotate around={-24:(#1+0.125,#2+0.002)}] (#1+0.125,#2+0.002) ellipse[x radius=0.052, y radius=0.035];}
  \def\tx#1{\TX+#1*\TU+\TL}
  \def\tname#1#2#3{\node[rotate=90, font=\sffamily\bfseries\fs{7.2}, text=fblue] at ({\TX+#1*\TU+0.5*\TL-0.02},{#2+0.5*\TS}) {#3};}
  \def\bedge#1#2{\draw[white, line width=1.15pt, rounded corners=1.5pt] ({\tx{#1}},#2) rectangle ++(\TS,\TS);
    \draw[fblue!55!ink, line width=0.28pt, rounded corners=1.5pt, draw opacity=0.55] ({\tx{#1}},#2) rectangle ++(\TS,\TS);}
  \def\btile#1#2{\path[fill=white, rounded corners=1.5pt] ({\tx{#1}},#2) rectangle ++(\TS,\TS);\bedge{#1}{#2}}
  \def\bphoto#1#2#3{\begin{scope}\clip[rounded corners=1.5pt] ({\tx{#1}},#2) rectangle ++(\TS,\TS);
      \node[anchor=north west] at ({\tx{#1}},#2) {\includegraphics[width=\TS cm, height=\TS cm]{figures/fig2/#3}};\end{scope}}
  \def\bplus#1#2{\pgfmathsetmacro\bpx{\TX+#1*\TU+\TL+\TS+0.5*\TG}%
    \node[circle, fill=fblue, draw=white, line width=0.8pt, minimum size=0.32cm] at (\bpx,#2+0.5*\TS) {};
    \draw[white, line width=1.3pt, line cap=butt] (\bpx-0.08,#2+0.5*\TS) -- ++(0.16,0) (\bpx,#2+0.5*\TS-0.08) -- ++(0,0.16);}
  \def\barrow#1#2{\draw[big, fblue] ({\TX+#1*\TU+\TL+\TS+0.12},#2+0.5*\TS) -- ({\TX+(#1+1)*\TU-0.08},#2+0.5*\TS);}

  \bhead{\TYa}{1}{Vision-guided}{adaptation}{camera}\bcam{\Bxo+0.38}{\TYa+0.755}
  \tname{0}{\TYa}{Fit}\tname{1}{\TYa}{Place}\tname{2}{\TYa}{Plan}
  \bphoto{0}{\TYa}{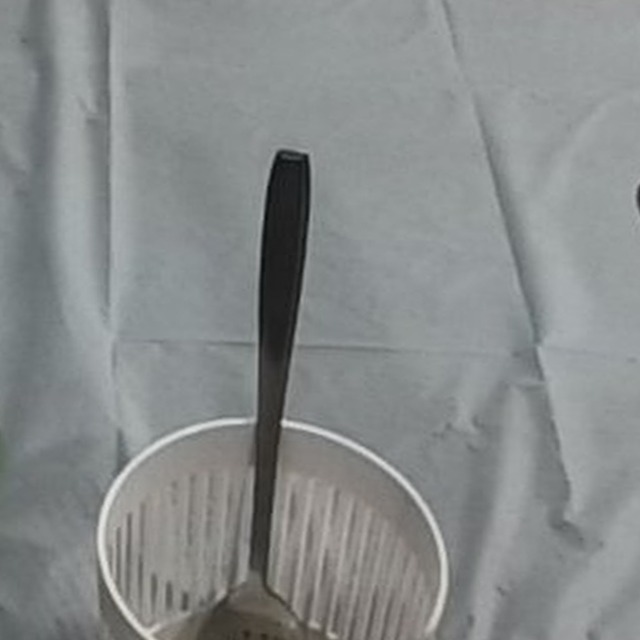}\bphoto{1}{\TYa}{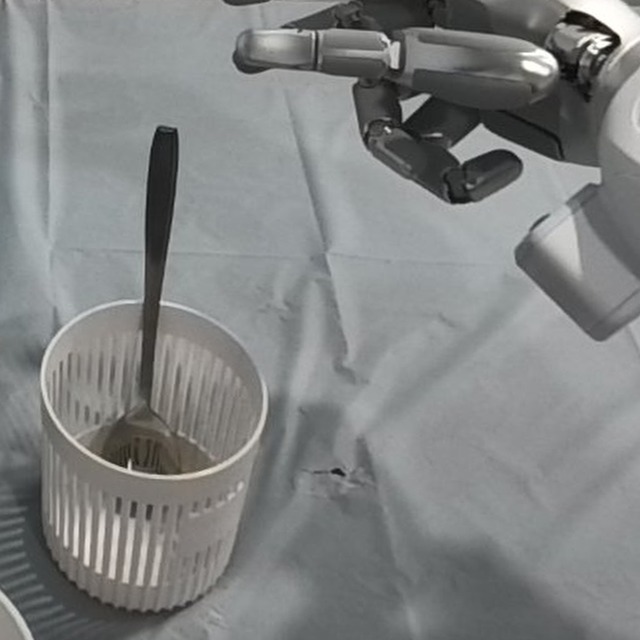}
  \path[fill=white, rounded corners=1.5pt] ({\tx{2}},\TYa) rectangle ++(\TS,\TS); \bphoto{2}{\TYa}{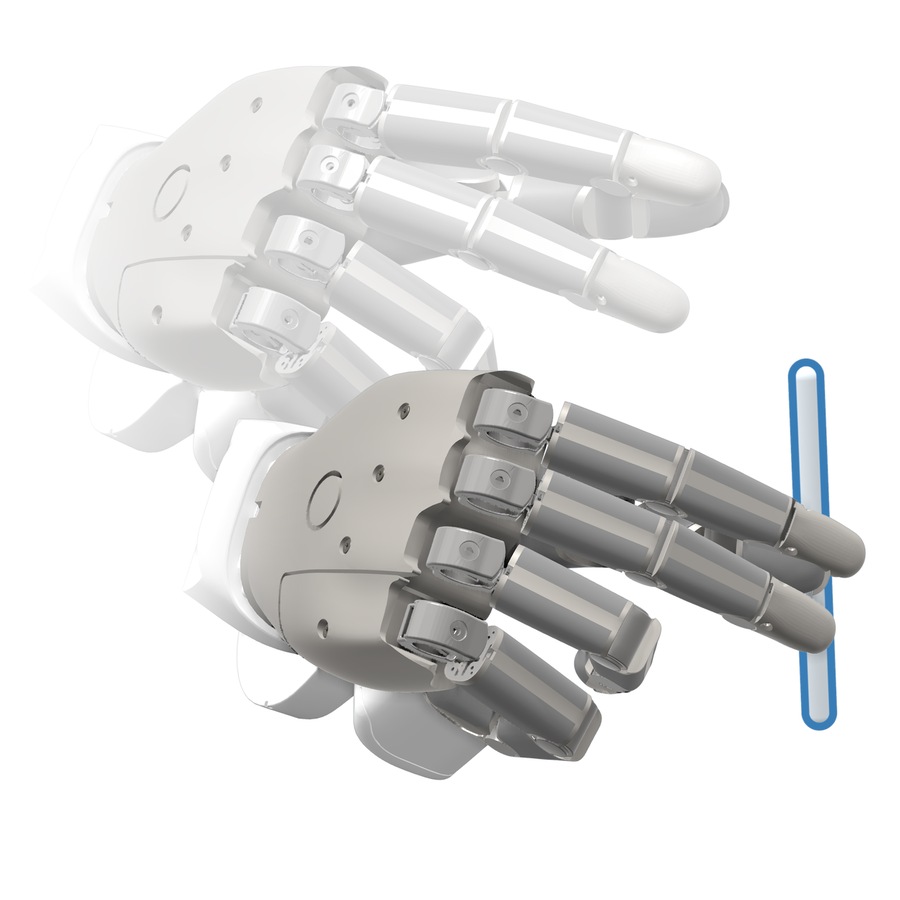}
  \begin{scope}[shift={({\tx{2}},\TYa)}, x=\TS cm, y=-\TS cm]
    \def\planpath{(0.1908,0.2774) (0.2298,0.3242) (0.2603,0.3784) (0.2648,0.4456) (0.2634,0.5132) (0.2998,0.5721) (0.3550,0.6009)}
    \draw[white, line width=2.2pt, shorten >=1.8pt, line cap=round] plot[smooth] coordinates {\planpath};
    \draw[cdemoD, line width=1.05pt, -{Stealth[length=4.0pt, width=3.6pt, inset=0.9pt]}] plot[smooth] coordinates {\planpath};
    \node[circle, fill=cdemoD, draw=white, line width=0.5pt, inner sep=0pt, minimum size=0.105cm] at (0.1908,0.2774) {};
  \end{scope}
  \def\bcaps#1#2#3#4#5#6#7{\begin{scope}[shift={({\tx{#1}},\TYa)}, x=\TS cm, y=-\TS cm, line cap=round]
      \draw[fblue, line width=#6pt] (#2,#3) -- (#4,#5);
      \draw[fblue!10!white, line width=#7pt] (#2,#3) -- (#4,#5);\end{scope}}
  \def\baxes#1#2#3#4#5{\begin{scope}[shift={({\tx{#1}},\TYa)}, x=\TS cm, y=-\TS cm]
      \foreach \ax/\ay in {#5} \draw[white, line width=1.8pt, line cap=round, shorten >=1.6pt] (#3,#4) -- (\ax,\ay);
      \foreach \ax/\ay in {#5} \draw[#2, line width=\baxt pt, -{Stealth[length=\baxl pt, width=\baxw pt, inset=0.7pt]}] (#3,#4) -- (\ax,\ay);
      \node[circle, fill=#2, draw=white, line width=0.45pt, inner sep=0pt, minimum size=\baxd cm] at (#3,#4) {};\end{scope}}
  \bcaps{0}{0.4478}{0.2208}{0.4208}{0.6306}{2.9}{1.9}
  \def\baxl{3.6}\def\baxw{3.0}\def\baxt{0.85}\def\baxd{0.115}\baxes{0}{ink}{0.4320}{0.4256}{0.4512/0.1024, 0.1504/0.4240}
  \bcaps{1}{0.2539}{0.1894}{0.2348}{0.5074}{2.1}{1.25}
  \def\baxl{2.7}\def\baxw{2.4}\def\baxt{0.75}\def\baxd{0.098}\baxes{1}{cdemoD}{0.2510}{0.2116}{0.2590/0.0540, 0.1218/0.2058}
  \bedge{0}{\TYa}\bedge{1}{\TYa}\bedge{2}{\TYa}
  \bplus{0}{\TYa}\barrow{1}{\TYa}

  \bhead{\TYb}{2}{Tactile-guided}{adaptation}{fingertip sensors}\bpad{\Bxo+0.38}{\TYb+0.755}
  \tname{0}{\TYb}{Close}\tname{1}{\TYb}{Press}\tname{2}{\TYb}{Confirm}
  \bphoto{0}{\TYb}{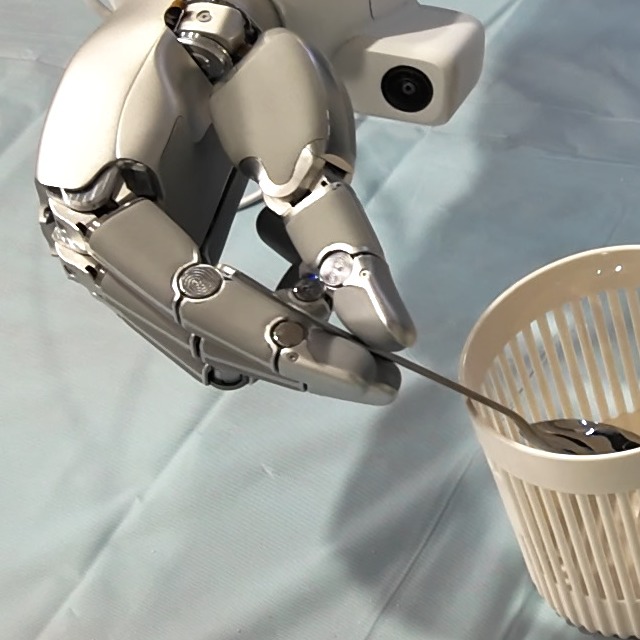}\bedge{0}{\TYb}
  \btile{1}{\TYb}
  \begin{scope}[shift={({\tx{1}+0.09},\TYb+\TS-0.13)}, xscale=\TS-0.23, yscale=-(\TS-0.285)]
    \begin{scope}
      \clip \VThumbArea;
      \shade[top color=fblue!34, bottom color=white] (0,-0.02) rectangle (1,1.04);
    \end{scope}
    \draw[cline, line width=0.4pt, line cap=round] (0,0) -- (1,0);
    \draw[fyel, line width=0.7pt, dash pattern=on 2pt off 1.5pt] (0,\VThrY) -- (1,\VThrY);
    \draw[fblue!60, line width=0.8pt, line join=round, line cap=round] \VIndexLine;
    \draw[fblue, line width=1.0pt, line join=round, line cap=round] \VThumbLine;
    \node[circle, draw=white, fill=fyel, line width=0.6pt, minimum size=0.17cm, inner sep=0pt] at (\VOnX,\VThrY) {};
    \node[circle, draw=white, fill=fblue!60, line width=0.5pt, minimum size=0.12cm, inner sep=0pt] at (1,\VIndexEnd) {};
    \node[circle, draw=white, fill=fblue, line width=0.5pt, minimum size=0.12cm, inner sep=0pt] at (1,\VThumbEnd) {};
  \end{scope}
  \node[anchor=base east, font=\sffamily\fs{5.6}, text=fyelD] at ({\tx{1}+\TS-0.135},{\TYb+\TS-0.13-(\TS-0.285)*\VThrY+0.205}) {threshold};
  \begin{scope}
    \clip[rounded corners=1.5pt] ({\tx{2}},\TYb) rectangle ++(\TS,\TS);
    \node[anchor=north west] at ({\tx{2}},\TYb) {\includegraphics[width=\TS cm]{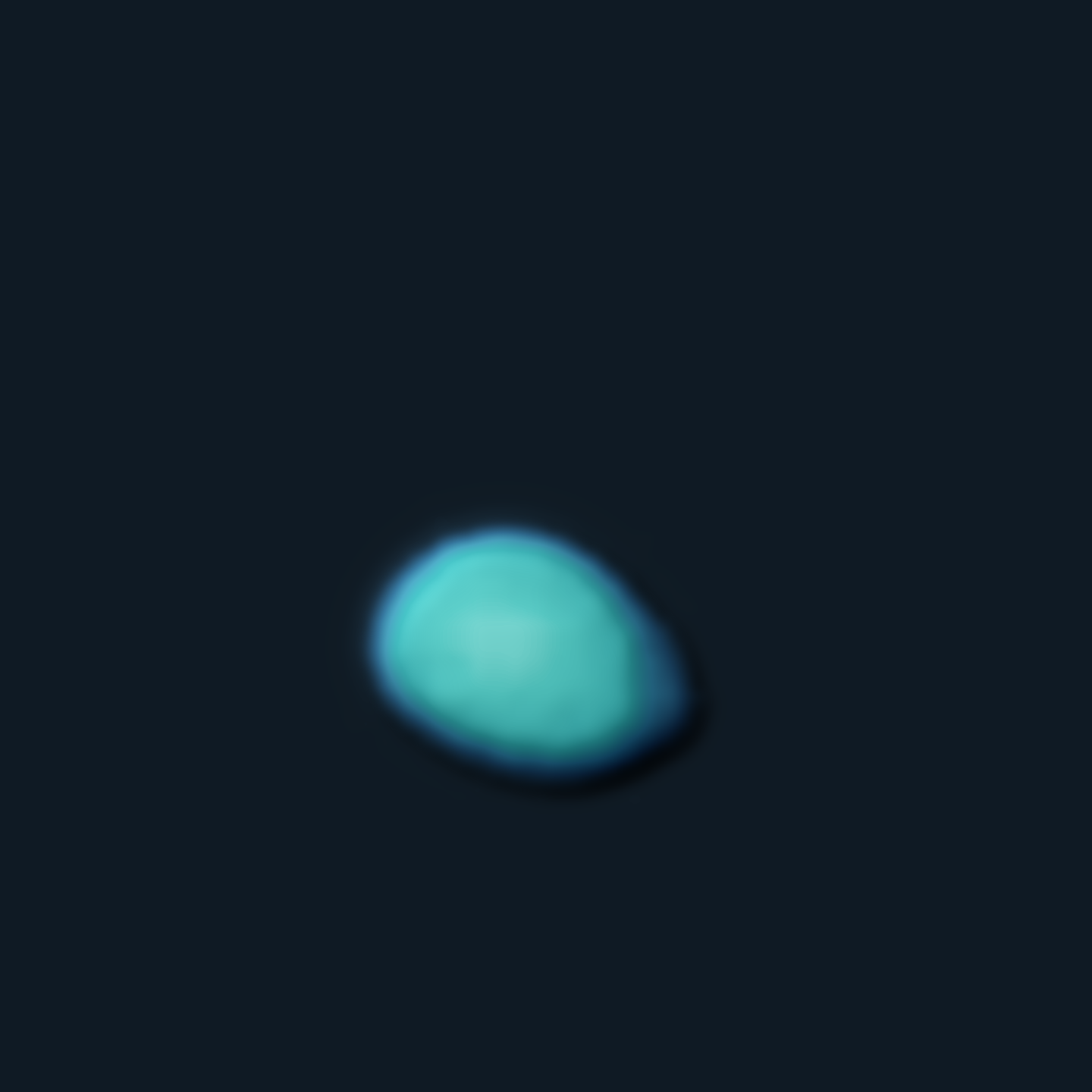}};
  \end{scope}
  \bedge{2}{\TYb}
  \tick{\tx{2}+\TS-0.22}{\TYb+\TS-0.22}
  \barrow{0}{\TYb}\barrow{1}{\TYb}

  \pgfmathsetmacro\RYm{(\TYa+0.93+\TYb)/2}
  \tikzset{brow/.style={fblue, line width=1.1pt, -{Stealth[length=4.4pt, width=3.9pt, inset=1.0pt]}}}
  \draw[brow] (\Bxo+0.50,\RYm-0.19) -- (\Bxo+0.50,\RYm+0.19);
  \draw[brow] (\Bxo+0.93,\RYm+0.19) -- (\Bxo+0.93,\RYm-0.19);
  \node[anchor=base west, font=\sffamily\bfseries\fs{6.5}, text=fblue] at (\Bxo+1.06,\RYm+0.075) {retry};

  \node[ptitle] (tc) at (\Kxo,\RTY) {\textcolor{fblue}{C}\enspace Agentic composition};

  \path[card, draw=clineN] (\Kxo,\Kyo) rectangle (\Kxi,\Kyi);
  \pgfmathsetmacro\CTa{\Kyo+0.27}
  \node[stitle] (tp) at (\Kxo+0.12,\CTa+0.03) {Task program};
  \foreach \k/\n/\dx in {g/snippet/-3.45, c/code/-2.19, b/both/-1.10} {
    \csname mark\k\endcsname{\Kxi+\dx+\csname mhw\k\endcsname}{\CTa-0.07}
    \node[anchor=base west, font=\sffamily\fs{6.6}, text=ink] at ({\Kxi+\dx+2*\csname mhw\k\endcsname+0.07},\CTa) {\n};}
  \def\stg#1#2{\textcolor{white!72!ink}{\mdseries #1}\hspace{2.4pt}#2}
  \pgfmathsetmacro\SW{(\Kxi-\Kxo-0.18-3*0.07)/4}\pgfmathsetmacro\SH{(\Kyi-\Kyo-0.41-0.09-0.07)/2}
  \foreach \i/\n/\k in {1/Grasp/g, 2/Scoop/g, 3/Pour/g, 4/Stir/c, 5/Grasp/g, 6/Wipe/b, 7/Separate/c, 8/Return/c} {
    \pgfmathtruncatemacro\r{(\i-1)/4}\pgfmathtruncatemacro\c{\i-1-4*\r}
    \pgfmathsetmacro\px{\Kxo+0.09+\c*(\SW+0.07)}\pgfmathsetmacro\py{\Kyo+0.41+\r*(\SH+0.07)}
    \photo{\px}{\py}{\SW}{\SH}{figures/fig3/B_s\i.jpg}
    \node[tag, text height=0.26cm, text depth=0.085cm, rounded corners=0pt, font=\sffamily\bfseries\fs{6.3}] at (\px,\py) {\stg{\i}{\n}};
    \csname mark\k\endcsname{\px+\SW-0.06-\csname mhw\k\endcsname}{\py+\SH-0.165}
  }

  \def\ibadge#1{\path[fill=fblue, rounded corners=2.4pt] (\IX-0.26,#1-0.26) rectangle (\IX+0.26,#1+0.26);}
  \tikzset{isg/.style={draw=white, line width=0.9pt, line cap=round, line join=round}}
  \ibadge{\IYa}
  \draw[isg] (\IX-0.036,\IYa-0.036) circle[radius=0.096];
  \draw[isg, line width=1.2pt] (\IX+0.046,\IYa+0.046) -- (\IX+0.142,\IYa+0.142);
  \node[ilab] at (\ILX,\IYa+0.085){Retrieval};
  \ibadge{\IYb}
  \draw[isg] (\IX-0.078,\IYb-0.095) -- (\IX-0.168,\IYb) -- (\IX-0.078,\IYb+0.095) (\IX+0.078,\IYb-0.095) -- (\IX+0.168,\IYb) -- (\IX+0.078,\IYb+0.095)
     (\IX+0.036,\IYb-0.125) -- (\IX-0.036,\IYb+0.125);
  \node[ilab] at (\ILX,\IYb+0.085){Coding};
  \ibadge{\IYc}
  \draw[isg] (\IX,\IYc-0.115) ellipse[x radius=0.14, y radius=0.05];
  \draw[isg] (\IX-0.14,\IYc-0.115) -- (\IX-0.14,\IYc+0.115) arc[start angle=180, end angle=0, x radius=0.14, y radius=0.05] -- (\IX+0.14,\IYc-0.115);
  \draw[isg] (\IX-0.14,\IYc) arc[start angle=180, end angle=0, x radius=0.14, y radius=0.05];
  \node[ilab] at (\ILX,\IYc+0.085){Memory};
  \ibadge{\IYd}
  \begin{scope}[shift={(\IX-0.016,\IYd+0.006)}, scale=0.0152]
    \draw[isg] (8.49,3) arc[start angle=19.5, end angle=315, radius=9] -- (11,-2);
    \draw[isg] (11,-8) -- (11,-2) -- (5,-2);
  \end{scope}
  \node[ilab] at (\ILX,\IYd+0.085){Recovery};

  \draw[big, cdemo] (\IX,\CB+0.02) -- (\IX,\IYa-0.30);
  \node[fpill, fill=cdemo] at (\IX,\FY) {snippets};
  \pgfmathsetmacro\VX{\Cbo-0.18}\pgfmathsetmacro\VY{\DYo+3*(\DH+\DG)+0.5*\DH}
  \draw[big, cdemo, rounded corners=1.5pt] (\VX,\PRyo) -- (\VX,\VY) -- (\Cai+0.03,\VY);
  \node[fpill, fill=cdemo] at (\VX,\FY) {verified runs};
  \draw[big, fblue] (\PCxo,\RTY-0.085) -- ($(tbm.east |- 0,\RTY-0.085)+(0.22,0)$);
  \node[fpill, fill=fblue] at ($(\PCxo,\RTY-0.085)!0.47!(tbm.east |- 0,\RTY-0.085)$) {call};
  \pgfmathsetmacro\FX{\tx{2}+0.5*\TS}
  \draw[fblue, line width=1.0pt, dash pattern=on 3pt off 2pt, rounded corners=1.5pt, -{Stealth[length=5pt, width=4.4pt, inset=1.2pt]}]
    (\FX,\PRyi) -- (\FX,\LANE) -- (\IX,\LANE) -- (\IX,\IYd+0.29);
  \node[fpill, fill=fblue] at ({(\FX+\IX)/2},\LANE) {failed call};
\end{tikzpicture}%
}%
\par

%% file: sec/3_method.tex
\section{Method}
\label{sec:method}

\method lets a coding agent solve a task by building on \cprims from a teleoperation dataset, without training a model (\cref{fig:method}).
We formulate the dataset as a \pgraph (\cref{sec:formulation}), extract snippets via contact changes (\cref{sec:library}), adapt each snippet to a new object with visual and tactile feedback (\cref{sec:execution}), and let the agent compose snippets and its own code into a task program (\cref{sec:agent}).

\subsection{Problem Formulation}
\label{sec:formulation}

\method represents the dataset $\mathcal{D}$ as a directed graph $\mathcal{G}=(\mathcal{P},\mathcal{E})$, the \emph{\pgraph}, whose nodes $\mathcal{P}$ are the \cprims segmented from $\mathcal{D}$.
Let $\mathcal{C}$ denote the set of object classes annotated in $\mathcal{D}$.
A \emph{hand state} $h$ describes what a hand holds, with $h=\varnothing$ for an empty hand and $h=(c,\mathcal{K})$ for an object of class $c\in\mathcal{C}$ held by the fingertips $\mathcal{K}\subseteq\{1,\dots,5\}$.
Each node is a motion segment paired with its initial and final hand states, $\mathbf{p}_i=(\boldsymbol{\tau}_i,h_i^{\mathrm{in}},h_i^{\mathrm{out}})$, where $\boldsymbol{\tau}_i$ is a time-ordered sequence of wrist poses, hand joint commands, and fingertip forces (\cref{sec:library}).
The snippet requires $h_i^{\mathrm{in}}$ at its start and leaves $h_i^{\mathrm{out}}$ after a successful execution.
For instance, a three-finger grasp of a spoon has $h_i^{\mathrm{in}}=\varnothing$ and $h_i^{\mathrm{out}}=(\text{spoon},\{1,2,3\})$.

Two hand states are \emph{compatible}, $h\sim h'$, if both are empty or both hold an object of the same class, whereas their fingertip sets need not match.
Let $\mathcal{P}_a\subseteq\mathcal{P}$ contain the snippets of hand $a\in\{\mathrm{L},\mathrm{R}\}$.
An edge connects $\mathbf{p}_i$ to $\mathbf{p}_j$ when both belong to the same hand and their hand states are compatible,
\begin{equation*}
  \mathcal{E}=\bigcup_{a\in\{\mathrm{L},\mathrm{R}\}}\big\{(\mathbf{p}_i,\mathbf{p}_j)\in\mathcal{P}_a\times\mathcal{P}_a\,:\,h_i^{\mathrm{out}}\sim h_j^{\mathrm{in}}\big\}.
\end{equation*}
A path can thus combine snippets from different demonstrations and tasks.
Motion planning and feasibility checks decide whether a connection is executable (\cref{sec:agent}).

\subsection{Contact Snippet Extraction}
\label{sec:library}

Each demonstration in $\mathcal{D}$ is segmented, separately for each hand, into three types of \cprims (\cref{fig:method}(A)), namely i)~a \emph{grasp} snippet, which closes an empty hand on an object and changes the hand state from $\varnothing$ to $(c,\mathcal{K})$, ii)~a \emph{manipulation} snippet, which moves the held object and preserves $(c,\mathcal{K})$, and iii)~a \emph{release} snippet, which opens the hand and returns to $\varnothing$.

\textbf{Snippet representation.} Each demonstration records joint commands, fingertip wrenches, images, and subtask annotations.
The motion segment of a snippet is the trajectory
\begin{equation*}
  \boldsymbol{\tau}(t)=\big({}^{\mathrm{b}}_{\mathrm{w}}\mathbf{T}(t),\,\mathbf{q}(t),\,\mathbf{f}(t)\big),
\end{equation*}
where ${}^{\mathrm{b}}_{\mathrm{w}}\mathbf{T}(t)\in\mathrm{SE}(3)$ is the pose of the wrist frame $\mathrm{w}$ in the robot base frame $\mathrm{b}$, $\mathbf{q}(t)\in\mathbb{R}^{22}$ is the hand joint command, and $\mathbf{f}(t)\in\mathbb{R}^{5}$ collects the fingertip normal forces.
In general, ${}^{\mathrm{x}}_{\mathrm{y}}\mathbf{T}$ denotes the pose of frame $\mathrm{y}$ in frame $\mathrm{x}$.
The object class $c$ of a hand state is read from the subtask annotations and the fingertip set $\mathcal{K}$ from $\mathbf{f}(t)$.

\textbf{Contact-based segmentation.} \method places snippet boundaries at contact changes, which are located from the fingertip forces recorded in $\mathcal{D}$, so every snippet starts and ends in a well-defined hand state without object poses.
The two instants at which $\|\mathbf{f}(t)\|$ rises above and falls below a threshold, set to $1$\,N, anchor the segmentation (\cref{fig:method}(A)).
Around each such pair, a grasp is formed, maintained, and dissolved, and the three snippet types cover these three phases.
The grasp snippet extends from the preshaping of the hand before the first instant to the first stationary finger posture, the release snippet from the first opening of the fingers to the second instant, and the subtask annotations partition the phase in between into manipulation snippets.
The approach before the grasp snippet depends on where the object stood, so it is excluded and planned anew at execution~\citep{SkillMimicGen,ThousandTasks}.

\subsection{Visual and Tactile Adaptation}
\label{sec:execution}

To execute a snippet on a new object, DaP adapts it in closed loop with visual and tactile feedback~\citepwith{TRex,TactileSurvey}{ADAPT}.

\newcommand{\cframefigure}{%
\begin{figure}[t]
  \centering
  \resizebox{\columnwidth}{!}{\input{figures/fig_cframe}}
  \caption{\textbf{Contact frame.} \textbf{(A)}~Frames of a grasp, with base frame $\mathrm{b}$, object frame $\mathrm{o}$ at the object center, contact frame $\mathrm{c}$ at the centroid of the fingertips in contact, and wrist frame $\mathrm{w}$. \textbf{(B)}~Contact placement ${}^{\mathrm{o}}_{\mathrm{c}}\mathbf{T}$, set by the agent.}
  \label{fig:cframe}
  \vspace{-8pt}   %
\end{figure}}
\ifdefined\cframeearly%
\begin{figure}[t]
  \centering
  \resizebox{\columnwidth}{!}{\input{figures/fig_cframe}}
  \caption{\textbf{Contact frame.} \textbf{(A)}~Frames of a grasp, with base frame $\mathrm{b}$, object frame $\mathrm{o}$ at the object center, contact frame $\mathrm{c}$ at the centroid of the fingertips in contact, and wrist frame $\mathrm{w}$. \textbf{(B)}~Contact placement ${}^{\mathrm{o}}_{\mathrm{c}}\mathbf{T}$, set by the agent.}
  \label{fig:cframe}
  \vspace{-8pt}   %
\end{figure}
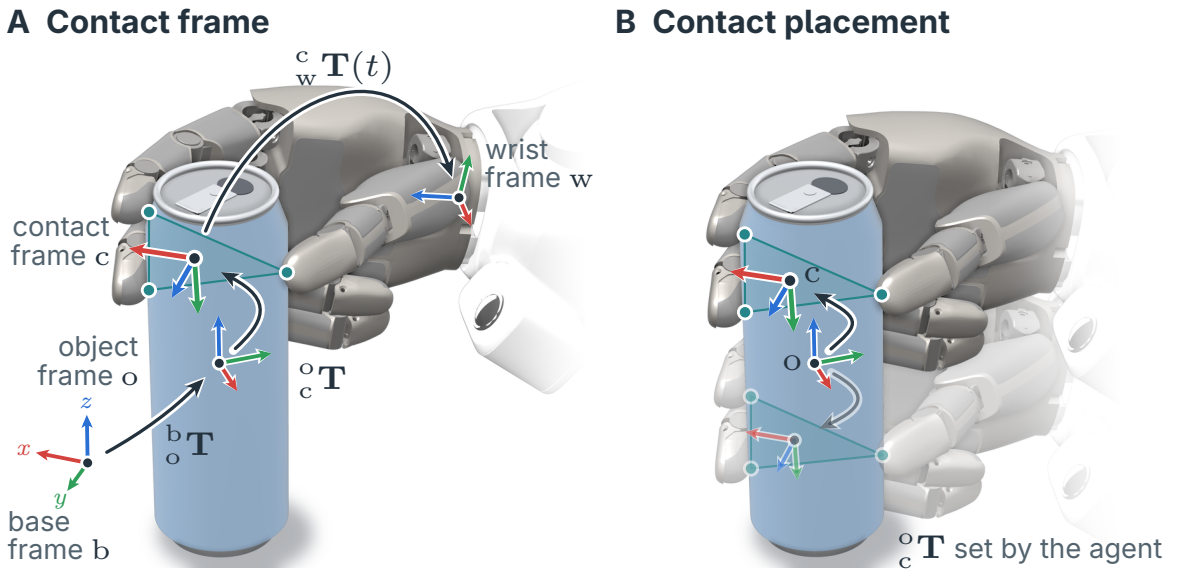\fi

\textbf{Vision-guided motion adaptation.} \method relocates its hand--object contact onto the object perceived in the scene.
A hand--object motion is determined by its contact and is inherently contact-centric.
\method therefore defines a \emph{contact frame} $\mathrm{c}$ (\cref{fig:cframe}), with its origin at the centroid of the fingertips in contact, its $x$-axis pointing from the thumb tip to the centroid of the other fingertips, and its $z$-axis along the palm normal, orthogonalized against $x$.
The frame is taken when all fingertips in $\mathcal{K}$ are first in contact for a grasp, last for a release, and at the start of a manipulation.
The wrist motion of each snippet is then expressed in this frame as ${}^{\mathrm{c}}_{\mathrm{w}}\mathbf{T}(t)$.

On a new object, the snippet is transformed into the base frame~\citep{MimicGen,DexMimicGen} by
\begin{equation*}
  {}^{\mathrm{b}}_{\mathrm{w}}\mathbf{T}^{\mathrm{cmd}}(t)={}^{\mathrm{b}}_{\mathrm{o}}\mathbf{T}\,{}^{\mathrm{o}}_{\mathrm{c}}\mathbf{T}\,{}^{\mathrm{c}}_{\mathrm{w}}\mathbf{T}(t),
\end{equation*}
where ${}^{\mathrm{o}}_{\mathrm{c}}\mathbf{T}$ is the contact placement, with which the coding agent decides where on the object the contact is placed~\citep{ReKep,AffordanceSurvey,CompassAD}, such as at a cap rim, and ${}^{\mathrm{b}}_{\mathrm{o}}\mathbf{T}$ is the pose of the object frame $\mathrm{o}$, which stereo perception estimates together with the size $s$ of the target part by fitting a simple shape.

At execution, stereo disparity yields a point cloud of the object, and a simple shape is fitted to it.
The center of the fitted shape gives the origin of the object frame $\mathrm{o}$ and thus ${}^{\mathrm{b}}_{\mathrm{o}}\mathbf{T}$.
The coding agent then chooses the placement ${}^{\mathrm{o}}_{\mathrm{c}}\mathbf{T}$ on the fitted shape, which determines the commanded wrist trajectory.
The recorded finger commands $\mathbf{q}(t)$ serve as the initial values for the subsequent tactile adaptation.

\textbf{Tactile-guided motion adaptation.} With the wrist set by vision, \method adapts the fingers of a grasp snippet by touch so that the fingertips in $\mathcal{K}$ make the demonstrated contact.
Each finger $k\in\mathcal{K}$ scales its own demonstrated closing,
\begin{equation*}
  \mathbf{q}^{\mathrm{cmd}}_k(t)=\mathbf{q}^{\mathrm{in}}_k+\alpha_k\big(\mathbf{q}_k(t)-\mathbf{q}^{\mathrm{in}}_k\big),
\end{equation*}
where $\mathbf{q}_k(t)$ denotes the commands of the flexion joints of finger $k$, $\mathbf{q}^{\mathrm{in}}_k$ is its value at the start of the snippet, and $\alpha_k=1$ reproduces the demonstration.
The remaining joints follow $\mathbf{q}(t)$.
Before contact, bisection on $\alpha_k$ with forward kinematics places each fingertip pad slightly inside the fitted shape, so the fingers close further on a smaller part than in the demonstration and less on a larger one.
Because the fingers are position-controlled, a fingertip stops at the surface while its command keeps closing, so its force grows with $\alpha_k$.
\method then increases $\alpha_k$ in bounded steps for the fingers that lack force, until every fingertip in $\mathcal{K}$ presses with at least a minimum force and the fingertip forces balance.
The deformation map of each tactile sensor further indicates whether a fingertip presses the object squarely.
Once these conditions hold, the final hand state $h^{\mathrm{out}}$ of the snippet is established.
If the contact still fails, \method repeats both adaptations at a new placement.

\ifdefined\cframeearly\else%
\begin{figure}[t]
  \centering
  \resizebox{\columnwidth}{!}{\input{figures/fig_cframe}}
  \caption{\textbf{Contact frame.} \textbf{(A)}~Frames of a grasp, with base frame $\mathrm{b}$, object frame $\mathrm{o}$ at the object center, contact frame $\mathrm{c}$ at the centroid of the fingertips in contact, and wrist frame $\mathrm{w}$. \textbf{(B)}~Contact placement ${}^{\mathrm{o}}_{\mathrm{c}}\mathbf{T}$, set by the agent.}
  \label{fig:cframe}
  \vspace{-8pt}   %
\end{figure}\fi

\subsection{Agentic Composition}
\label{sec:agent}

To carry out an instruction, the coding agent composes \cprims and its own code into a \emph{task program} (\cref{fig:method}(C)).

\textbf{Task program.} The coding agent plans the task on $\mathcal{G}$.
From the instruction and the images of the scene, it selects for each hand a path in $\mathcal{G}$, whose nodes it specifies by the action, the object class, and the placement (\cref{sec:execution}).
The task program is the Python code that executes this path, connects consecutive nodes by collision-checked motion planning, and adds the motions that $\mathcal{D}$ lacks, such as stirring, whereas contact-rich finger motion comes only from snippets.
Every motion passes a kinematic feasibility check before execution.

\textbf{Snippet retrieval.} Retrieval fills each node of the planned path with a snippet that matches the hand, the action, and the object class and whose initial hand state is compatible with the verified one.
Grasp snippets are ranked by $|\hat{s}-s|$, with $\hat{s}$ and $s$ the grasped part's size in the demonstration and on the new object, and manipulation and release snippets by adjacency to the grasp snippet in its demonstration.

\textbf{Recovery.} When the adaptation of \cref{sec:execution} cannot establish the contact, the execution halts and the agent receives the failed call with its cause and the recorded forces and images.
The agent then observes the scene again, revises the program by selecting another snippet, rewriting its code, or adding recovery motions, and resumes from the failed call.

\textbf{Object-centric memory.} The agent stores each successful snippet and placement under the object to which they were applied, so the memory is indexed by object and not by task, and the experience carries over to every later task that involves the object.
An execution in which every contact is verified is also saved in the format of $\mathcal{D}$, so the extraction of \cref{sec:library} adds its snippets to $\mathcal{G}$~\citep{RADAR,RoboClaw,InSight}.

%% file: figures/fig_cframe.tex
\definecolor{cfx}{HTML}{D4423E}\definecolor{cfy}{HTML}{2F9E58}\definecolor{cfz}{HTML}{2A6FD3}%
\begin{tikzpicture}[x=0.004679cm, y=-0.004679cm, line cap=round, line join=round,
    every node/.style={inner sep=0pt, outer sep=0pt, text=ink, font=\sffamily\fs{6}},
    ax/.style={line width=0.8pt, -{Stealth[length=2.7pt, width=2.3pt, inset=0.6pt]}},
    axh/.style={white, line width=1.5pt, -{Stealth[length=3.2pt, width=3.2pt, inset=0.4pt]}},
    axc/.style={line width=1.0pt, -{Stealth[length=3.2pt, width=2.8pt, inset=0.7pt]}},
    axch/.style={white, line width=1.8pt, -{Stealth[length=3.7pt, width=3.7pt, inset=0.5pt]}},
    tf/.style={ink, line width=0.7pt, shorten <=4.6pt, shorten >=4.6pt, -{Stealth[length=3.7pt, width=3.0pt, inset=0.9pt]}},
    tfh/.style={white, line width=1.9pt, shorten <=4.0pt, shorten >=4.0pt, -{Stealth[length=4.3pt, width=4.0pt, inset=0.9pt]}},
    ptitle/.style={anchor=base west, font=\sffamily\bfseries\fs{7}},
    sym/.style={font=\sffamily\fs{7}}, lab/.style={font=\sffamily\fs{6}, text=csub}, axl/.style={font=\sffamily\fs{5.2}}]
  \useasboundingbox (0,0) rectangle (1900,890);
  \def\triad#1#2#3#4{%
    \foreach \t in {#2,#3,#4} \draw[axh] #1 -- \t;
    \draw[ax, cfx] #1 -- #2; \draw[ax, cfy] #1 -- #3; \draw[ax, cfz] #1 -- #4;
    \fill[white] #1 circle[radius=1.55pt]; \fill[ink] #1 circle[radius=0.95pt];}
  \def\triadc#1#2#3#4{%
    \foreach \t in {#2,#3,#4} \draw[axch] #1 -- \t;
    \draw[axc, cfx] #1 -- #2; \draw[axc, cfy] #1 -- #3; \draw[axc, cfz] #1 -- #4;
    \fill[white] #1 circle[radius=1.8pt]; \fill[ink] #1 circle[radius=1.1pt];}
  \def\tfarrow#1#2{%
    \draw[tfh, #1] #2; \draw[tf, #1] #2;}
  \def\pads#1#2#3#4{%
    \begin{scope}[opacity=#4]\fill[cdemo, fill opacity=0.16] #1 -- #2 -- #3 -- cycle; \draw[cdemo, line width=0.45pt] #1 -- #2 -- #3 -- cycle;
    \foreach \p in {#1,#2,#3} {\fill[white] \p circle[radius=1.7pt]; \fill[cdemo] \p circle[radius=1.1pt];}\end{scope}}
  \node[anchor=north west] at (0,0) {\includegraphics[width=4.3982cm]{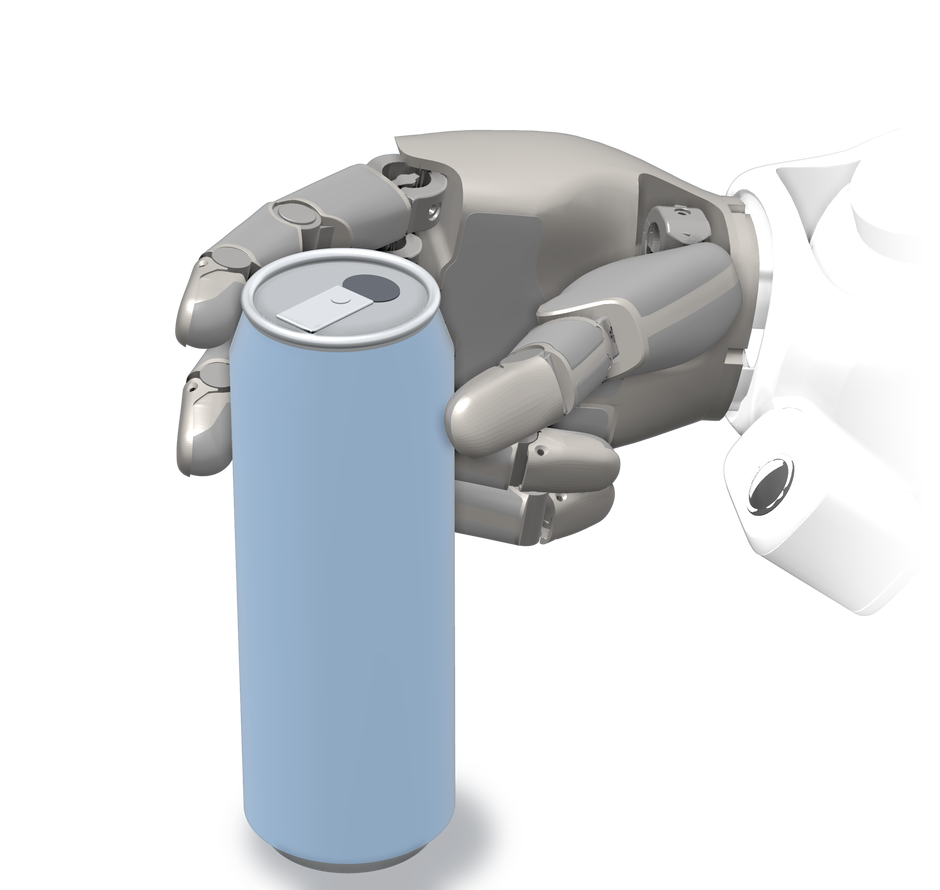}};
  \node[anchor=north west] at (960,84) {\includegraphics[width=4.3982cm]{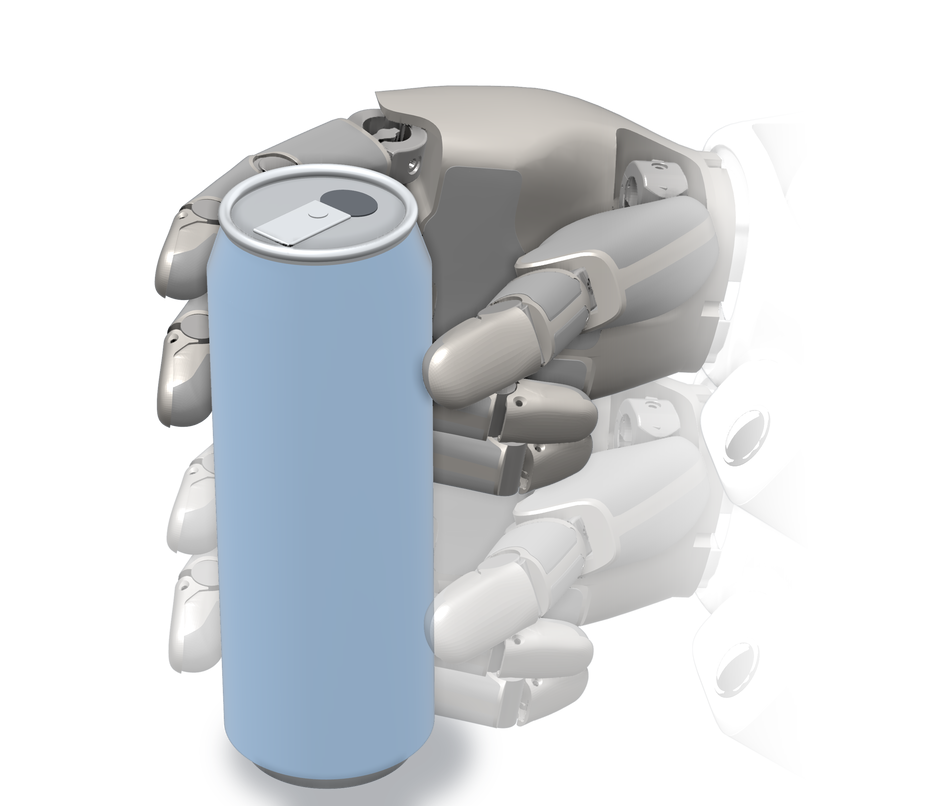}};
  \node[ptitle] at (10,46) {A\enspace Contact frame};
  \node[ptitle] at (970,46) {B\enspace Contact placement};
  \pads{(452.3,423.7)}{(234.8,328.4)}{(234.6,451.7)}{1}
  \tfarrow{}{(138.0,724.0) to[bend right=8] (345.5,566.9)}
  \tfarrow{shorten >=6.2pt}{(345.5,566.9) .. controls (415.5,502.9) and (432.5,467.5) .. (306.5,401.5)}
  \tfarrow{shorten <=6.2pt}{(306.5,401.5) .. controls (418.5,125.5) and (639.6,55.9) .. (723.6,305.9)}
  \triad{(345.5,566.9)}{(373.9,611.0)}{(428.3,551.2)}{(344.2,491.3)}
  \triad{(723.6,305.9)}{(742.7,350.4)}{(740.9,237.5)}{(646.5,301.7)}
  \triad{(138.0,724.0)}{(56.2,707.8)}{(105.8,768.4)}{(136.7,648.1)}
  \triadc{(306.5,401.5)}{(203.2,385.8)}{(312.3,490.0)}{(270.5,464.1)}
  \node[axl, text=cfx] at (37.6,704.1) {$\mathit{x}$};
  \node[axl, text=cfy] at (94.7,783.8) {$\mathit{y}$};
  \node[axl, text=cfz] at (136.4,629.1) {$\mathit{z}$};
  \node[anchor=base west, lab, align=left] at (12,876) {base\\[-1.2pt]frame \textcolor{ink}{$\mathrm{b}$}};
  \node[anchor=base east, lab, align=right] at (173.2,411.8) {contact\\[-1.2pt]frame \textcolor{ink}{$\mathrm{c}$}};
  \node[anchor=base east, lab, align=right] at (218.2,600.9) {object\\[-1.2pt]frame \textcolor{ink}{$\mathrm{o}$}};
  \node[anchor=base west, lab, align=left] at (764.9,289.5) {wrist\\[-1.2pt]frame \textcolor{ink}{$\mathrm{w}$}};
  \node[anchor=base west, sym] at (259.7,711.5) {${}^{\mathrm{b}}_{\mathrm{o}}\mathbf{T}$};
  \node[anchor=base west, sym] at (470.7,606.9) {${}^{\mathrm{o}}_{\mathrm{c}}\mathbf{T}$};
  \node[anchor=base, sym] at (543.1,113.9) {${}^{\mathrm{c}}_{\mathrm{w}}\mathbf{T}(t)$};
  \pads{(1391.8,711.8)}{(1183.7,619.2)}{(1184.0,732.9)}{0.55}
  \pads{(1390.3,458.5)}{(1174.0,363.7)}{(1174.6,486.5)}{1}
  \begin{scope}[opacity=0.55]\tfarrow{shorten >=5.6pt}{(1284.2,567.1) .. controls (1368.2,613.1) and (1364.5,636.2) .. (1252.5,688.2)}\end{scope}
  \tfarrow{shorten >=5.6pt}{(1284.2,567.1) .. controls (1350.2,509.1) and (1363.5,498.6) .. (1245.5,436.6)}
  \triad{(1284.2,567.1)}{(1310.7,608.5)}{(1363.3,552.3)}{(1282.6,494.7)}
  \begin{scope}[opacity=0.6]\triad{(1252.5,688.2)}{(1174.8,675.0)}{(1257.2,751.9)}{(1224.8,739.5)}\end{scope}
  \triadc{(1245.5,436.6)}{(1150.6,422.1)}{(1251.4,518.2)}{(1211.5,494.0)}
  \node[anchor=base east, sym] at (1264.2,577.1) {$\mathrm{o}$};
  \node[anchor=base west, sym] at (1267.5,438.6) {$\mathrm{c}$};
  \node[anchor=base west, lab] at (1415.3,874) {\textcolor{ink}{\fs{7}${}^{\mathrm{o}}_{\mathrm{c}}\mathbf{T}$} set by the agent};
\end{tikzpicture}%

%% file: sec/4_experiments.tex
\section{Experiments}
\label{sec:experiments}

\input{sec/4_numbers}   %

We evaluate how \method extends demonstrated manipulation skills on a real robot.
We first test whether \cprims transfer to unseen objects and scenes without policy training (\textbf{H1}) and whether \cprims from different source tasks combine into tasks absent from the dataset (\textbf{H2}).
We then compare the success rate of \method with those of a VLA model trained on the same data and a coding agent without \cprims (\textbf{H3}).
Finally, we test whether the verified executions of \method teach a VLA model a new task (\textbf{H4}).

\begin{figure*}[t]
  \centering
  \input{figures/fig3_real}
  \caption{\textbf{Real-robot experiments.} \textbf{(A)}~Cap unscrewing on three unseen bottles, shown after its source task in the dataset, and pick and place under flashing colored light. \textbf{(B)}~The eight-stage salt task next to its two source tasks. The dots give the source of each stage (open: agent code). \textbf{(C)}~\method places two fruits in bowls at two heights (top), and $\pi_{0.5}$ fine-tuned on $\nenginedemos$ such executions performs the same task (bottom). Ghosts show the grasp, and dotted lines the path of the fruit. \textbf{(D)}~Success rates over $\ntrials$ trials per task and method. The dashed line marks the best baseline, and the orange arrow the gain of \method over it.\textextra{ More frames of these runs are shown in Appendix~\ref{app:real}.}}
  \label{fig:real}
\end{figure*}
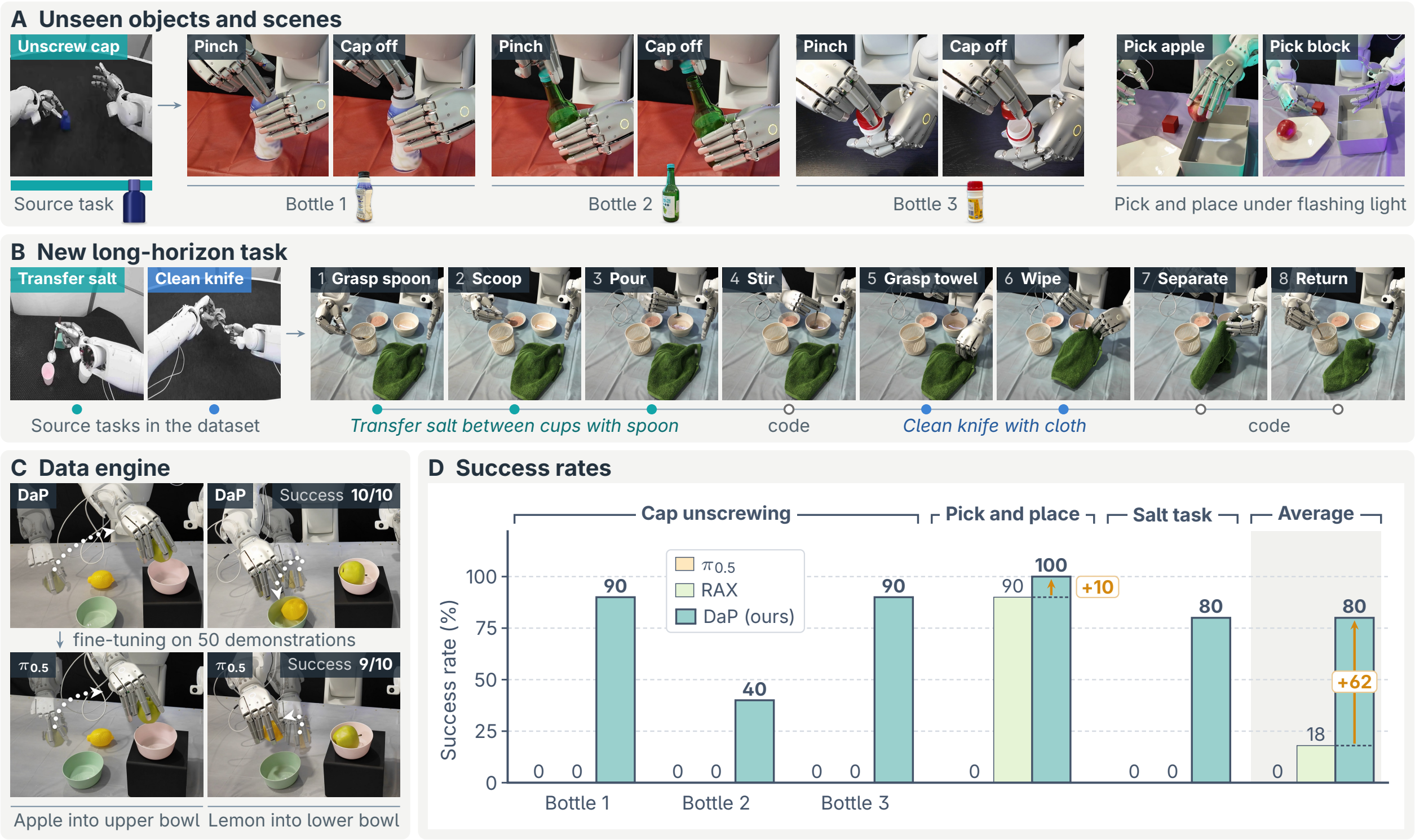

\subsection{Experimental Setup}
\label{sec:setup}

\textbf{Robot platform.}
The robot is a Sharpa North with two $7$-DoF arms, a $7$-DoF torso, and two $22$-DoF SharpaWave hands.
A vision-based tactile sensor on each fingertip measures a $6$-axis contact wrench at $30$\,Hz.
A head stereo camera and two wrist cameras record $480\times480$ images at $30$\,Hz.

\textbf{Dataset.}
We use SharpaDex~v1.0~\citep{SharpaDex}, a public dataset of $\ndemos$ teleoperated demonstrations of $\ntasks$ tasks ($\nhours$ hours).
The demonstrations were recorded on another robot of the same model, with a different table, background, lighting, mounting, and camera placement.
Segmentation yields $\ngrasp$ grasp, $\nmanip$ manipulation, and $\nrelease$ release snippets.

\textbf{Baselines.}
We compare \method with a VLA model and a code-as-policy agent.
We fine-tune $\pi_{0.5}$~\citep{pi05} on all $\ntasks$ SharpaDex tasks.
RAX~\citep{RAX} writes and refines all control code, including the finger motion, through exploration on the real robot without demonstrations.
RAX and \method use Claude Opus~5.5 and the same robot interface, and only \method has \cprims.

\textbf{Evaluation.}
Before evaluation, \method and RAX generate and refine their task programs on the robot.
We then run these programs and $\pi_{0.5}$ for $\ntrials$ trials per bottle in cap unscrewing and $\ntrials$ trials each in pick and place and the salt task.
Object poses vary between trials, and we report the success rate under the criterion of each task (\cref{sec:real}).

\subsection{Experimental Results}
\label{sec:real}

We evaluate \method on cap unscrewing with three unseen bottles, pick and place under unseen lighting, and an eight-stage salt task that combines spoon use and towel wiping (\cref{fig:real}).
Over these five test cases, \method succeeds in $\succAllDap$ of $\ntrialsAll$ trials, compared with $\succAllRax$ for RAX and none for $\pi_{0.5}$ (\cref{fig:real}(D)).

\textbf{Unseen objects and scenes.}
In \textit{cap unscrewing}, \method transfers snippets from \textit{Unscrew bottle cap} to three bottles that the dataset does not contain, without policy training (\cref{fig:real}(A)).
The left hand stabilizes the bottle while the right hand twists the cap, and a trial succeeds when the cap is fully detached and held in the right hand.
Between twists, the fingers must release the cap before the wrist rotates back, and the task program checks the fingertip forces before this return motion.
\method succeeds in \dapk{\succBottleOneDap}, \dapk{\succBottleTwoDap}, and \dapk{\succBottleThreeDap} of $\ntrials$ trials on the three bottles.
Bottle~2, a glass bottle with a narrow neck, is the hardest case.

In \textit{pick and place}, flashing colored light creates a scene that no demonstration contains (\cref{fig:real}(A)).
The robot moves an apple from a box to a plate, then places a block in the box, with snippets from \textit{Place fruits in basket}, \textit{Reposition and stack blocks}, and \textit{Place ball in box}.
A trial succeeds if the apple ends on the plate and the block in the box.
\method succeeds in \dapk{\succPickDap} of $\ntrials$ trials.
In these tests, \cprims transfer to unseen objects and to an unseen scene without policy training (\textbf{H1}).

\textbf{New long-horizon task.}
The \textit{salt task} is absent from the dataset and has eight stages (\cref{fig:real}(B)).
The right hand grasps a spoon, scoops salt from a dish, pours it into water, and stirs.
The left hand then grasps a towel and wipes the spoon, the hands separate, and the right hand returns the spoon to its holder.
Snippets from \textit{Transfer salt between cups with spoon} supply the spoon handling, and snippets from \textit{Clean knife with cloth} supply towel grasping and wiping, which the agent applies to the spoon.
The task program writes the wrist trajectories for stirring, which neither source task contains, and for hand separation and spoon return.
A trial succeeds only if the robot completes all eight stages.
\method succeeds in \dapk{\succSaltDap} of $\ntrials$ trials.
Snippets from different source tasks thus combine with agent code into a task that no demonstration covers (\textbf{H2}).

\textbf{Comparison with baselines.}
$\pi_{0.5}$ and RAX run on the same tasks, objects, and scenes (\cref{fig:real}(D)).
$\pi_{0.5}$ completes no trial.
It is trained on the dataset from which \method takes its snippets, but the test objects, the scene, and the salt task lie outside these demonstrations.
RAX succeeds in $\succPickRax$ of $\ntrials$ trials of pick and place, where a grasp and a release suffice, and in no trial of cap unscrewing or the salt task, which require coordinated finger motion in contact.
Over the five test cases, \method reaches $\pctAllDap\%$ against $\pctAllRax\%$ for RAX.
Since RAX and \method share the language model and the robot interface, we attribute this gap to the \cprims (\textbf{H3}).

\subsection{Data Engine}
\label{sec:engine}

We finally test whether the executions of \method can teach a VLA model a new task without teleoperation.
The robot idles whenever the agent reasons, so we cut these intervals from each execution before training.
\method places an apple and a lemon in two bowls at different heights, a task that the dataset does not contain, and succeeds in $\succFruitDap$ of $\ntrials$ trials (\cref{fig:real}(C)).
It saves $\nenginedemos$ verified executions as demonstrations in the format of the dataset (\cref{sec:agent}).
We fine-tune $\pi_{0.5}$ on these demonstrations, and the fine-tuned model succeeds in $\succFruitPi$ of $\ntrials$ trials and completes the task faster than \method.
A VLA model thus learns the task from demonstrations that \method generates by itself (\textbf{H4}).

%% file: sec/4_numbers.tex
\newcommand{\ntrials}{10}
\newcommand{\succBottleOnePi}{0}
\newcommand{\succBottleTwoPi}{0}
\newcommand{\succBottleThreePi}{0}
\newcommand{\succPickPi}{0}
\newcommand{\succSaltPi}{0}
\newcommand{\succBottleOneRax}{0}
\newcommand{\succBottleTwoRax}{0}
\newcommand{\succBottleThreeRax}{0}
\newcommand{\succPickRax}{9}
\newcommand{\succSaltRax}{0}
\newcommand{\succBottleOneDap}{9}
\newcommand{\succBottleTwoDap}{4}
\newcommand{\succBottleThreeDap}{9}
\newcommand{\succPickDap}{10}
\newcommand{\succSaltDap}{8}
\newcommand{\ntrialsAll}{\the\numexpr5*\ntrials\relax}
\newcommand{\succAllPi}{\the\numexpr\succBottleOnePi+\succBottleTwoPi+\succBottleThreePi+\succPickPi+\succSaltPi\relax}
\newcommand{\succAllRax}{\the\numexpr\succBottleOneRax+\succBottleTwoRax+\succBottleThreeRax+\succPickRax+\succSaltRax\relax}
\newcommand{\succAllDap}{\the\numexpr\succBottleOneDap+\succBottleTwoDap+\succBottleThreeDap+\succPickDap+\succSaltDap\relax}
\newcommand{\pctAllRax}{\the\numexpr(100*\succAllRax)/\ntrialsAll\relax}
\newcommand{\pctAllDap}{\the\numexpr(100*\succAllDap)/\ntrialsAll\relax}
\newcommand{\dapk}[1]{$#1$}
\newcommand{\nenginedemos}{50}
\newcommand{\succFruitDap}{10}
\newcommand{\succFruitPi}{9}

%% file: figures/fig3_real.tex
\resizebox{\textwidth}{!}{%
\begin{tikzpicture}[x=1cm, y=1cm, line cap=butt, line join=miter,
    every node/.style={inner sep=0pt, outer sep=0pt, text=ink, font=\sffamily\fs{6.8}},
    ptitle/.style={anchor=base west, font=\sffamily\bfseries\fs{8.6}},
    tag/.style={anchor=north west, fill=ink, fill opacity=0.82, text opacity=1, text=white,
                inner xsep=2.6pt, inner ysep=1.7pt, font=\sffamily\bfseries\fs{6.1}, text height=4.5pt, text depth=1.25pt},
    lab/.style={anchor=base, font=\sffamily\fs{6.8}, text=csub}]
  \def\fw{1.70}       %
  \def\gAs{0.45}      %
  \def\gA{0.22}       %
  \def\gAp{0.42}      %

  \def\fg{0.06}       %
  \pgfmathsetmacro{\fwA}{(18.13-2*0.13-4*\fg-\gAs-2*\gA-\gAp)/9}
  \def\padx{0.13}     %
  \def\photoy{0.545}  %
  \def\photoyA{0.645} %
  \def\bargap{0.06}   %
  \def\barh{0.125}    %
  \def\laby{0.165}    %
  \def\labyA{0.205}   %
  \def\boty{0.055}    %
  \def\botpad{0.04}   %
  \def\bsc{1.3}       %
  \def\titlegap{0.095}%
  \def\titletop{0.33} %
  \def\pgap{0.10}     %
  \pgfmathsetmacro{\panelh}{\photoy+\fw+\titlegap+\titletop}     %
  \pgfmathsetmacro{\panelhA}{\photoyA+\fwA+\titlegap+\titletop}  %
  \pgfmathsetmacro{\figh}{\panelhA+\pgap+\panelh}                %
  \def\fwC{1.85}      %
  \def\aspC{1.3333}   %
  \def\bandC{0.32}    %
  \pgfmathsetmacro{\fwCx}{\fwC*\aspC}
  \pgfmathsetmacro{\panelhC}{\photoy+2*\fwC+\bandC+\titlegap+\titletop}   %
  \pgfmathsetmacro{\yc}{-\pgap-\panelhC}                         %
  \useasboundingbox (0,\yc) rectangle (18.13,\figh);
  \pgfmathsetmacro{\pitch}{\fw+\fg}
  \def\shot#1#2#3#4#5{%
    \node[anchor=south west] at (#1,#2) {\includegraphics[width=\fw cm,height=\fw cm]{figures/fig3/#3}};
    \node[tag, fill=#5] at (#1,#2+\fw) {#4};}
  \definecolor{bsalt}{HTML}{12A5A8}\definecolor{bsaltD}{HTML}{0B6F73}    %
  \definecolor{bknife}{HTML}{3D84D6}\definecolor{bknifeD}{HTML}{245A9C}  %
  \colorlet{bcode}{cagent}\colorlet{bcodeD}{csub}                        %
  \def\segment#1#2#3#4{\fill[#4] (#1,#3-\bargap-\barh) rectangle (#2,#3-\bargap);}
  \def\grouprule#1#2#3{\draw[cmute, line width=0.4pt] (#1,#3-\bargap-0.5*\barh) -- (#2,#3-\bargap-0.5*\barh);}
  \def\seglabel#1#2#3#4{\node[lab] at ({0.5*(#1+#2)},#3) {#4};}
  \def\num#1{{\mdseries\color{white!78!ink}#1}\hspace{2.6pt}}   %

  \pgfmathsetmacro{\ya}{\figh-\panelhA}   %
  \path[adpanel] (0,\ya) rectangle (18.13,\figh);
  \begin{scope}
    \let\fw\fwA
    \node[ptitle] at (\padx,\ya+\photoyA+\fw+\titlegap) {A\enspace Unseen objects and scenes};
    \pgfmathsetmacro{\yA}{\ya+\photoyA}
    \shot{\padx}{\yA}{A_src_cap.jpg}{Unscrew cap}{bsalt}
    \segment{\padx}{\padx+\fw}{\yA}{bsalt}
    \pgfmathsetmacro{\ihS}{\bsc*(0.42+2*\botpad)}
    \pgfmathsetmacro{\idropS}{\labyA-\boty+\bsc*\botpad}
    \node[lab] at ({\padx+0.5*\fw},\ya+\labyA)
      {Source task\hspace{0.07cm}\raisebox{-\idropS cm}[0pt][0pt]{\includegraphics[height=\ihS cm]{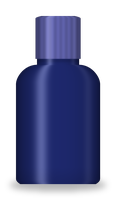}}};
    \pgfmathsetmacro{\xs}{\padx+\fw+\gAs}
    \draw[cmute, line width=0.5pt, line cap=round, -{Stealth[length=3.0pt, width=2.6pt]}] (\xs-\gAs+0.08,\yA+0.5*\fw) -- (\xs-0.07,\yA+0.5*\fw);
    \foreach \g/\o/\fa/\fb/\ta/\tb/\l/\bh in {0/0/A_b1_pinch/A_b1_off/Pinch/Cap off/Bottle 1/0.50,
                                          1/0/A_b2_pinch/A_b2_off/Pinch/Cap off/Bottle 2/0.575,
                                          2/0/A_b3_pinch/A_b3_off/Pinch/Cap off/Bottle 3/0.40,
                                          3/1/A_pp_1/A_pp_2/Pick apple/Pick block/Pick and place under flashing light/0} {
      \pgfmathsetmacro{\xa}{\xs+\g*(2*\fw+\fg+\gA)+\o*(\gAp-\gA)}
      \pgfmathsetmacro{\xb}{\xa+\fw+\fg}
      \shot{\xa}{\yA}{\fa.jpg}{\ta}{ink}
      \shot{\xb}{\yA}{\fb.jpg}{\tb}{ink}
      \grouprule{\xa}{\xb+\fw}{\yA}
      \pgfmathparse{\bh>0?1:0}
      \ifnum\pgfmathresult=1
        \pgfmathsetmacro{\ih}{\bsc*(\bh+2*\botpad)}
        \pgfmathsetmacro{\idrop}{\labyA-\boty+\bsc*\botpad}
        \pgfmathtruncatemacro{\bn}{\g+1}
        \node[lab] at ({0.5*(\xa+\xb+\fw)},\ya+\labyA)
          {\l\hspace{0.07cm}\raisebox{-\idrop cm}[0pt][0pt]{\includegraphics[height=\ih cm]{figures/fig3/A_bottle\bn.png}}};
      \else
        \seglabel{\xa}{\xb+\fw}{\ya+\labyA}{\l}
      \fi
    }
  \end{scope}

  \path[adpanel] (0,0) rectangle (18.13,\panelh);
  \node[ptitle] at (\padx,\photoy+\fw+\titlegap) {B\enspace New long-horizon task};
  \def\yB{\photoy}
  \pgfmathsetmacro{\gB}{18.13-2*\padx-10*\fw-8*\fg}
  \shot{\padx}{\yB}{B_src_salt.jpg}{Transfer salt}{bsalt}
  \shot{\padx+\pitch}{\yB}{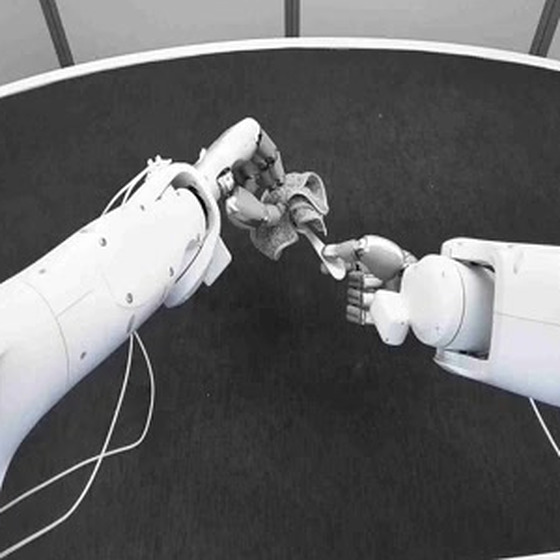}{Clean knife}{bknife}
  \fill[bsalt] (\padx+0.5*\fw,\yB-0.12) circle (0.065);
  \fill[bknife] (\padx+\pitch+0.5*\fw,\yB-0.12) circle (0.065);
  \seglabel{\padx}{\padx+\pitch+\fw}{\laby-0.03}{Source tasks in the dataset}
  \pgfmathsetmacro{\xs}{\padx+2*\fw+\fg+\gB}
  \draw[cmute, line width=0.5pt, line cap=round, -{Stealth[length=3.0pt, width=2.6pt]}] (\xs-\gB+0.08,\yB+0.5*\fw) -- (\xs-0.07,\yB+0.5*\fw);
  \foreach \i/\t in {1/Grasp spoon, 2/Scoop, 3/Pour, 4/Stir, 5/Grasp towel, 6/Wipe, 7/Separate, 8/Return} {
    \pgfmathsetmacro{\xa}{\xs+(\i-1)*\pitch}
    \shot{\xa}{\yB}{B_s\i.jpg}{\num{\i}\t}{ink}
  }
  \draw[cmute!70, line width=0.5pt] (\xs+0.5*\fw,\yB-0.12) -- (\xs+7*\pitch+0.5*\fw,\yB-0.12);
  \foreach \ia/\ib/\c/\t/\code in {1/3/bsalt/\textit{Transfer salt between cups with spoon}/0, 4/4/bcode/code/1, 5/6/bknife/\textit{Clean knife with cloth}/0, 7/8/bcode/code/1} {
    \pgfmathsetmacro{\xa}{\xs+(\ia-1)*\pitch}
    \pgfmathsetmacro{\xb}{\xs+(\ib-1)*\pitch+\fw}
    \foreach \j in {\ia,...,\ib} {
      \pgfmathsetmacro{\xd}{\xs+(\j-1)*\pitch+0.5*\fw}
      \ifnum\code=0 \fill[\c] (\xd,\yB-0.12) circle (0.065);
      \else \filldraw[fill=white, draw=\c, line width=0.7pt] (\xd,\yB-0.12) circle (0.058); \fi}
    \node[lab, text=\c D] at ({0.5*(\xa+\xb)},\laby-0.03) {\t};
  }

  \pgfmathsetmacro{\wC}{2*\padx+2*\fwCx+\fg}   %
  \path[adpanel] (0,\yc) rectangle (\wC,-\pgap);
  \pgfmathsetmacro{\yCa}{\yc+\photoy+\fwC+\bandC}   %
  \pgfmathsetmacro{\yCb}{\yc+\photoy}               %
  \node[ptitle] at (\padx,\yCa+\fwC+\titlegap) {C\enspace Data engine};
  \def\pizero{\mbox{$\pi$\raisebox{-0.8pt}{\fs{4.3}0.5}}}
  \foreach \i/\fa/\fb in {0/C_f1/C_p1, 1/C_f2/C_p2} {
    \pgfmathsetmacro{\xa}{\padx+\i*(\fwCx+\fg)}
    \node[anchor=south west] at (\xa,\yCa) {\includegraphics[width=\fwCx cm,height=\fwC cm]{figures/fig3/\fa.jpg}};
    \node[tag] at (\xa,\yCa+\fwC) {\method};
    \node[anchor=south west] at (\xa,\yCb) {\includegraphics[width=\fwCx cm,height=\fwC cm]{figures/fig3/\fb.jpg}};
    \node[tag] at (\xa,\yCb+\fwC) {\pizero};
    \grouprule{\xa}{\xa+\fwCx}{\yCb}
  }
  \node[tag, anchor=north east] at (\wC-\padx,\yCa+\fwC) {{\mdseries\color{white!78!ink}Success}\hspace{2.6pt}\succFruitDap/\ntrials};
  \node[tag, anchor=north east] at (\wC-\padx,\yCb+\fwC) {{\mdseries\color{white!78!ink}Success}\hspace{2.6pt}\succFruitPi/\ntrials};
  \seglabel{\padx}{\padx+\fwCx}{\yc+\laby}{Apple into upper bowl}
  \seglabel{\padx+\fwCx+\fg}{\wC-\padx}{\yc+\laby}{Lemon into lower bowl}
  \node[lab, anchor=mid] (cband) at ({0.5*\wC+0.12},{\yCb+\fwC+0.5*\bandC}) {fine-tuning on \nenginedemos{} demonstrations};
  \draw[cmute, line width=0.5pt, line cap=round, -{Stealth[length=3.0pt, width=2.6pt]}]
    ([xshift=-0.17cm]cband.west |- 0,{\yCa-0.055}) -- ([xshift=-0.17cm]cband.west |- 0,{\yCb+\fwC+0.05});

  \definecolor{rink}{HTML}{44546A}    %
  \definecolor{rpi}{HTML}{FEE8BE}     %
  \definecolor{rrax}{HTML}{E6F4D6}    %
  \definecolor{rdap}{HTML}{9AD0CD}    %
  \definecolor{rgain}{HTML}{2F7D74}   %
  \definecolor{rband}{HTML}{F1F1EE}   %
  \definecolor{rgrid}{HTML}{D5DAE1}   %
  \definecolor{rgainA}{HTML}{D4880F}  %
  \pgfmathsetmacro{\xd}{\wC+\pgap}    %
  \path[adpanel] (\xd,\yc) rectangle (18.13,-\pgap);
  \pgfmathsetmacro{\ytD}{\yCa+\fwC}   %
  \node[ptitle] at (\xd+\padx,\ytD+\titlegap) {D\enspace Success rates};
  \def\legpatch#1#2{{\setlength{\fboxsep}{0pt}\setlength{\fboxrule}{#2}\fcolorbox{rink}{#1}{\rule{0pt}{4.5pt}\rule{6.3pt}{0pt}}}\hspace{2.5pt}}
  \fill[white] (\xd+\padx,\yc+0.13) rectangle (18.13-\padx,\ytD);   %
  \begin{scope}[shift={(\xd+\padx,\yc+0.13)}, x=1pt, y=1pt]
    \pgfmathsetmacro{\cw}{(18.13-2*\padx-\xd)*28.4528}       %
    \pgfmathsetmacro{\ch}{(\ytD-\yc-0.13)*28.4528}
    \def\axl{29}                                             %
    \pgfmathsetmacro{\axr}{\cw-6}
    \def\axb{17}                                             %
    \pgfmathsetmacro{\axt}{\ch-17.5}                         %
    \pgfmathsetmacro{\axw}{\axr-\axl}
    \pgfmathsetmacro{\ymax}{100/(1-16.5/(\axt-\axb))}        %
    \pgfmathsetmacro{\u}{(\axt-\axb)/\ymax}                  %
    \def\bp{14}                                              %
    \tikzset{gainbox/.style={fill=white, draw=rgainA!45, line width=0.45pt, rounded corners=1.6pt, inner xsep=1.7pt,
      inner ysep=1.4pt, font=\sffamily\bfseries\fs{7}, text=rgainA}}
    \def\sbot{0.158}\def\spick{0.200}\def\ssalt{0.163}\def\savg{0.163}
    \pgfmathsetmacro{\cA}{\axl+\axw*0.5*\sbot}
    \pgfmathsetmacro{\cB}{\axl+\axw*1.5*\sbot}
    \pgfmathsetmacro{\cC}{\axl+\axw*2.5*\sbot}
    \pgfmathsetmacro{\eC}{\axl+\axw*3*\sbot}                 %
    \pgfmathsetmacro{\cP}{\eC+\axw*0.5*\spick}
    \pgfmathsetmacro{\eP}{\eC+\axw*\spick}
    \pgfmathsetmacro{\cS}{\eP+\axw*0.5*\ssalt}
    \pgfmathsetmacro{\eS}{\eP+\axw*\ssalt}
    \pgfmathsetmacro{\cM}{\eS+\axw*0.5*\savg}
    \fill[rband] (\eS+2.5,\axb) rectangle (\axr-2.5,\axt);
    \foreach \v in {25,50,75,100} \draw[rgrid, line width=0.5pt, dash pattern=on 1.5pt off 1.1pt] (\axl,\axb+\v*\u) -- (\axr,\axb+\v*\u);
    \foreach \v in {0,25,50,75,100} {
      \draw[rink, line width=0.6pt] (\axl-2.2,\axb+\v*\u) -- (\axl,\axb+\v*\u);
      \node[anchor=east, font=\sffamily\fs{7.2}, text=rink] at (\axl-3.7,\axb+\v*\u) {\v};
    }
    \node[rotate=90, anchor=base, font=\sffamily\fs{7.6}, text=rink] at (10.0,{0.5*(\axb+\axt)-0.5*(\ymax-100)*\u}) {Success rate (\%)};
    \def\resbar#1#2#3#4#5{%
      \ifdim#2pt>0pt \path[fill=#3, draw=rink, line width=#4] (#1-0.5*\bp,\axb) rectangle (#1+0.5*\bp,\axb+#2*\u);\fi
      \node[anchor=south, font=\sffamily#5\fs{7}, text=rink] at (#1,\axb+#2*\u+2.2*\u) {#2};}
    \def\resgroup#1#2#3#4#5{%
      \pgfmathtruncatemacro{\vp}{round(100*(#2)/(#5))}%
      \pgfmathtruncatemacro{\vr}{round(100*(#3)/(#5))}%
      \pgfmathtruncatemacro{\vo}{round(100*(#4)/(#5))}%
      \resbar{#1-\bp}{\vp}{rpi}{0.3pt}{}%
      \resbar{#1}{\vr}{rrax}{0.3pt}{}%
      \resbar{#1+\bp}{\vo}{rdap}{0.7pt}{\bfseries}%
      \pgfmathtruncatemacro{\vb}{max(\vp,\vr)}%
      \pgfmathtruncatemacro{\vg}{\vo-\vb}%
      \ifnum\vb>0 \ifnum\vg>0
        \pgfmathsetmacro{\xbest}{\vp>\vr ? #1-0.5*\bp : #1+0.5*\bp}%
        \draw[rink, line width=0.6pt, dash pattern=on 1.2pt off 0.8pt] (\xbest,\axb+\vb*\u) -- (#1+1.5*\bp,\axb+\vb*\u);
        \draw[rgainA, line width=0.9pt, -{Stealth[length=3.4pt, width=3.0pt]}] (#1+\bp,\axb+\vb*\u+0.7) -- (#1+\bp,\axb+\vo*\u-0.9);
        \ifnum\vg>24
          \node[gainbox] at (#1+\bp,{\axb+0.5*(\vb+\vo)*\u}) {+\vg};
        \else
          \node[gainbox, anchor=west] at (#1+1.5*\bp+2.2,{\axb+0.5*(\vb+\vo)*\u}) {+\vg};
        \fi
      \fi\fi}
    \resgroup{\cA}{\succBottleOnePi}{\succBottleOneRax}{\succBottleOneDap}{\ntrials}
    \resgroup{\cB}{\succBottleTwoPi}{\succBottleTwoRax}{\succBottleTwoDap}{\ntrials}
    \resgroup{\cC}{\succBottleThreePi}{\succBottleThreeRax}{\succBottleThreeDap}{\ntrials}
    \resgroup{\cP}{\succPickPi}{\succPickRax}{\succPickDap}{\ntrials}
    \resgroup{\cS}{\succSaltPi}{\succSaltRax}{\succSaltDap}{\ntrials}
    \resgroup{\cM}{\succBottleOnePi+\succBottleTwoPi+\succBottleThreePi+\succPickPi+\succSaltPi}%
      {\succBottleOneRax+\succBottleTwoRax+\succBottleThreeRax+\succPickRax+\succSaltRax}%
      {\succBottleOneDap+\succBottleTwoDap+\succBottleThreeDap+\succPickDap+\succSaltDap}{5*\ntrials}
    \node[anchor=north, fill=white, draw=rgrid, line width=0.45pt, rounded corners=1.6pt, inner xsep=3.2pt,
      inner ysep=2.6pt, align=left, font=\sffamily\fs{7}, text=rink] at (\cB+0.5*\bp,\axb+113*\u)
      {\legpatch{rpi}{0.3pt}\mbox{$\pi$\raisebox{-0.9pt}{\fs{5.4}0.5}}\\[1.2pt]\legpatch{rrax}{0.3pt}RAX\\[1.2pt]\legpatch{rdap}{0.7pt}\method{} (ours)};
    \draw[rink, line width=0.8pt, line cap=rect] (\axl,\axt) -- (\axl,\axb) -- (\axr,\axb);
    \foreach \c/\n in {\cA/Bottle 1, \cB/Bottle 2, \cC/Bottle 3}
      \node[anchor=base, font=\sffamily\fs{7.2}, text=rink] at (\c,\axb-9.8) {\n};
    \def\resbracket#1#2#3{%
      \draw[rink, line width=0.7pt] (#1,\axt+6-3.2) -- (#1,\axt+6) -- (#2,\axt+6) -- (#2,\axt+6-3.2);
      \node[fill=white, inner xsep=2pt, inner ysep=0pt, font=\sffamily\bfseries\fs{7.2}, text=rink] at ({0.5*(#1+#2)},\axt+6) {#3};}
    \resbracket{\axl+2.5}{\eC-2.5}{Cap unscrewing}
    \resbracket{\eC+2.5}{\eP-2.5}{Pick and place}
    \resbracket{\eP+2.5}{\eS-2.5}{Salt task}
    \resbracket{\eS+2.5}{\axr-2.5}{Average}
  \end{scope}
\end{tikzpicture}}%

%% file: sec/6_conclusion.tex
\section{Conclusion}
\label{sec:conclusion}

We presented Dataset as Policy (\method), in which a teleoperation dataset supplies contact-rich finger motion as \cprims and a coding agent generalizes this motion beyond the demonstrations without policy training.
With visual and tactile feedback, the agent adapts each snippet to unseen objects and scenes, and it even composes snippets from different demonstrations into a long-horizon task absent from the dataset.
Over these real-robot tasks, \method succeeds in $\pctAllDap\%$ of trials, against $\pctAllRax\%$ for a coding agent without \cprims, and its verified executions also teach a VLA model a new task.
After the pauses in which the agent reasons are cut, $\nenginedemos$ such executions suffice for $\pi_{0.5}$ to complete that task in $\succFruitPi$ of $\ntrials$ trials and faster than \method itself, so the dexterous data for a new task no longer require a teleoperator.

%% file: sec/A_appendix.tex
\onecolumn
\raggedbottom
\beginappendix
\renewcommand{\topfraction}{0.95}\renewcommand{\textfraction}{0.05}\renewcommand{\floatpagefraction}{0.4}
\makeatletter
\setlength{\@fptop}{0pt}\setlength{\@fpsep}{12pt plus 4pt}\setlength{\@fpbot}{0pt plus 1fil}
\makeatother

\section{Real-Robot Runs}
\label{app:real}

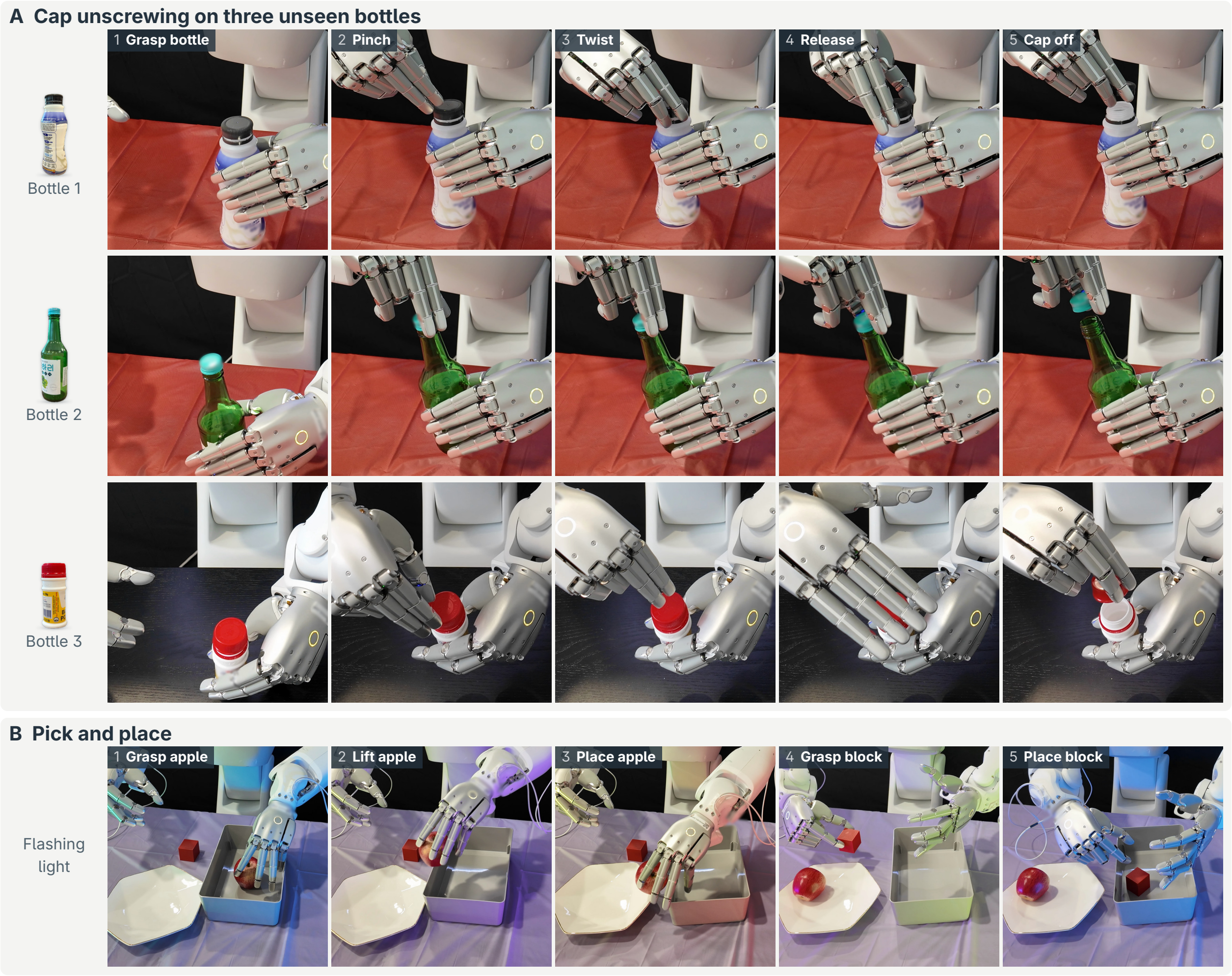
\begin{figure}[h!]
  \centering
  \input{figures/app_real_unseen}
  \caption{\textbf{Real-robot runs on unseen objects and scenes.} \textbf{(A)}~Cap unscrewing on the three bottles. The left hand grasps the bottle. The right fingertips pinch and twist the cap and release it before the wrist turns back, and this repeats until the cap comes off. \textbf{(B)}~Pick and place under flashing colored light. The left hand moves the apple from the box to the plate, and the right hand places the block in the box.}
  \label{fig:app-unseen}
\end{figure}

\begin{figure}[tp]
  \centering
  \input{figures/app_real_long}
  \caption{\textbf{Real-robot runs of the salt task and the data engine.} \textbf{(A)}~The eight stages of the salt task, each with an earlier (top) and a later frame (bottom). The dots give the source of each stage as in \cref{fig:real}(B) (open: agent code). \textbf{(B)}~Data engine. \method places an apple in the upper bowl and a lemon in the lower bowl (top), and $\pi_{0.5}$ fine-tuned on $\nenginedemos$ such executions performs the same task (bottom).}
  \label{fig:app-long}
\end{figure}
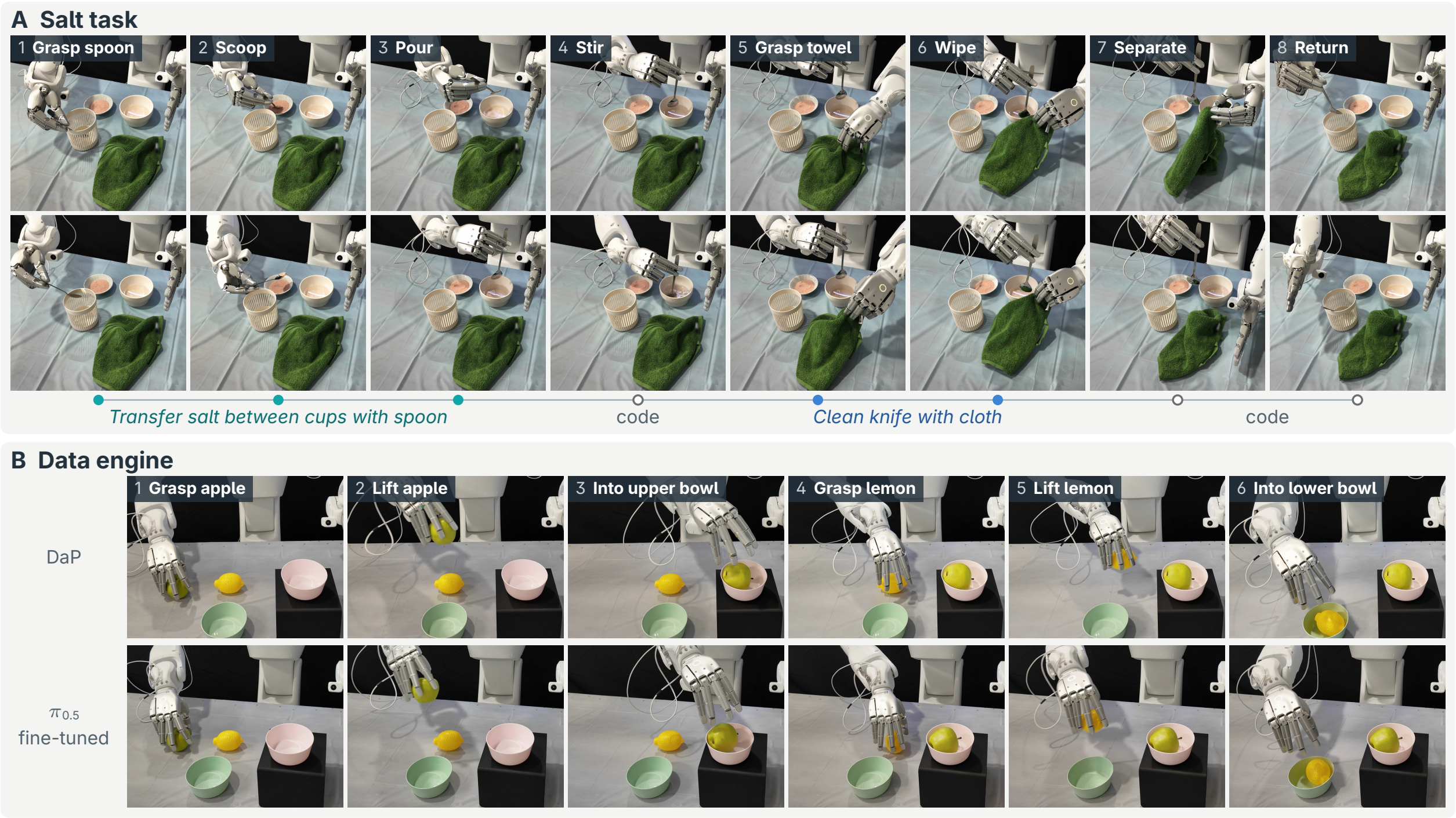

\Cref{fig:app-unseen,fig:app-long} show more frames of the real-robot runs in \cref{sec:real,sec:engine}, in the views of \cref{fig:real}.
The frames of each test case and method come from one recorded run and are shown in temporal order.

%% file: figures/app_real_unseen.tex
\resizebox{\textwidth}{!}{%
\begin{tikzpicture}[x=1cm, y=1cm, line cap=butt, line join=miter,
    every node/.style={inner sep=0pt, outer sep=0pt, text=ink, font=\sffamily\fs{6.8}},
    ptitle/.style={anchor=base west, font=\sffamily\bfseries\fs{8.6}},
    tag/.style={anchor=north west, fill=ink, fill opacity=0.82, text opacity=1, text=white,
                inner xsep=2.6pt, inner ysep=1.7pt, font=\sffamily\bfseries\fs{6.1}, text height=4.5pt, text depth=1.25pt},
    lab/.style={anchor=base, font=\sffamily\fs{6.8}, text=csub}]
  \def\padx{0.13}      %
  \def\fg{0.06}        %
  \def\rg{0.10}        %
  \def\pgap{0.10}      %
  \def\titlegap{0.095} %
  \def\titletop{0.33}  %
  \def\lw{1.45}        %
  \def\bsc{2.4}        %
  \def\botpad{0.04}    %
  \pgfmathsetmacro{\fw}{(18.13-2*\padx-\lw-4*\fg)/5}   %
  \pgfmathsetmacro{\pitch}{\fw+\fg}
  \pgfmathsetmacro{\xs}{\padx+\lw}                     %
  \pgfmathsetmacro{\xl}{0.5*\xs}                       %
  \pgfmathsetmacro{\hB}{\padx+\fw+\titlegap+\titletop}           %
  \pgfmathsetmacro{\hA}{\padx+3*\fw+2*\rg+\titlegap+\titletop}   %
  \pgfmathsetmacro{\ya}{\hB+\pgap}                               %
  \useasboundingbox (0,0) rectangle (18.13,\ya+\hA);
  \def\num#1{{\mdseries\color{white!78!ink}#1}\hspace{2.6pt}}   %
  \def\shot#1#2#3{\node[anchor=south west] at (#1,#2) {\includegraphics[width=\fw cm,height=\fw cm]{figures/app_real/#3}};}

  \path[adpanel] (0,\ya) rectangle (18.13,\ya+\hA);
  \pgfmathsetmacro{\ytop}{\ya+\padx+3*\fw+2*\rg}   %
  \node[ptitle] at (\padx,\ytop+\titlegap) {A\enspace Cap unscrewing on three unseen bottles};
  \foreach \r/\bn/\bh in {0/1/0.50, 1/2/0.575, 2/3/0.40} {
    \pgfmathsetmacro{\yr}{\ya+\padx+(2-\r)*(\fw+\rg)}   %
    \foreach \c in {1,...,5} {\pgfmathsetmacro{\xa}{\xs+(\c-1)*\pitch}\shot{\xa}{\yr}{cap_b\bn_\c.jpg}}
    \pgfmathsetmacro{\ylab}{\yr+0.5*\fw-0.80}
    \pgfmathsetmacro{\ih}{\bsc*(\bh+2*\botpad)}
    \node[lab] at (\xl,\ylab) {Bottle \bn};
    \node[anchor=south] at (\xl,{\ylab+0.27-\bsc*\botpad}) {\includegraphics[height=\ih cm]{figures/fig3/A_bottle\bn.png}};
  }
  \foreach \c/\t in {1/Grasp bottle, 2/Pinch, 3/Twist, 4/Release, 5/Cap off}
    \node[tag] at ({\xs+(\c-1)*\pitch},\ytop) {\num{\c}\t};

  \path[adpanel] (0,0) rectangle (18.13,\hB);
  \node[ptitle] at (\padx,\padx+\fw+\titlegap) {B\enspace Pick and place};
  \foreach \c/\t in {1/Grasp apple, 2/Lift apple, 3/Place apple, 4/Grasp block, 5/Place block} {
    \pgfmathsetmacro{\xa}{\xs+(\c-1)*\pitch}
    \shot{\xa}{\padx}{pp_\c.jpg}
    \node[tag] at (\xa,\padx+\fw) {\num{\c}\t};
  }
  \node[lab, anchor=center, align=center] at (\xl,\padx+0.5*\fw) {Flashing\\[1.5pt]light};
\end{tikzpicture}}%

%% file: figures/app_real_long.tex
\resizebox{\textwidth}{!}{%
\begin{tikzpicture}[x=1cm, y=1cm, line cap=butt, line join=miter,
    every node/.style={inner sep=0pt, outer sep=0pt, text=ink, font=\sffamily\fs{6.8}},
    ptitle/.style={anchor=base west, font=\sffamily\bfseries\fs{8.6}},
    tag/.style={anchor=north west, fill=ink, fill opacity=0.82, text opacity=1, text=white,
                inner xsep=2.6pt, inner ysep=1.7pt, font=\sffamily\bfseries\fs{6.1}, text height=4.5pt, text depth=1.25pt},
    lab/.style={anchor=base, font=\sffamily\fs{6.8}, text=csub}]
  \def\padx{0.13}      %
  \def\fg{0.06}        %
  \def\rg{0.10}        %
  \def\pgap{0.10}      %
  \def\photoy{0.545}   %
  \def\laby{0.165}     %
  \def\titlegap{0.095} %
  \def\titletop{0.33}  %
  \def\lw{1.45}        %
  \pgfmathsetmacro{\fw}{(18.13-2*\padx-7*\fg)/8}          %
  \pgfmathsetmacro{\pitch}{\fw+\fg}
  \pgfmathsetmacro{\ew}{(18.13-2*\padx-\lw-5*\fg)/6}      %
  \pgfmathsetmacro{\eh}{0.75*\ew}                         %
  \pgfmathsetmacro{\epitch}{\ew+\fg}
  \pgfmathsetmacro{\hB}{\padx+2*\eh+\rg+\titlegap+\titletop}        %
  \pgfmathsetmacro{\hA}{\photoy+2*\fw+\fg+\titlegap+\titletop}      %
  \pgfmathsetmacro{\ya}{\hB+\pgap}                                  %
  \useasboundingbox (0,0) rectangle (18.13,\ya+\hA);
  \def\num#1{{\mdseries\color{white!78!ink}#1}\hspace{2.6pt}}   %
  \definecolor{bsalt}{HTML}{12A5A8}\definecolor{bsaltD}{HTML}{0B6F73}    %
  \definecolor{bknife}{HTML}{3D84D6}\definecolor{bknifeD}{HTML}{245A9C}  %
  \colorlet{bcode}{cagent}\colorlet{bcodeD}{csub}                        %

  \path[adpanel] (0,\ya) rectangle (18.13,\ya+\hA);
  \pgfmathsetmacro{\yb}{\ya+\photoy}        %
  \pgfmathsetmacro{\yt}{\yb+\fw+\fg}        %
  \node[ptitle] at (\padx,\yt+\fw+\titlegap) {A\enspace Salt task};
  \foreach \i/\t in {1/Grasp spoon, 2/Scoop, 3/Pour, 4/Stir, 5/Grasp towel, 6/Wipe, 7/Separate, 8/Return} {
    \pgfmathsetmacro{\xa}{\padx+(\i-1)*\pitch}
    \node[anchor=south west] at (\xa,\yt) {\includegraphics[width=\fw cm,height=\fw cm]{figures/app_real/salt_\i a.jpg}};
    \node[anchor=south west] at (\xa,\yb) {\includegraphics[width=\fw cm,height=\fw cm]{figures/app_real/salt_\i b.jpg}};
    \node[tag] at (\xa,\yt+\fw) {\num{\i}\t};
  }
  \draw[cmute!70, line width=0.5pt] (\padx+0.5*\fw,\yb-0.12) -- (\padx+7*\pitch+0.5*\fw,\yb-0.12);
  \foreach \ia/\ib/\c/\t/\code in {1/3/bsalt/\textit{Transfer salt between cups with spoon}/0, 4/4/bcode/code/1, 5/6/bknife/\textit{Clean knife with cloth}/0, 7/8/bcode/code/1} {
    \pgfmathsetmacro{\xa}{\padx+(\ia-1)*\pitch}
    \pgfmathsetmacro{\xb}{\padx+(\ib-1)*\pitch+\fw}
    \foreach \j in {\ia,...,\ib} {
      \pgfmathsetmacro{\xd}{\padx+(\j-1)*\pitch+0.5*\fw}
      \ifnum\code=0 \fill[\c] (\xd,\yb-0.12) circle (0.065);
      \else \filldraw[fill=white, draw=\c, line width=0.7pt] (\xd,\yb-0.12) circle (0.058); \fi}
    \node[lab, text=\c D] at ({0.5*(\xa+\xb)},\ya+\laby-0.03) {\t};
  }

  \path[adpanel] (0,0) rectangle (18.13,\hB);
  \pgfmathsetmacro{\xs}{\padx+\lw}          %
  \pgfmathsetmacro{\xl}{0.5*\xs}            %
  \pgfmathsetmacro{\yp}{\padx}              %
  \pgfmathsetmacro{\yd}{\padx+\eh+\rg}      %
  \node[ptitle] at (\padx,\yd+\eh+\titlegap) {B\enspace Data engine};
  \def\pizero{\mbox{$\pi$\raisebox{-0.8pt}{\fs{4.3}0.5}}}   %
  \foreach \i/\t in {1/Grasp apple, 2/Lift apple, 3/Into upper bowl, 4/Grasp lemon, 5/Lift lemon, 6/Into lower bowl} {
    \pgfmathsetmacro{\xa}{\xs+(\i-1)*\epitch}
    \node[anchor=south west] at (\xa,\yd) {\includegraphics[width=\ew cm,height=\eh cm]{figures/app_real/eng_dap_\i.jpg}};
    \node[anchor=south west] at (\xa,\yp) {\includegraphics[width=\ew cm,height=\eh cm]{figures/app_real/eng_pi_\i.jpg}};
    \node[tag] at (\xa,\yd+\eh) {\num{\i}\t};
  }
  \node[lab, anchor=center] at (\xl,\yd+0.5*\eh) {\method};
  \node[lab, anchor=center, align=center] at (\xl,\yp+0.5*\eh) {\pizero\\[1.5pt]fine-tuned};
\end{tikzpicture}}%

%% file: main.bbl
\begin{thebibliography}{33}
\providecommand{\natexlab}[1]{#1}
\providecommand{\url}[1]{\texttt{#1}}
\expandafter\ifx\csname urlstyle\endcsname\relax
  \providecommand{\doi}[1]{doi: #1}\else
  \providecommand{\doi}{doi: \begingroup \urlstyle{rm}\Url}\fi

\bibitem[An et~al.(2026{\natexlab{a}})An, Jia, Li, et~al.]{FeedbackWM}
Tuo An, Jindou Jia, Gen Li, et~al.
\newblock Feedback world model enables precise guidance of diffusion policy.
\newblock In \emph{Advances in Neural Information Processing Systems (NeurIPS)}, 2026{\natexlab{a}}.

\bibitem[An et~al.(2026{\natexlab{b}})An, Zhou, Dong, et~al.]{TOPS}
Tuo An, Chuhao Zhou, Jiahua Dong, et~al.
\newblock {TOPS}: Reshaping flow source and transport for multi-task robot manipulation.
\newblock \emph{arXiv preprint arXiv:2610.36694}, 2026{\natexlab{b}}.

\bibitem[Black et~al.(2025{\natexlab{a}})Black, Brown, Darpinian, et~al.]{pi05}
Kevin Black, Noah Brown, James Darpinian, et~al.
\newblock {$\pi_{0.5}$}: a vision-language-action model with open-world generalization.
\newblock In \emph{Proceedings of the Conference on Robot Learning (CoRL)}, 2025{\natexlab{a}}.

\bibitem[Black et~al.(2025{\natexlab{b}})Black, Brown, Driess, et~al.]{pi0}
Kevin Black, Noah Brown, Danny Driess, et~al.
\newblock {$\pi_0$}: A vision-language-action flow model for general robot control.
\newblock In \emph{Proceedings of Robotics: Science and Systems (RSS)}, 2025{\natexlab{b}}.

\bibitem[Chen et~al.(2026)Chen, Chen, Li, et~al.]{RoboDojo}
Tianxing Chen, Yue Chen, Zixuan Li, et~al.
\newblock {RoboDojo}: A unified sim-and-real benchmark for comprehensive evaluation of generalist robot manipulation policies.
\newblock \emph{arXiv preprint arXiv:2607.04434}, 2026.

\bibitem[Dreczkowski et~al.(2025)Dreczkowski, Vitiello, Vosylius, and Johns]{ThousandTasks}
Kamil Dreczkowski, Pietro Vitiello, Vitalis Vosylius, and Edward Johns.
\newblock Learning a thousand tasks in a day.
\newblock \emph{Science Robotics}, 2025.

\bibitem[Fu et~al.(2026)Fu, Yu, El-Refai, et~al.]{CaPX}
Letian Fu, Justin Yu, Karim El-Refai, et~al.
\newblock {CaP-X}: A framework for benchmarking and improving coding agents for robot manipulation.
\newblock In \emph{Proceedings of the International Conference on Machine Learning\textextra{ (ICML)}}, 2026.

\bibitem[Garrett et~al.(2024)Garrett, Mandlekar, Wen, and Fox]{SkillMimicGen}
Caelan~Reed Garrett, Ajay Mandlekar, Bowen Wen, and Dieter Fox.
\newblock {SkillMimicGen}: Automated demonstration generation for efficient skill learning and deployment.
\newblock In \emph{Proceedings of the Conference on Robot Learning (CoRL)}, 2024.

\bibitem[Huang et~al.(2026)Huang, Zhang, Chen, et~al.]{RAX}
Runhan Huang, Xiangcheng Zhang, Haoyu Chen, et~al.
\newblock Scaling online exploration for robot agents.
\newblock \emph{arXiv preprint arXiv:2610.22496}, 2026.

\bibitem[Huang et~al.(2024)Huang, Wang, Li, Zhang, and Fei-Fei]{ReKep}
Wenlong Huang, Chen Wang, Yunzhu Li, Ruohan Zhang, and Li~Fei-Fei.
\newblock {ReKep}: Spatio-temporal reasoning of relational keypoint constraints for robotic manipulation.
\newblock In \emph{Proceedings of the Conference on Robot Learning (CoRL)}, 2024.

\bibitem[Jia et~al.(2026{\natexlab{a}})Jia, An, Hu, et~al.]{MARSPolicy}
Jindou Jia, Tuo An, Yuxuan Hu, et~al.
\newblock {MARS Policy}: Multimodality only when it matters.
\newblock \emph{arXiv preprint arXiv:2605.29766}, 2026{\natexlab{a}}.

\bibitem[Jia et~al.(2026{\natexlab{b}})Jia, Li, Zuo, An, et~al.]{jia2026ode}
Jindou Jia, Jingliang Li, Kuangji Zuo, Tuo An, et~al.
\newblock {ODE Policy}: Robot learning via action dynamics, not actions.
\newblock \emph{arXiv preprint arXiv:2611.01729}, 2026{\natexlab{b}}.

\bibitem[Jia et~al.(2026{\natexlab{c}})Jia, Lin, Zhang, Zhang, and Jiang]{AGP}
Mengzhao Jia, Yang Lin, Xixin Zhang, Zhihan Zhang, and Meng Jiang.
\newblock Agent as policy for robotic manipulation.
\newblock \emph{arXiv preprint arXiv:2609.12541}, 2026{\natexlab{c}}.

\bibitem[Jiang et~al.(2025)Jiang, Xie, Lin, et~al.]{DexMimicGen}
Zhenyu Jiang, Yuqi Xie, Kevin Lin, et~al.
\newblock {DexMimicGen}: Automated data generation for bimanual dexterous manipulation via imitation learning.
\newblock In \emph{Proceedings of the International Conference on Robotics and Automation (ICRA)}, 2025.

\bibitem[Kang et~al.(2026)Kang, Wang, Fan, and Liu]{Encore}
Yifan Kang, Zihan Wang, Zhiwen Fan, and Bangya Liu.
\newblock {Encore}: Few-shot agentic discovery of manipulation strategies.
\newblock \emph{arXiv preprint arXiv:2609.37359}, 2026.

\bibitem[Li et~al.(2026{\natexlab{a}})Li, Wang, Li, et~al.]{AffordanceSurvey}
Gen Li, Hanqing Wang, Jingliang Li, et~al.
\newblock From passive perception to active interaction: A survey of affordance learning for embodied {AI}.
\newblock \emph{Preprints.org preprint 202610.0392}, 2026{\natexlab{a}}.

\bibitem[Li et~al.(2027)Li, Jia, An, et~al.]{CompassAD}
Jingliang Li, Jindou Jia, Tuo An, et~al.
\newblock {CompassAD}: Intent-driven {3D} affordance grounding in functionally competing objects.
\newblock In \emph{Proceedings of the AAAI Conference on Artificial Intelligence}, 2027.

\bibitem[Li et~al.(2026{\natexlab{b}})Li, Zhou, Zhu, et~al.]{RoboClaw}
Ruiying Li, Yunlang Zhou, Yuyao Zhu, et~al.
\newblock {RoboClaw}: An agentic framework for scalable long-horizon robotic tasks.
\newblock In \emph{Proceedings of the European Conference on Computer Vision (ECCV)}, 2026{\natexlab{b}}.

\bibitem[Liang et~al.(2023)Liang, Huang, Xia, et~al.]{CaP}
Jacky Liang, Wenlong Huang, Fei Xia, et~al.
\newblock Code as policies: Language model programs for embodied control.
\newblock In \emph{Proceedings of the International Conference on Robotics and Automation (ICRA)}, 2023.

\bibitem[Lu et~al.(2026)Lu, Wu, Kou, et~al.]{ASPIRE}
Runyu Lu, Yubo Wu, Ethan Kou, et~al.
\newblock {ASPIRE}: Agentic {/Skills} discovery for robotics.
\newblock \emph{arXiv preprint arXiv:2607.00272}, 2026.

\bibitem[Lyu et~al.(2026)Lyu, Jia, Zuo, et~al.]{ADAPT}
Bofan Lyu, Jindou Jia, Kuangji Zuo, et~al.
\newblock {ADAPT}: Analytical disturbance-aware policy training for humanoid locomotion.
\newblock In \emph{Proceedings of the Conference on Robot Learning (CoRL)}, 2026.

\bibitem[Mandlekar et~al.(2023)Mandlekar, Nasiriany, Wen, et~al.]{MimicGen}
Ajay Mandlekar, Soroush Nasiriany, Bowen Wen, et~al.
\newblock {MimicGen}: A data generation system for scalable robot learning using human demonstrations.
\newblock In \emph{Proceedings of the Conference on Robot Learning (CoRL)}, 2023.

\bibitem[Niu et~al.(2026)Niu, Liu, Wang, et~al.]{TRex}
Dantong Niu, Zhuoyang Liu, Zekai Wang, et~al.
\newblock {T-Rex}: Tactile-reactive dexterous manipulation.
\newblock \bybuild{\emph{arXiv preprint arXiv:2606.17055}}{In \emph{Proceedings of the Conference on Robot Learning (CoRL)}}, 2026.

\bibitem[{NVIDIA} et~al.(2025){NVIDIA}, Bjorck, Casta{\~n}eda, et~al.]{GR00T}
{NVIDIA}, Johan Bjorck, Fernando Casta{\~n}eda, et~al.
\newblock {GR00T N1}: An open foundation model for generalist humanoid robots.
\newblock \emph{arXiv preprint arXiv:2503.14734}, 2025.

\bibitem[Pang et~al.(2023)Pang, Suh, Yang, and Tedrake]{ContactModes}
Tao Pang, H.~J.~Terry Suh, Lujie Yang, and Russ Tedrake.
\newblock Global planning for contact-rich manipulation via local smoothing of quasi-dynamic contact models.
\newblock \emph{IEEE Transactions on Robotics}, 2023.

\bibitem[Shan et~al.(2026)Shan, Zhou, Wang, et~al.]{TactileSurvey}
Shilin Shan, Chuhao Zhou, Ruize Wang, et~al.
\newblock Learning physical interaction: A survey of tactile- and force-aware robot learning.
\newblock \emph{arXiv preprint arXiv:2608.07558}, 2026.

\bibitem[{Sharpa}(2026)]{SharpaDex}
{Sharpa}.
\newblock {SharpaDex v1.0}: Large-scale bimanual dexterous manipulation demonstrations.
\newblock \url{https://huggingface.co/datasets/Sharpa-Robotics/SharpaDex-v1.0}, 2026.

\bibitem[Shen et~al.(2026)Shen, You, Liu, et~al.]{EmbodiedSWE}
Zeyu Shen, Haoxiang You, Yilang Liu, et~al.
\newblock {EmbodiedSWE}: Coding agents for long horizon dexterous robotics.
\newblock \emph{arXiv preprint arXiv:2609.27308}, 2026.

\bibitem[Shi et~al.(2026)Shi, Yang, Chao, et~al.]{MAESTRO}
Junyao Shi, Rujia Yang, Kaitian Chao, et~al.
\newblock {MAESTRO}: Orchestrating robotics modules with coding agents for zero-shot generalist robots.
\newblock In \emph{Proceedings of the Conference on Robot Learning (CoRL)}, 2026.

\bibitem[Wang et~al.(2026{\natexlab{a}})Wang, Osterberg, Tian, et~al.]{InSight}
Maggie Wang, Lars Osterberg, Stephen Tian, et~al.
\newblock {InSight}: Self-guided skill acquisition via steerable {VLAs}.
\newblock \emph{arXiv preprint arXiv:2606.24884}, 2026{\natexlab{a}}.

\bibitem[Wang et~al.(2026{\natexlab{b}})Wang, Zhu, Zhong, Wang, Yang, and Zheng]{RADAR}
Yongzhong Wang, Keyu Zhu, Yong Zhong, Liqiong Wang, Jinyu Yang, and Feng Zheng.
\newblock {RADAR}: Closed-loop robotic data generation via semantic planning and autonomous causal environment reset.
\newblock In \emph{Proceedings of the International Conference on Intelligent Robots and Systems (IROS)}, 2026{\natexlab{b}}.

\bibitem[Zhang et~al.(2026)Zhang, Wang, Ouyang, et~al.]{AstraEval}
Wenbo Zhang, Kaixuan Wang, Yutao Ouyang, et~al.
\newblock An unexpected robot policy: Early evaluations of {GPT-6 Astra} on {RoboDojo} and beyond.
\newblock \emph{arXiv preprint arXiv:2609.24170}, 2026.

\bibitem[Zhou et~al.(2025)Zhou, Xu, Tie, et~al.]{LIBEROPRO}
Xueyang Zhou, Yangming Xu, Guiyao Tie, et~al.
\newblock {LIBERO-PRO}: Towards robust and fair evaluation of vision-language-action models beyond memorization.
\newblock \emph{arXiv preprint arXiv:2510.03827}, 2025.

\end{thebibliography}
